\documentclass[10pt,twocolumn,letterpaper]{article}

\usepackage[pagenumbers]{cvpr}      %

\usepackage{cuted} %

\usepackage{currfile} %

\usepackage{caption} %

\usepackage{microtype} %

\renewcommand{\paragraph}[1]{\vspace{.5em}\noindent\textbf{#1}}

\usepackage{enumitem} %
\usepackage{colortbl}
\usepackage{adjustbox}
\usepackage{multirow}
\usepackage{makecell}
\definecolor{beat}{HTML}{EAF5EA}
\definecolor{refrow}{HTML}{EEF1F5}
\definecolor{band}{HTML}{FBE3D3}   %
\definecolor{avgrow}{HTML}{E4E4E4} %
\definecolor{better}{HTML}{D1E5F0} %
\definecolor{worse}{HTML}{FDDBC7}  %
\usepackage{float}                 %
\usepackage{placeins}              %
\newcommand{\std}[1]{{\color{black!55}\scriptsize$\,\pm$#1}}

\definecolor{cvprblue}{rgb}{0.21,0.49,0.74}
\usepackage[pagebackref,breaklinks,colorlinks,allcolors=cvprblue]{hyperref}

\def\confName{CVPR}
\def\confYear{2027}

\title{RedTideBench: How Far Beyond Persistence and Climatology Can Learned Models Go?}

\author{Shengji Jin \quad Yao Yao \quad Haibo Xu \quad Nuojunxi Zhang\\
Yonggang Liu \quad Chuanmin Hu \quad Yi Sheng\\[0.4em]
University of South Florida}

\begin{document}
\maketitle
\begin{abstract}

Forecasting harmful algal blooms (HABs) requires not only predicting the evolution of existing blooms but also anticipating when and where new blooms will emerge. However, it remains unclear how much predictive skill modern spatiotemporal models can achieve beyond simple persistence and climatological patterns. To systematically investigate this challenge, we introduce \textbf{RedTideBench}, a multi-source benchmark for weekly Karenia brevis bloom forecasting on the West Florida Shelf. RedTideBench aligns 870 weeks of 1-km bloom maps with 23 input channels from 10 data sources and establishes unified evaluation protocols for two complementary tasks: forecasting active blooms and anticipating bloom emergence under bloom-free conditions. These tasks present substantial challenges, as blooms occupy less than 1\% of shelf pixels, satellite-derived labels contain observation gaps, and simple historical and seasonal priors provide strong forecasts. We systematically evaluate nine deep spatiotemporal models and four classical machine learning methods against persistence, climatology, and other task-specific baselines. Surprisingly, even the best-performing learned method improves forecasting CSI over persistence by only 0.0088, while active-bloom onset warning barely exceeds a simple spatial dilation baseline. Under bloom-free conditions, the best onset-warning F1 reaches 0.352, compared with 0.290 for seasonal climatology. Furthermore, incorporating additional environmental sources or even providing oracle future drivers does not consistently improve performance. These findings expose a fundamental challenge for current spatiotemporal forecasting methods: extracting predictive information about rare bloom events beyond strong historical and seasonal priors. RedTideBench provides a standardized testbed for investigating this challenge and advancing geospatial forecasting under sparse and incomplete observations.
\end{abstract}

\begin{figure}[t]
\centering
\includegraphics[width=0.9\linewidth]{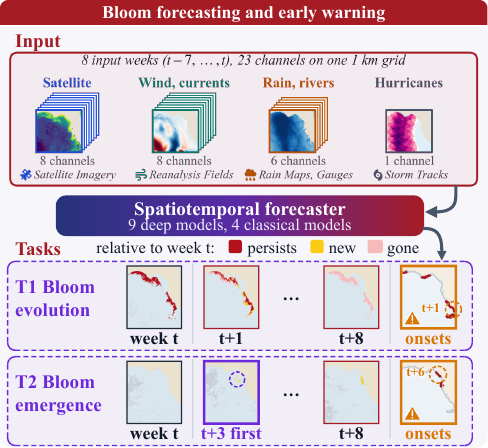}
\caption{\textbf{RedTideBench overview.} Models map 8 input weeks, each with 23 channels in four source groups, to weekly bloom maps for the next 8 weeks, and the bloom state at issue week $t$ sets the task. Example outputs are observed maps colored relative to week $t$. Orange: coastal onsets that warnings must anticipate.}
\label{fig:teaser}
\vspace{-8pt}
\end{figure}

\vspace{-8pt}
\section{Introduction}
\label{sec:intro}
\vspace{-8pt}

Forecasting harmful algal blooms (HABs) requires more than forecasting whether a bloom will persist. An effective forecast must anticipate both how an existing bloom will evolve and when and where a new bloom will emerge. One of the most damaging HABs is the red tide caused by the toxic alga \emph{Karenia brevis} along Florida’s Gulf coast, where recurring blooms cause mass fish kills, human respiratory irritation and beach closures~\cite{izadi2021remote}. The 2018 red tide alone was estimated to have cost tourism-related businesses \$2.7 billion~\cite{alvarez2024nonlinear}. Operational systems provide bloom monitoring and short-term forecasts~\cite{liu2023short,noaa2021habforecast}, but forecasting spatial bloom distributions several weeks ahead remains difficult. Meanwhile, learned spatiotemporal models have advanced rapidly, from video prediction~\cite{tan2023openstl} to medium-range weather forecasting, where they now rival operational numerical models~\cite{lam2023graphcast,bi2023pangu}.
\textbf{How much predictive skill can spatiotemporal models achieve beyond simple historical and seasonal patterns?} More than two decades of satellite and environmental data now make this question testable.

Answering this question is harder than it appears, because seemingly accurate forecasts may rely on information already captured by simple baselines. When a bloom is present, carrying the current bloom map forward unchanged, a forecast known as \emph{persistence} already achieves substantial skill. When no bloom is present, \emph{seasonal climatology} indicates when blooms typically emerge, and \emph{location climatology} indicates where they have emerged before. A learned model that scores well may therefore add little beyond persistence and these priors. The characteristics of red-tide observations compound the difficulty. Blooms occupy less than 1\% of shelf pixels in an average week, yielding severe class imbalance and few positive examples, and satellite-derived bloom maps contain cloud-induced gaps and detection errors~\cite{hu2022patterns} and miss cells carried toward the coast below the surface~\cite{weisberg2019jgr,stumpf2009skill}. Evaluating forecasting models therefore requires more than measuring accuracy: it requires testing whether they provide reliable gains beyond strong baselines for rare and partially observed events.

Existing work does not answer this question. Machine-learning studies of \emph{K.~brevis} forecast bloom presence or onset, mostly at individual sampling sites or within specific coastal regions and a few days ahead~\cite{hill2020habnet,izadi2021remote,li2021machine,medina2024early}. They differ in forecast targets, data and metrics, which makes their results difficult to compare, and the studies that use satellite imagery split samples at random, which can place the same bloom in both training and test sets. %
None provides a unified assessment of how much learned models improve on persistence and climatology for both existing and newly emerging blooms. Standardized benchmarks have enabled systematic progress in weather and other geospatial forecasting applications~\cite{rasp2020weatherbench}, but no analogous framework exists for spatially resolved HAB forecasting, and modern deep spatiotemporal models remain untested on this problem.

To address this gap, we introduce \textbf{RedTideBench}, a multi-source spatiotemporal benchmark for weekly \emph{K.~brevis} forecasting on the West Florida Shelf. RedTideBench aligns 870 weekly bloom maps at 1\,km resolution from MODIS (2002--2019) with 23 input channels from 10 data sources, covering ocean conditions, atmospheric forcing, circulation, terrestrial inputs and hurricanes. Given eight weeks of history, models forecast bloom distributions for the next eight weeks. Forecasting thus becomes guided video prediction~\cite{requena2021earthnet}: past bloom maps are the context frames, environmental fields are dense guidance, and clouds hide part of every frame. We define two complementary tasks: \emph{bloom evolution} (T1), forecasting from weeks with an active bloom, and \emph{bloom emergence} (T2), anticipating new blooms from bloom-free weeks. Beyond map accuracy, the benchmark also scores onset timing, spatial localization and early warning for 41 coastal segments. It adopts season-wise cross-validation, excludes unobserved pixels from evaluation, and compares every learned model with persistence, climatology and other task-specific baselines and with an upper bound for bloom evolution. A second bloom dataset from VIIRS (2012--2024) tests transfer across sensors and time.

The results are striking. We train nine deep spatiotemporal models and four classical machine-learning methods under the same protocol, each with three seeds. In bloom evolution, the best learned method closes only about 5\% of the gap between persistence and the upper bound, and the best onset warnings only match a simple spatial dilation of the current bloom (F1 of 0.543 versus 0.542). In bloom emergence, the best coastal warning F1 reaches 0.352, compared with 0.290 for seasonal climatology, yet on the maps the best model only matches seasonal climatology in timing and scores slightly above location climatology in location. No model leads on both tasks. Nor does more information help: adding environmental sources, or even giving the models the true future values of drivers such as wind, currents and rainfall, brings no consistent gain. When the drivers of each week are replaced with those of the same week in another year, skill on new blooms barely changes, suggesting that the models follow the season more than the conditions of each year. Rather than calling for larger models or more inputs, RedTideBench thus highlights a fundamental challenge for spatiotemporal learning: \textbf{how can models capture the event-specific information needed to forecast rare events beyond what historical patterns already reveal?}
Our contributions are:
\begin{itemize}[leftmargin=*,nosep]
\item \textbf{A multi-source benchmark for HAB forecasting.} RedTideBench integrates 870 weekly bloom maps at 1\,km with 23 input channels from 10 data sources, together with a second satellite dataset for cross-sensor evaluation. Data and code will be publicly released (\cref{sec:dataset}).
\item \textbf{A unified evaluation framework for bloom evolution and emergence.} We define two complementary tasks with standardized protocols for spatial forecasting, onset timing and localization, and coastal early warning, using season-wise cross-validation, observation masking and strong task-specific baselines (\cref{sec:protocol}).
\item \textbf{A systematic assessment of skill beyond historical priors.} We evaluate 13 learning methods and run controlled experiments on data sources, oracle future drivers, driver substitution and cross-sensor transfer. Gains over simple baselines are small and inconsistent, and the difficulty lies in learning what makes each year distinct rather than in missing data (\cref{sec:results,sec:limits}).
\end{itemize}

\vspace{-8pt}
\section{Related Work}
\label{sec:related}
\vspace{-8pt}

\begin{table*}[t]
\centering
\renewcommand{\arraystretch}{1.1}
\resizebox{\textwidth}{!}{%
\begin{tabular}{l|llll|cc|llll|cc}
\toprule

\multirow{2}{*}{\textbf{Dataset}} &
\multicolumn{4}{c|}{\textbf{Data}} &
\multicolumn{2}{c|}{\textbf{Forecasting Tasks}} &
\multicolumn{4}{c|}{\textbf{Evaluation}} &
\multicolumn{2}{c}{\textbf{Release}} \\

\cmidrule(lr){2-5}
\cmidrule(lr){6-7}
\cmidrule(lr){8-11}
\cmidrule(l){12-13}

& \textbf{Target}
& \textbf{Res.}
& \textbf{Step}
& \textbf{Span}
& \textbf{Evolution}
& \textbf{Emergence}
& \textbf{Split}
& \textbf{Simple baseline}
& \textbf{Warning eval.}
& \textbf{Transfer test}
& \textbf{Data}
& \textbf{Code} \\

\midrule

\rowcolor{band}
\multicolumn{13}{l}{
\textbf{\textit{Harmful algal bloom forecast}}
} \\

HABNet~\cite{hill2020habnet}
& \textit{K.~brevis} presence
& Point
& 1 day
& 2003--2018
& \multicolumn{2}{c|}{Not separated}
& Random
&
& --
& --
&
& \\

Izadi et al.~\cite{izadi2021remote}
& \textit{K.~brevis} presence
& Point
& 1 day
& 2000--2020
& \multicolumn{2}{c|}{Not separated}
& Random
&
& --
& --
&
& \\

Medina et al.~\cite{medina2024early}
& \textit{K.~brevis} category
& Region
& 1 week
& 2010--2023
& \multicolumn{2}{c|}{Not separated}
& Year
&
& Regional onset
& --
&
& \\

Tick Tick Bloom~\cite{drivendata2023ticktickbloom}
& Cyanobacteria severity
& Point
& Static
& 2013--2021
& \multicolumn{2}{c|}{Assessment only}
& Location
&
& --
& --
& Reg.
& \checkmark \\

Schloer and H\"ansch~\cite{schloer2025cyanohab}
& Cyanobacteria risk
& 20\,m
& Static
& 2019--2020
& \multicolumn{2}{c|}{Assessment only}
& Location
&
& --
& --
& \checkmark
& \checkmark \\

Bnoussaad et al.~\cite{bnoussaad2026pseudo}
& \textit{Pseudo-nitzschia} presence
& Point
& Static
& 2013--2023
& \multicolumn{2}{c|}{Assessment only}
& Year / location
& Climatology
& --
& --
&
& Partial \\

\midrule
\addlinespace[2.5pt]

\rowcolor{band}
\multicolumn{13}{l}{
\textbf{\textit{Geospatial forecasting benchmarks}}
} \\

EarthNet2021~\cite{requena2021earthnet}
& Surface reflectance
& 20\,m
& 5 days
& 2016--2020
& State evolution
& --
& Random
& Persistence
& --
& Unseen tiles
& \checkmark
& \checkmark \\

GreenEarthNet~\cite{benson2024green}
& Vegetation (NDVI)
& 20\,m
& 5 days
& 2017--2022
& State evolution
& --
& Year
& Persistence / climatology
& --
& Unseen regions
& \checkmark
& \checkmark \\

WildfireSpreadTS~\cite{gerard2023wildfirespreadts}
& Fire spread
& 375\,m
& 1 day
& 2018--2021
& Active-fire spread
& --
& Year
& Persistence
& --
& --
& \checkmark
& \checkmark \\

Mesogeos~\cite{kondylatos2023mesogeos}
& Fire danger, burned area
& 1\,km
& 1 day
& 2006--2022
& Post-ignition area
& Fire danger
& Year
&
& --
& --
& \checkmark
& \checkmark \\

Sim2Real-Fire~\cite{li2024sim2real}
& Fire spread
& 30\,m
& 1 hour
& 2013--2023
& Active-fire spread
& --
& Not stated
&
& --
& Simulation to real
& \checkmark
& \checkmark \\

MFogHub~\cite{xu2025mfoghub}
& Marine fog, imagery
& 1\,km
& 30 min
& Not stated
& \multicolumn{2}{c|}{Not separated}
& Not stated
&
& --
& Region
& Partial
& \checkmark \\

FireScope~\cite{markov2026firescope}
& Fire risk raster
& 30\,m
& Static
& 2018--2025
& \multicolumn{2}{c|}{Static risk}
& Random
&
& --
& US to Europe
& \checkmark
& \checkmark \\

\midrule
\addlinespace[2.5pt]

\rowcolor{avgrow}
\textbf{RedTideBench (ours)}
& \textit{K.~brevis} bloom maps
& \textbf{1\,km}
& \textbf{1 week}
& 2002--2024$^\dagger$
& \textbf{Active-bloom}
& \textbf{Bloom-free}
& \textbf{Season}
& \textbf{Persistence / climatology}
& \textbf{Coastal onset (41)}
& \textbf{Sensor / time}
& \checkmark$^{*}$
& \checkmark$^{*}$ \\

\bottomrule
\end{tabular}%
}

\caption{
\textbf{Comparison of harmful algal bloom forecast studies
and geospatial forecasting benchmarks.}
Evolution and Emergence mark whether a work forecasts how an
observed state evolves and whether it anticipates new events
from event-free conditions. Warning eval.\ marks whether the
anticipation of new events is scored on its own.
``Not separated'' means the two settings are not evaluated
independently. Blank entries mean the information could not
be established.
$^\dagger$MODIS (2002--2019) and VIIRS (2012--2024).
$^{*}$Data and code will be released.
}
\label{tab:datasets}
\end{table*}

\paragraph{Harmful algal bloom forecasting.} 
Existing harmful algal bloom (HAB) forecasting studies address different forecast objectives, ranging from the transport of observed blooms to the anticipation of future bloom occurrence. Operational approaches use ocean circulation models to estimate the short-term movement of detected blooms, while other forecast products assess potential coastal impacts and bloom intensification~\cite{liu2023short,noaa2021habforecast}. Data-driven approaches have extended forecasting beyond bloom transport by learning relationships between historical satellite observations, environmental conditions, and bloom occurrence~\cite{hill2020habnet,izadi2021remote,li2021machine}. However, most of these studies forecast bloom presence at individual sampling locations rather than how the spatial extent of blooms evolves. Medina \etal~\cite{medina2024early} move to a regional scale, forecasting bloom abundance categories one and four weeks ahead to evaluate onset events explicitly. Notably, their four-week model achieves higher classification accuracy than the one-week model (84\% versus 73\%), yet anticipates fewer onset events (5 versus 8 out of 10), demonstrating that regional classification accuracy and the ability to anticipate new blooms measure different aspects of forecasting performance. As summarized in \cref{tab:datasets}, none of these studies compares against persistence or tests transfer to another sensor or period. Despite these advances, a common framework for multiweek spatial forecasting under both active-bloom and bloom-free initial conditions remains lacking. Such a framework is needed to determine how much skill learned models add beyond persistence when forecasting existing blooms and climatology when anticipating new ones.

\vspace{-5pt}
\paragraph{Geospatial forecasting benchmarks.}
Geospatial forecasting benchmarks have increasingly emphasized the importance of defining forecast tasks and evaluation protocols that distinguish learned predictive skill from simple historical patterns. EarthNet2021 and GreenEarthNet standardize the forecasting of satellite-observed land surface conditions and use persistence as a reference forecast~\cite{requena2021earthnet,benson2024green}. A similar principle applies to environmental hazards, although the forecasting objectives can differ substantially. WildfireSpreadTS evaluates the future spread of active fires against persistence, whereas Mesogeos addresses both wildfire danger forecasting and burned-area forecasting given an ignition location~\cite{gerard2023wildfirespreadts,kondylatos2023mesogeos}. These benchmarks separate forecasting how an observed state evolves from anticipating whether a hazard will occur, and the two call for different settings and reference baselines.
Beyond task definition, reliable benchmarking requires evaluation protocols that account for temporal dependence and changes in observational conditions. Random train--test splits can yield overly optimistic estimates when observations are temporally correlated, motivating the use of held-out temporal blocks~\cite{roberts2017cross}. Recent benchmarks also extend evaluation beyond the original training distribution, including transfers across geographic regions and from simulated to real-world observations~\cite{li2024sim2real,xu2025mfoghub,markov2026firescope}. Building on these evaluation principles, RedTideBench distinguishes bloom evolution under active-bloom conditions from bloom emergence under bloom-free conditions. Both tasks share the same spatial forecasting framework but are evaluated against task-specific baselines, with additional coastal onset-warning evaluation and cross-sensor testing. This design measures how far learned forecasts improve on persistence and climatology.

\vspace{-8pt}
\section{The RedTideBench Dataset}
\label{sec:dataset}
\vspace{-8pt}

To address these forecasting and evaluation challenges,
we construct RedTideBench from historical satellite
observations and multi-source environmental data.
We describe the study area, forecasting samples,
bloom labels and their reliability, input data,
and the characteristics of the two tasks.

\vspace{-5pt}
\paragraph{Study area and samples.} RedTideBench covers the West Florida Shelf, the shallow continental shelf off Florida's Gulf coast where \emph{K.~brevis} blooms occur. The benchmark provides weekly maps on an $880\times770$ grid at 1\,km resolution. We restrict evaluation to waters no deeper than 200\,m, using this depth as an approximate shelf boundary. The resulting mask contains 211,211 pixels and retains 99.8\% of the bloom pixels. For coastal warnings, we divide the coastline into 41 segments approximately 30\,km long. This scale is comparable to the county and half-county reporting units used in the operational forecasts of Stumpf \etal~\cite{stumpf2009skill}, and is the finest scale at which that study evaluated forecast skill against field samples. The record spans 870 weeks from December 2002 to September 2019. Each sample contains 23 input channels for each of the preceding 8 weeks and a target bloom map for each of the following 8 weeks.

\begin{figure}[t]
\centering
\includegraphics[width=\linewidth]{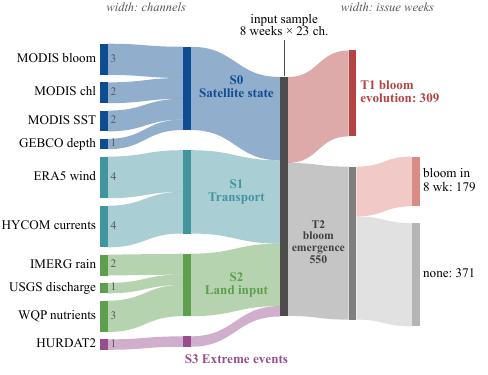}
\caption{\textbf{Data sources and tasks.} Bandwidth is the number of input channels (left) and of issue weeks (right, omitting 2 of the 861 with less than 30\% of the shelf observed).}
\label{fig:sankey}
\vspace{-8pt}
\end{figure}

\vspace{-5pt}
\paragraph{Satellite bloom labels and field validation.} Bloom labels from MODIS Aqua were derived by combining satellite ocean-color imagery with in situ \emph{K.~brevis} cell measurements~\cite{hu2022patterns}.  Bloom regions were identified through expert interpretation of satellite imagery supported by field observations~\cite{hu2022patterns}. For VIIRS SNPP, bloom labels were generated using a deep-learning detection model~\cite{yao2023viirs}. Both datasets were processed into weekly bloom maps, with pixels classified as bloom, non-bloom, or missing observations. Because the two sensors have different configurations and detection methods, the resulting labels may contain sensor-dependent uncertainties, in addition to missing observations and detection errors. Over the 400 weeks both sensors cover, the two products agree on whether a bloom is present in 88\% of weeks, and their weekly bloom areas correlate at $r=0.93$, although VIIRS maps about 25\% less bloom area. An issue week needs all eight input weeks and the next week as a target, which leaves 861 issue weeks (\cref{sec:supp_models}). Of these, 309 have a bloom (T1) and 550 are bloom-free (T2) (\cref{fig:sankey}, right). A bloom follows within 8 weeks in 179 of the T2 weeks, and the T2 weeks contain 47 emergences, in which a bloom appears after a bloom-free week.
Satellite labels are not ground truth, so we checked them against cell counts from the HAB Monitoring Database of the Florida Fish and Wildlife Conservation Commission (FWC). These counts also guided the MODIS labels~\cite{hu2022patterns} and trained the VIIRS detector~\cite{yao2023viirs}, so the check measures agreement with field data rather than independent accuracy. The counts are never model inputs. Of the satellite-detected coastal onsets with nearby samples, 48\% are confirmed at $\geq 10^5$ cells/L in the same segment within one week, and 70\% when adjacent segments are included. On segment-weeks the satellite marks as bloom-free, the same threshold is reached only 3.1\% of the time, against 51.7\% on bloom segment-weeks. The labels therefore track real blooms, while the unconfirmed onsets are one reason event-level scores should be read with care.

\vspace{-5pt}
\paragraph{Multi-source input data.} To investigate whether environmental information provides additional predictive skill beyond historical bloom observations, RedTideBench integrates 23 input channels from 10 data sources, organized into four nested groups (\cref{fig:sankey}, left). \emph{S0 (bloom state and background conditions)} includes historical bloom maps, observation masks, clear-sky observation counts, chlorophyll, sea surface temperature, and bathymetry~\cite{hu2022patterns,gebco2026}.\emph{S1 (transport)} adds wind fields~\cite{hersbach2020era5,hersbach2023era5cds} and ocean currents~\cite{chassignet2007hycom}, which influence bloom transport and coastal accumulation~\cite{weisberg2025coordinated}. \emph{S2 (terrestrial inputs)} incorporates precipitation~\cite{huffman2020imerg,huffman2023imergv07}, river discharge~\cite{usgs_nwis}, and nutrient observations~\cite{read2017wqp}, which may contribute to bloom growth and persistence~\cite{medina2022nitrogen,glibert2025redtides}. Finally, \emph{S3 (extreme weather)} adds hurricane information~\cite{landsea2013hurdat2} to represent potential storm-related influences on bloom dynamics. Missing input observations are distinguished from valid zero values using availability masks.

\begin{figure}[t]
\centering
\includegraphics[width=\linewidth]{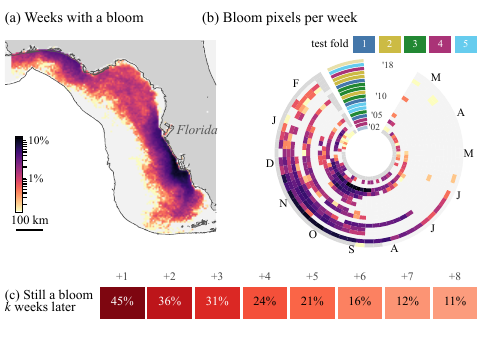}
\caption{\textbf{Dataset statistics}, MODIS 2002--2019. (a) Share of observed weeks with a bloom at each pixel. (b) Bloom pixels per week on a log scale, one ring per season from 2002 (inside), March at the top and clockwise. Light gray: no bloom, dark gray: missing week. (c) Chance that a bloom pixel is still a bloom $k$ weeks later.}
\label{fig:stats}
\vspace{-5pt}
\end{figure}

\vspace{-5pt}
\paragraph{Dataset characteristics.} RedTideBench presents distinct challenges for bloom evolution and emergence (\cref{fig:stats}).
\textbf{\emph{Bloom evolution (T1).}} Existing blooms exhibit substantial temporal persistence,
making their current spatial distributions informative about future conditions. Among bloom pixels observed again, 45\% remain active after one week, compared with only 11\% after eight weeks (\cref{fig:stats}c). This makes persistence a strong baseline at short
forecast horizons, although its predictive value declines at longer lead times.
\textbf{\emph{Bloom emergence (T2).}} Anticipating new blooms is challenging because bloom
occurrence is rare and strongly seasonal. Blooms occupy only 0.82\% of observed shelf pixel-weeks, with 81\% of bloom pixels occurring between September and November (\cref{fig:stats}b). These patterns provide useful climatological information but do not determine the timing or location of individual emergence events. The dataset contains 47 bloom emergence events that
collectively affect 23 of the 41 coastal segments. Their spatial distributions span both offshore and
nearshore waters, with 54\% of associated bloom pixels located 18--74\,km from land and 32\% within 15\,km. The limited number and spatial variability of these events make their emergence difficult to anticipate.
\textbf{\emph{Shared challenges.}}
Incomplete observations and substantial interannual variability further complicate both tasks.
Cloud cover obscures approximately 9\% of pixel-weeks. Moreover, the 2005 and 2018 seasons together account for 56\% of all observed bloom pixel-weeks, whereas
no blooms were detected in 2010. Such uneven bloom activity creates large differences in positive samples across seasons, complicating model training and evaluation on held-out seasons.

\vspace{-8pt}
\section{Tasks and Evaluation Protocol}
\label{sec:protocol}
\vspace{-8pt}

\paragraph{Tasks and splits.} At issue week $t$, a model receives eight weeks of historical inputs $X\in\mathbb{R}^{8\times 23\times 880\times 770}$ ($t-7,\ldots,t$) and predicts a bloom
probability map $p_{t,k}$ for each of the following
eight weeks ($k=1,\ldots,8$). The same trained model
is evaluated on two tasks, determined by the observed
bloom state at the issue week. \textbf{Bloom evolution (T1)} evaluates forecasts issued when at least one bloom pixel is observed
on the shelf, whereas \textbf{bloom emergence (T2)}
evaluates forecasts issued when no bloom is detected
and at least 30\% of the shelf is observed. A valid sample requires a complete eight-week input window and an available next-week target; later target weeks may be missing. Evaluation excludes missing
target weeks and unobserved target pixels. We use five-fold season-wise cross-validation over 18 seasons (March--February), with each of the 861 valid issue weeks assigned to one test fold.
Each fold reserves two other seasons for validation, and training samples whose input or target windows overlap a forecast target week of a held-out sample are excluded to prevent leakage (\cref{sec:supp_models}).

\vspace{-5pt}
\paragraph{Bloom evolution (T1).} To prevent models from improving bloom forecasts
simply by predicting larger bloom areas, we use an \emph{area-matched CSI}: every forecast alerts the same area as persistence, so the score measures where a model places the bloom, not how large it predicts it to be. 
For lead $k$, let $M$ be the shelf pixels observed in week $t+k$, $Y\subseteq M$ its bloom pixels, and $K=|B_t\cap M|$ the area of the current bloom $B_t$ on these pixels. The model alerts its $K$ highest-probability pixels $A\subseteq M$, and
\begin{equation}
\mathrm{CSI}_k=\frac{\sum_t |A\cap Y|}{\sum_t \left(|A\cap Y|+|A\setminus Y|+|Y\setminus A|\right)},
\label{eq:csi}
\end{equation}
with counts summed over the T1 test weeks of a fold. Persistence alerts $B_t\cap M$, so $\Delta\mathrm{CSI}_k=\mathrm{CSI}_k-\mathrm{CSI}^{\mathrm{pers}}_k$ is the skill beyond copying the input, and $\Delta\mathrm{CSI}=0$ means none. We report both averaged over $k=1,\dots,8$. The \emph{perfect-forecast upper bound} alerts $K$ pixels on the true map, so $|A\cap Y|=\min(K,|Y|)$ in \cref{eq:csi}. Its gap to persistence is the skill still available. We also report pixel-level average precision (AP) over leads.

\vspace{-5pt}
\paragraph{Bloom emergence (T2).} For a bloom-free issue week followed by an emergence, let $t+k^\ast$ be the first week with a bloom. For timing, let $S_{t,k}$ be the expected bloom area at lead $k$, the sum of $p_{t,k}$ over the shelf, with $S_{t,0}=0$. The predicted week $\hat{k}$ is the lead with the largest increase $\max(S_{t,k}-S_{t,k-1},0)$, and ties go to the earlier lead. \emph{Week accuracy} is the share of these issue weeks with $|\hat{k}-k^\ast|\leq 1$. The one-week tolerance allows for blooms that clouds hide for a week. A week drawn at random from leads 1 to 8 scores 0.33 on these issue weeks, averaged over folds (\cref{sec:supp_warning}). For location, \emph{Recall@5\%} is the share of the bloom pixels at $t+k^\ast$ that fall within the highest-scoring 5\% of observed shelf pixels of $p_{t,k^\ast}$, with tied pixels sharing the remaining places. It is averaged over the issue weeks that precede each emergence, then over the emergences of each fold. A random ranking scores 0.05. Both scores assume a bloom will emerge. The coastal warnings count false alarms in all 550 bloom-free weeks.

\vspace{-5pt}
\paragraph{Coastal early warning.} 
Beyond spatial forecasting, we evaluate whether models can anticipate bloom appearances along the coast. We divide the coastline into 41 segments and define a coastal onset when a segment with no detected bloom and at least 30\% valid observation coverage in the
preceding week contains an observed bloom in the current week.
An alarm fires for a segment that is bloom-free at the issue week when the summed probability over the segment and the next $h=4$ weeks crosses a threshold chosen on the validation seasons. Consecutive alarm weeks in a segment form one run, a hit if an onset follows there within $h$ weeks, and an onset is detected if its segment was alarmed 1 to $h$ weeks before it. The event-level \emph{onset F1}, reported separately on T1 and T2 issue weeks, combines the share of runs that hit and the share of onsets detected (\cref{sec:supp_warning}). It uses counts pooled over folds, with a 95\% confidence interval from a season bootstrap (\cref{sec:supp_models}).

\vspace{-5pt}
\paragraph{Baselines and models.} 
To assess predictive skill beyond simple historical patterns, we establish four task-specific baselines. \emph{Persistence} carries the latest observed bloom map forward and serves as the primary reference for bloom evolution (T1). \emph{Dilation} extends the
current bloom footprint, assigning decreasing probabilities with distance, and provides a stronger baseline for coastal warnings under active-bloom conditions. Its dilation radius is selected using validation seasons. For bloom emergence (T2), \emph{seasonal climatology} estimates bloom frequency from training seasons within $\pm 2$ weeks of the same calendar week, providing a reference for
emergence timing. \emph{Location climatology}
aggregates bloom emergence footprints from training
seasons and applies Gaussian smoothing ($\sigma=3$\,km), providing a spatial reference for emergence localization. We compare these baselines with 13 learned models: four classical pixel-wise learners (logistic regression, histogram gradient boosting (HGB), random
forest, and extra trees) implemented using
scikit-learn~\cite{pedregosa2011scikit}, and
nine deep spatiotemporal models. Five deep models
(SimVP, TAU, ConvLSTM, PredRNN, and PhyDNet)
are provided by OpenSTL~\cite{tan2023openstl}, while PFGNet, U-TAE, PredFormer, and exPreCast are integrated into the same framework. For consistent comparison, all deep models use a shared input front end, the same combined focal and Tversky loss, and an identical training budget. Checkpoints are selected by validation loss. Each learned model is evaluated with three random seeds, and statistical significance is assessed using a fold-stratified bootstrap over test seasons (\cref{sec:supp_models}).

\section{Benchmark Results}
\label{sec:results}

\begin{table*}[t]
\centering
\small
\setlength{\tabcolsep}{3.8pt}
\renewcommand{\arraystretch}{1.1}
\begin{adjustbox}{max width=\textwidth}
\begin{tabular}{l c c|cccc|ccc}
\toprule
\multirow{2}{*}{\textbf{Method}} & \multirow{2}{*}{\textbf{Venue}} & \multirow{2}{*}{\textbf{Params (M)}} & \multicolumn{4}{c|}{\textbf{T1: Bloom evolution}} & \multicolumn{3}{c}{\textbf{T2: Bloom emergence}} \\
\cmidrule(lr){4-7}\cmidrule(l){8-10}
 & & & \textbf{CSI}$\,\uparrow$ & $\boldsymbol{\Delta}$\textbf{CSI}$\,\uparrow$ & \textbf{AP}$\,\uparrow$ & \textbf{Onset F1}$\,\uparrow$ & \textbf{Week Acc.}$\,\uparrow$ & \textbf{Recall@5\%}$\,\uparrow$ & \textbf{Onset F1}$\,\uparrow$ \\
\cmidrule[\lightrulewidth](r){1-3}\cmidrule[\lightrulewidth](lr){4-7}\cmidrule[\lightrulewidth](l){8-10}
\rowcolor{band}\multicolumn{10}{l}{\textbf{\textit{Baselines}}} \\
Persistence & -- & -- & 0.133\std{.040} & -- & 0.081\std{.036} & -- & -- & -- & -- \\
Seasonal climatology & -- & -- & 0.104\std{.041} & $-$0.0282\std{.0118} & 0.160\std{.086} & 0.451 & 0.432\std{.087} & 0.489\std{.087} & 0.290 \\
Dilation & -- & -- & 0.133\std{.040} & 0.0000 & 0.150\std{.055} & 0.542 & 0.428\std{.102} & 0.049\std{.001} & 0.109 \\
Location climatology & -- & -- & -- & -- & -- & -- & -- & 0.505\std{.136} & -- \\
\cmidrule[\lightrulewidth](r){1-3}\cmidrule[\lightrulewidth](lr){4-7}\cmidrule[\lightrulewidth](l){8-10}
\rowcolor{avgrow}\textit{Strongest baseline} &  &  & 0.133$^{P}$ & 0.0000$^{P}$ & 0.160$^{C}$ & 0.542$^{D}$ & 0.432$^{C}$ & 0.505$^{L}$ & 0.290$^{C}$ \\
\cmidrule[\lightrulewidth](r){1-3}\cmidrule[\lightrulewidth](lr){4-7}\cmidrule[\lightrulewidth](l){8-10}\addlinespace[2.5pt]
\rowcolor{band}\multicolumn{10}{l}{\textbf{\textit{Classical machine learning}}} \\
Logistic regression~\cite{cox1958regression} & JRSS-B 1958 & -- & 0.122\std{.048} & $-$0.0108\std{.0088} & 0.121\std{.061} & 0.321 & 0.367\std{.093} & 0.270\std{.128} & 0.185 \\
HGB~\cite{friedman2001greedy} & Ann.\ Stat.\ 2001 & -- & \cellcolor{beat}0.138\std{.047} & \cellcolor{beat}+0.0057\std{.0078} & \cellcolor{beat}0.165\std{.072} & 0.335 & 0.385\std{.081} & \cellcolor{beat}0.530\std{.081} & 0.250 \\
Random forest~\cite{breiman2001random} & Mach.\ Learn.\ 2001 & -- & 0.131\std{.044} & $-$0.0021\std{.0083} & 0.157\std{.081} & 0.335 & 0.374\std{.121} & 0.443\std{.117} & \cellcolor{beat}0.292 \\
Extra trees~\cite{geurts2006extremely} & Mach.\ Learn.\ 2006 & -- & \cellcolor{beat}\textbf{0.141}$^{\dagger}$\std{.044} & \cellcolor{beat}\textbf{+0.0088}$^{\dagger}$\std{.0042} & \cellcolor{beat}0.192\std{.087} & 0.339 & 0.369\std{.123} & 0.499\std{.148} & \cellcolor{beat}0.345 \\
\cmidrule[\lightrulewidth](r){1-3}\cmidrule[\lightrulewidth](lr){4-7}\cmidrule[\lightrulewidth](l){8-10}\addlinespace[2.5pt]
\rowcolor{band}\multicolumn{10}{l}{\textbf{\textit{Deep spatiotemporal, non-recurrent}}} \\
SimVPv2~\cite{tan2025simvpv2} & TMM 2025 & 11.0 & \cellcolor{beat}0.138\std{.040} & \cellcolor{beat}+0.0058\std{.0076} & \cellcolor{beat}0.191\std{.077} & 0.520 & 0.373\std{.058} & 0.435\std{.167} & \cellcolor{beat}0.342 \\
TAU~\cite{tan2023tau} & CVPR 2023 & 10.5 & 0.129\std{.036} & $-$0.0031\std{.0103} & \cellcolor{beat}0.173\std{.066} & 0.522 & 0.405\std{.065} & 0.400\std{.135} & \cellcolor{beat}\textbf{0.352} \\
PFGNet~\cite{cai2026pfgnet} & CVPR 2026 & 6.9 & \cellcolor{beat}0.139\std{.045} & \cellcolor{beat}+0.0061\std{.0095} & \cellcolor{beat}0.198\std{.091} & 0.486 & 0.410\std{.131} & 0.427\std{.133} & \cellcolor{beat}0.314 \\
U-TAE~\cite{garnot2021utae} & ICCV 2021 & 1.1 & \cellcolor{beat}0.137\std{.043} & \cellcolor{beat}+0.0047\std{.0053} & \cellcolor{beat}0.196\std{.081} & 0.344 & \cellcolor{beat}0.434\std{.124} & 0.425\std{.136} & 0.233 \\
PredFormer~\cite{tang2026predformer} & TMLR 2026 & 8.3 & \cellcolor{beat}0.134\std{.041} & \cellcolor{beat}+0.0018\std{.0027} & \cellcolor{beat}0.176\std{.076} & 0.470 & 0.422\std{.137} & \cellcolor{beat}0.546\std{.136} & \cellcolor{beat}0.335 \\
exPreCast~\cite{song2026exprecast} & ICLR 2026 & 32.1 & \cellcolor{beat}0.138$^{\dagger}$\std{.040} & \cellcolor{beat}+0.0050$^{\dagger}$\std{.0043} & \cellcolor{beat}\textbf{0.210}\std{.090} & \cellcolor{beat}\textbf{0.543} & \cellcolor{beat}\textbf{0.461}\std{.075} & \cellcolor{beat}\textbf{0.564}\std{.173} & \cellcolor{beat}0.312 \\
\cmidrule[\lightrulewidth](r){1-3}\cmidrule[\lightrulewidth](lr){4-7}\cmidrule[\lightrulewidth](l){8-10}
\addlinespace[2.5pt]
\rowcolor{band}\multicolumn{10}{l}{\textbf{\textit{Deep spatiotemporal, recurrent}}} \\
ConvLSTM~\cite{shi2015convlstm} & NeurIPS 2015 & 19.6 & 0.133\std{.039} & 0.0000\std{.0117} & \cellcolor{beat}0.198\std{.084} & 0.510 & \cellcolor{beat}0.437\std{.154} & \cellcolor{beat}0.530\std{.145} & 0.267 \\
PredRNN~\cite{wang2017predrnn} & NeurIPS 2017 & 31.8 & 0.133\std{.035} & 0.0000\std{.0101} & \cellcolor{beat}0.198\std{.084} & 0.504 & 0.423\std{.119} & \cellcolor{beat}0.511\std{.145} & \cellcolor{beat}0.303 \\
PhyDNet~\cite{leguen2020phydnet} & CVPR 2020 & 3.1 & 0.131\std{.049} & $-$0.0020\std{.0107} & \cellcolor{beat}0.168\std{.070} & 0.344 & 0.390\std{.137} & 0.390\std{.104} & \cellcolor{beat}0.308 \\
\bottomrule
\end{tabular}
\end{adjustbox}
\caption{\textbf{Benchmark results.} Forecast columns give the mean$\,\pm\,$standard deviation over the 5 folds (\cref{sec:supp_folds}), and warning columns give onset F1 from counts pooled over folds (\cref{sec:protocol}). The gray row is the strongest baseline in each column (P persistence, C seasonal climatology, D dilation, L location climatology). Shaded: above it in point estimate. $^{\dagger}$: significantly above it ($p<.05$, paired season bootstrap, not computed for AP). Bold: best learned model.}
\label{tab:main}
\end{table*}

\begin{figure}[t]
\centering
\includegraphics[width=\linewidth]{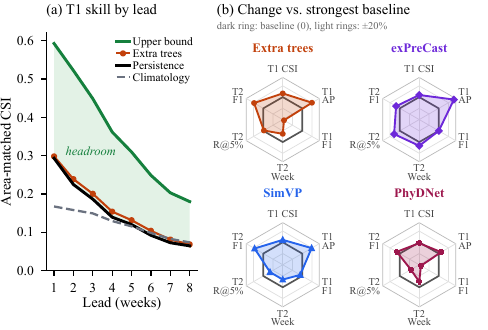}
\caption{\textbf{Skill by lead and across tasks.} (a) T1 area-matched CSI, with counts pooled over the 5 folds. The shaded band up to the perfect-forecast upper bound is the skill still available. (b) Percent change over the strongest baseline of each \cref{tab:main} column (dark ring, light rings at $\pm$20\%).}
\label{fig:lead}
\end{figure}

\begin{figure}[t]
\centering
\includegraphics[width=\linewidth]{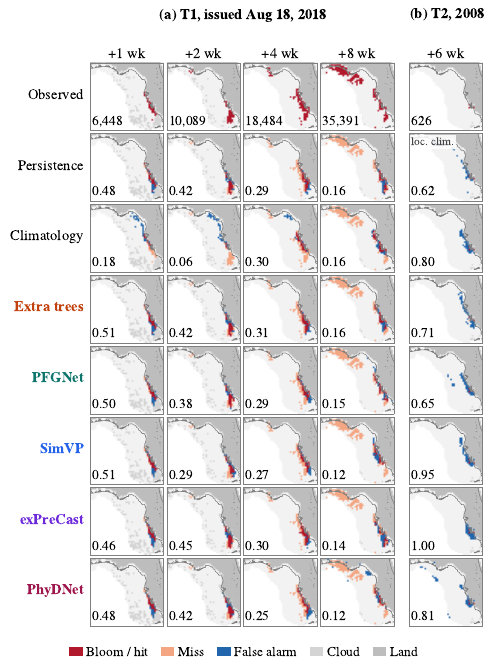}
\caption{\textbf{Example forecasts} (seed 42). (a) T1, issued 18 August 2018. Numbers are CSI, with bloom pixel counts in the top row. (b) T2, issued 16 August 2008 on a bloom-free shelf and scored at the first bloom, 6 weeks later. Each method alerts its top 5\% of shelf pixels, and numbers are Recall@5\%.}
\label{fig:qual}
\end{figure}

Each task has a simple baseline that needs no learning (\cref{sec:protocol}). \cref{tab:main} tests whether the 13 learned models do better than these baselines. We report each task in turn, then coastal warnings and the comparison across tasks.

\paragraph{Tracking existing blooms (T1).} The best learned models improve significantly on copying the current map, and much skill remains above them. The best $\Delta$CSI is $+0.0088$, from extra trees ($p<.001$), against a persistence CSI of $0.133\pm0.040$. Among deep models, exPreCast is also significantly above persistence ($+0.0050$, $p=.011$), so a tree ensemble that predicts each pixel from its own inputs is as strong as any spatiotemporal model. With counts pooled over folds (\cref{fig:lead}a, \cref{sec:supp_folds}), a perfect forecast of the same area reaches a CSI of 0.358 against 0.149 for persistence, and extra trees closes 4.9\% of this gap, leaving most of it open. Ranking all pixels gives a different order. Persistence gives a binary map, so seasonal climatology (0.160) is the AP reference, and all nine deep models exceed it, up to 0.210 for exPreCast, against 0.192 for extra trees, though this is not tested. The model that best places the current bloom is thus not the one that best ranks all pixels (\cref{fig:lead}b). In \cref{fig:qual}a, all methods miss the bloom’s spread along the northern coast at 8 weeks.

\paragraph{Forecasting new blooms (T2).} A bloom-free week offers no bloom to copy, so the baselines become the time of year and the usual places, which set a high bar that the best models match in timing and slightly exceed in location. Seasonal climatology predicts the emergence week to within one week for 43\% of these issue weeks, against 33\% for random guessing, in line with the strong seasonality in \cref{sec:dataset}. The best learned model, exPreCast, reaches 46\% ($+0.029$, $p=.53$), and no learned model differs significantly ($p\geq.24$, \cref{sec:supp_warning}). For location, exPreCast reaches a Recall@5\% of 0.564 against 0.505 for location climatology, and five of the 13 learned models exceed it, but none significantly (exPreCast $+0.060$, $p=.11$, \cref{sec:supp_warning}). \cref{fig:qual}b shows an emergence on which deep models place the alert well, with Recall@5\% up to 1.00 against 0.62, but they do not do so on every emergence.

\paragraph{Coastal early warning.} Managers act on warnings for coastal segments rather than on maps, and here deep models warn best during a bloom, level with the simple baselines. During a bloom, the best onset F1 is 0.543, from exPreCast, level with dilation (0.542, $p=.99$). Six of nine deep models do not differ significantly from dilation, while all four classical models score about 0.2 lower ($p<.001$), although extra trees has the best $\Delta$CSI. On bloom-free weeks, TAU reaches 0.352 against 0.290 for seasonal climatology, and no learned model differs significantly from it ($p\geq.05$, \cref{sec:supp_warning}). A good map score therefore does not imply a good warning.

\paragraph{Comparison across forecasting tasks.} No model leads both tasks (\cref{fig:lead}b). Among the 13 learned models, extra trees scores highest for tracking, and exPreCast for both the emergence week and its location. Rankings agree little across tasks. Kendall's $\tau$, which compares two rankings of the 13 models and runs from $-1$ for reversed order to 1 for the same order, is 0.05 between tracking and emergence timing and 0.33 between tracking and location, while timing and location agree more (0.36), none significant with 13 models. Map and warning scores agree no better ($\tau=0.13$ for T1 and $-0.08$ for T2), and extra trees, first for tracking, is among the weakest at warning during a bloom. Reporting the scores separately makes these differences visible.

\vspace{-8pt}
\section{Diagnosis}
\label{sec:limits}
\vspace{-8pt}
The limited gains beyond persistence and climatology raise a question: can richer environmental information improve forecasting skill, and to what extent do learned models exploit year-specific environmental conditions? We investigate these questions through input-source ablations, access to true future drivers, and controlled driver substitutions, and test transfer to a second sensor (\cref{tab:sensor}). Additional training variants are reported in \cref{sec:supp_variants}.

\begin{figure}[t]
\centering
\includegraphics[width=\linewidth]{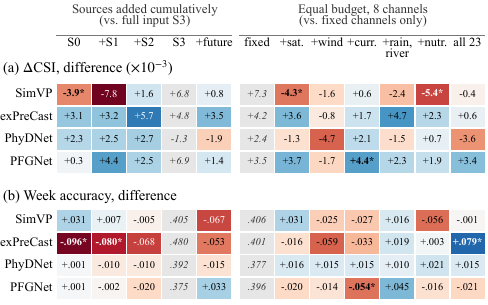}
\caption{\textbf{Source ablations} (seed 42), as paired differences in (a) $\Delta$CSI and (b) week accuracy. The fixed channels are bloom, valid retrieval, depth and clear-sky days, and \emph{+future} adds true future drivers. Blue: better, red: worse, gray: reference value. Bold with *: $p<.05$ by paired season bootstrap.}
\label{fig:sources}
\vspace{-8pt}
\end{figure}

\vspace{-5pt}
\paragraph{Input sources and future drivers.} 
Adding environmental information does not consistently improve forecasting performance. We evaluate four deep models (SimVP, exPreCast, PhyDNet, and PFGNet) under three settings: cumulatively adding data sources, introducing individual sources under a fixed
eight-channel input budget, and providing the true future values of 15 environmental driver channels(\cref{fig:sources}). 
The last setting tests whether access to future environmental conditions improves forecasting, although such information would not
be available in operational forecasting.
Across 80 paired comparisons of $\Delta$CSI and
emergence week accuracy, only eight show nominally
significant differences ($p<.05$), with no consistent
improvements across models or tasks. For example,
adding currents improves PFGNet's $\Delta$CSI
by $0.0044$ ($p=.024$), but this gain does not
generalize consistently to other models.
Even providing true future drivers changes
$\Delta$CSI by only $-0.0019$ to $+0.0035$
and week accuracy by $-0.067$ to $+0.033$,
with no statistically significant improvements
($p>.08$).

\vspace{-5pt}
\paragraph{Sensitivity to year-specific drivers.} We test whether the models respond to the conditions of a given year or only to the season. For each bloom-free test week, we replace 17 channels, the drivers of groups S1 to S3 plus SST and its mask (\cref{sec:dataset}), with those of the same calendar week in other years, which keeps the season but changes the conditions of the year, or shift them by half a year, which also removes the season. The trained models are rescored without retraining (\cref{sec:supp_prior}). With drivers from other years, 13 of the 16 changes in skill (four deep models, four scores) are not significant, and none exceeds 0.034. With the half-year shift, the AUC for the emergence week falls for all four models ($-0.053$ to $-0.070$, $p\leq.02$). The models are thus more sensitive to the season than to the conditions of each year. The half-year shift also feeds out-of-season inputs, so this test does not show which cues the models use, and learning what makes each year distinct remains the main headroom.

\begin{table}[t]
\centering
\small
\setlength{\tabcolsep}{3.2pt}
\renewcommand{\arraystretch}{1.1}
\begin{adjustbox}{max width=\linewidth}
\begin{tabular}{l l|c c|c c}
\toprule
\multirow{2}{*}{\textbf{Model}} & \multirow{2}{*}{\textbf{Setting}} & \multicolumn{2}{c|}{\textbf{T1}} & \multicolumn{2}{c}{\textbf{T2}} \\
\cmidrule(lr){3-4}\cmidrule(l){5-6}
 & & $\boldsymbol{\Delta}$\textbf{CSI}$\,\uparrow$ & \textbf{Onset F1}$\,\uparrow$ & \textbf{Week Acc.}$\,\uparrow$ & \textbf{Onset F1}$\,\uparrow$ \\
\cmidrule[\lightrulewidth](r){1-2}\cmidrule[\lightrulewidth](lr){3-4}\cmidrule[\lightrulewidth](l){5-6}
\rowcolor{band}\multicolumn{6}{l}{\textbf{\textit{(a) MODIS test: 8 test seasons since 2012}}} \\
\rowcolor{avgrow}Seasonal climatology & baseline & $-$0.0183\std{.0279} & 0.525 & 0.410 & 0.416 \\
SimVP & MODIS-trained & \cellcolor{beat}\textbf{+0.0085}\std{.0194} & \cellcolor{beat}0.544 & \cellcolor{beat}0.463 & \textbf{0.343} \\
exPreCast & MODIS-trained & \cellcolor{beat}+0.0078\std{.0124} & \cellcolor{beat}\textbf{0.562} & \cellcolor{beat}\textbf{0.552} & \textbf{0.343} \\
\cmidrule[\lightrulewidth](r){1-2}\cmidrule[\lightrulewidth](lr){3-4}\cmidrule[\lightrulewidth](l){5-6}\addlinespace[2.5pt]
\rowcolor{band}\multicolumn{6}{l}{\textbf{\textit{(b) VIIRS test: same seasons and weeks}}} \\
\rowcolor{avgrow}Seasonal climatology & baseline & $-$0.0586\std{.0394} & 0.493 & 0.464 & 0.242 \\
SimVP & zero-shot & $-$0.0155\std{.0210} & \cellcolor{beat}0.539 & 0.405 & \cellcolor{beat}0.361 \\
 & fine-tuned & $-$0.0018\std{.0168} & \cellcolor{beat}\textbf{0.587} & 0.379 & \cellcolor{beat}\textbf{0.377} \\
exPreCast & zero-shot & $-$0.0173\std{.0273} & 0.473 & \cellcolor{beat}\textbf{0.496} & \cellcolor{beat}0.304 \\
 & fine-tuned & \cellcolor{beat}\textbf{+0.0061}\std{.0243} & \cellcolor{beat}0.554 & \cellcolor{beat}0.478 & \cellcolor{beat}0.285 \\
\cmidrule[\lightrulewidth](r){1-2}\cmidrule[\lightrulewidth](lr){3-4}\cmidrule[\lightrulewidth](l){5-6}\addlinespace[2.5pt]
\rowcolor{band}\multicolumn{6}{l}{\textbf{\textit{(c) VIIRS deployment: 2019-09 to 2024-08}}} \\
\rowcolor{avgrow}Seasonal climatology & baseline & $-$0.0680\std{.0112} & 0.440 & 0.387 & 0.273 \\
SimVP & zero-shot & $-$0.0103\std{.0109} & \cellcolor{beat}\textbf{0.575} & \cellcolor{beat}\textbf{0.427} & \cellcolor{beat}0.309 \\
 & fine-tuned & $-$0.0026\std{.0075} & \cellcolor{beat}0.463 & \cellcolor{beat}0.413 & \cellcolor{beat}\textbf{0.314} \\
exPreCast & zero-shot & $-$0.0102\std{.0234} & \cellcolor{beat}0.519 & \cellcolor{beat}0.407 & 0.186 \\
 & fine-tuned & \cellcolor{beat}\textbf{+0.0100}\std{.0065} & 0.434 & 0.373 & 0.222 \\
\bottomrule
\end{tabular}
\end{adjustbox}
\caption{\textbf{Transfer from MODIS to VIIRS} (seed 42). $\Delta$CSI is relative to persistence on the sensor being tested. $\pm$ is the spread over folds, or between fold models in (c). Shaded: above persistence for $\Delta$CSI and above seasonal climatology elsewhere. Bold: best learned setting in the block.}
\label{tab:sensor}
\end{table}

\paragraph{Cross-sensor transfer to VIIRS.} Fine-tuning carries the map skill over to VIIRS, the sensor that operational forecasts will use, since MODIS on Aqua is drifting from its orbit and will stop collecting science data~\cite{nasa_modis_viirs}. We tested the MODIS-trained SimVP and exPreCast with VIIRS bloom maps~\cite{yao2023viirs} as inputs and labels, keeping all other inputs (\cref{tab:sensor}), on the 8 test seasons since 2012 and on a deployment period from September 2019 to August 2024 after all training data. Zero-shot models are applied without retraining, and fine-tuned models are trained for up to 10 more epochs on VIIRS training seasons (\cref{sec:supp_sensor}). Zero-shot, both models fall below VIIRS persistence ($\Delta$CSI $-0.015$ and $-0.017$, against $+0.009$ and $+0.008$ on MODIS for the same seasons), partly because VIIRS bloom maps change more slowly, which makes persistence harder to beat. Fine-tuning restores $\Delta$CSI to $-0.002$ and $+0.006$, and to $-0.003$ and $+0.010$ in deployment, while it lowers T1 onset F1 in deployment from 0.575 to 0.463 for SimVP and from 0.519 to 0.434 for exPreCast. With one seed and few seasons the intervals are wide, but a sensor change can move map scores and warnings in opposite directions.

\vspace{-5pt}
\section{Limitations and Opportunities}
\label{sec:discussion}
\vspace{-5pt}

\vspace{-5pt}
\paragraph{Limitations.} 
RedTideBench focuses on \emph{K.~brevis} blooms
on the West Florida Shelf, and its findings may
not generalize to other species or coastal regions.
The satellite-derived labels capture surface blooms
but are affected by cloud cover, detection errors,
and limited information on subsurface blooms.
In particular, bloom-free conditions are defined
by the absence of detected blooms under partial
observation, which introduces uncertainty into
emergence timing and coastal onset evaluation.
Although the main T2 findings remain consistent
when restricting evaluation to well-observed
preceding weeks or larger blooms
(\cref{sec:supp_data}), the limited number of
emergence events constrains statistical power.
Moreover, source ablations and cross-sensor
experiments use a single random seed, while
driver substitution is evaluated only for T2.
These analyses provide diagnostic evidence
rather than definitive explanations of model
behavior.

\vspace{-5pt}
\paragraph{Opportunities.} Because additional inputs yield no consistent gain (\cref{sec:limits}), a key direction is to develop models that capture event-specific environmental dynamics beyond recurring seasonal patterns. Oceanographic
studies have linked interactions between the
Loop Current and the West Florida Shelf, as
well as upwelling and subsurface transport,
to bloom development and coastal accumulation
~\cite{weisberg2025coordinated,liu2016offshore}.
Incorporating such physical processes through
transport-aware representations or
physics-guided learning may help models
better forecast bloom development and termination processes ~\cite{liu2022termination}.
Another direction is to account explicitly
for observation uncertainty when learning
from sparse bloom events.
RedTideBench provides a testbed for examining
whether these approaches can achieve more
reliable gains beyond persistence and climatology.

\section{Conclusion}
\label{sec:conclusion}

We introduced RedTideBench, a multi-source benchmark for weekly forecasting and early warning of harmful algal blooms on the West Florida Shelf, built on MODIS bloom maps and tested for transfer to VIIRS. It scores tracking existing blooms and forecasting when and where new ones emerge separately. Learned models capture what persists and what recurs, and the best of them beat persistence in tracking, but no model leads on both tasks, and the best tracking forecast closes about 5\% of the gap to a perfect forecast. More data sources and true future drivers do not close this gap, and the models read mainly the season from the drivers, not the conditions of each year. Learning what makes each year distinct from few events is the open challenge that RedTideBench poses.

\section*{LLM Usage Statement}
We used a large language model (Claude, Anthropic) to improve the wording and clarity of the paper and to format its tables and figures. All content, analyses and conclusions are the authors' own, and the authors reviewed and approved every edit.

{
    \small
    \bibliographystyle{ieeenat_fullname}
    \bibliography{main}

\begin{thebibliography}{55}
\providecommand{\natexlab}[1]{#1}
\providecommand{\url}[1]{\texttt{#1}}
\expandafter\ifx\csname urlstyle\endcsname\relax
  \providecommand{\doi}[1]{doi: #1}\else
  \providecommand{\doi}{doi: \begingroup \urlstyle{rm}\Url}\fi

\bibitem[Alvarez et~al.(2024)Alvarez, Brown, Garcia~Diaz, O'Leary, and Sol{\'\i}s]{alvarez2024nonlinear}
Sergio Alvarez, Christina~E Brown, Marc Garcia~Diaz, Heather O'Leary, and Daniel Sol{\'\i}s.
\newblock Non-linear impacts of harmful algae blooms on the coastal tourism economy.
\newblock \emph{Journal of Environmental Management}, 351:\penalty0 119811, 2024.

\bibitem[Benson et~al.(2024)Benson, Robin, Requena-Mesa, Alonso, Carvalhais, Cort{\'e}s, Gao, Linscheid, Weynants, and Reichstein]{benson2024green}
Vitus Benson, Claire Robin, Christian Requena-Mesa, Lazaro Alonso, Nuno Carvalhais, Jos{\'e} Cort{\'e}s, Zhihan Gao, Nora Linscheid, M{\'e}lanie Weynants, and Markus Reichstein.
\newblock Multi-modal learning for geospatial vegetation forecasting.
\newblock In \emph{2024 IEEE/CVF Conference on Computer Vision and Pattern Recognition (CVPR)}, pages 27788--27799, 2024.

\bibitem[Bi et~al.(2023)Bi, Xie, Zhang, Chen, Gu, and Tian]{bi2023pangu}
Kaifeng Bi, Lingxi Xie, Hengheng Zhang, Xin Chen, Xiaotao Gu, and Qi Tian.
\newblock Accurate medium-range global weather forecasting with {3D} neural networks.
\newblock \emph{Nature}, 619\penalty0 (7970):\penalty0 533--538, 2023.

\bibitem[Bnoussaad et~al.(2026)Bnoussaad, Cherif, Pinto, Neves, Silva, and Bernardino]{bnoussaad2026pseudo}
Ayman Bnoussaad, El~Khalil Cherif, Ligia Pinto, Ramiro Neves, Alexandra~D Silva, and Alexandre Bernardino.
\newblock Predicting \emph{Pseudo-nitzschia} harmful algal blooms along the {Portuguese} coast using satellite-derived predictors.
\newblock \emph{arXiv preprint arXiv:2607.07834}, 2026.

\bibitem[Breiman(2001)]{breiman2001random}
Leo Breiman.
\newblock Random forests.
\newblock \emph{Machine Learning}, 45\penalty0 (1):\penalty0 5--32, 2001.

\bibitem[Cai et~al.(2026)Cai, Sun, Wang, Yang, and Wu]{cai2026pfgnet}
Xinyong Cai, Changbin Sun, Yong Wang, Hongyu Yang, and Yuankai Wu.
\newblock {PFGNet}: A fully convolutional frequency-guided peripheral gating network for efficient spatiotemporal predictive learning.
\newblock In \emph{Proceedings of the IEEE/CVF Conference on Computer Vision and Pattern Recognition (CVPR)}, pages 38848--38858, 2026.

\bibitem[Chassignet et~al.(2007)Chassignet, Hurlburt, Smedstad, Halliwell, Hogan, Wallcraft, Baraille, and Bleck]{chassignet2007hycom}
Eric~P. Chassignet, Harley~E. Hurlburt, Ole~Martin Smedstad, George~R. Halliwell, Patrick~J. Hogan, Alan~J. Wallcraft, Remy Baraille, and Rainer Bleck.
\newblock The {HYCOM} ({HYbrid Coordinate Ocean Model}) data assimilative system.
\newblock \emph{Journal of Marine Systems}, 65\penalty0 (1--4):\penalty0 60--83, 2007.

\bibitem[Cox(1958)]{cox1958regression}
David~R Cox.
\newblock The regression analysis of binary sequences.
\newblock \emph{Journal of the Royal Statistical Society Series B: Statistical Methodology}, 20\penalty0 (2):\penalty0 215--232, 1958.

\bibitem[{DrivenData}(2023)]{drivendata2023ticktickbloom}
{DrivenData}.
\newblock Tick tick bloom: Harmful algal bloom detection challenge.
\newblock \url{https://www.drivendata.org/competitions/143/tick-tick-bloom/}, 2023.

\bibitem[Friedman(2001)]{friedman2001greedy}
Jerome~H Friedman.
\newblock Greedy function approximation: A gradient boosting machine.
\newblock \emph{The Annals of Statistics}, 29\penalty0 (5):\penalty0 1189--1232, 2001.

\bibitem[{GEBCO Bathymetric Compilation Group 2026}(2026)]{gebco2026}
{GEBCO Bathymetric Compilation Group 2026}.
\newblock The {GEBCO\_2026} grid, a continuous terrain model for oceans and land at 15 arc-second intervals.
\newblock \url{https://doi.org/10.5285/4f68d5c7-45eb-f999-e063-7086abc036fa}, 2026.

\bibitem[Gerard et~al.(2023)Gerard, Zhao, and Sullivan]{gerard2023wildfirespreadts}
Sebastian Gerard, Yu Zhao, and Josephine Sullivan.
\newblock {WildfireSpreadTS}: A dataset of multi-modal time series for wildfire spread prediction.
\newblock In \emph{Advances in Neural Information Processing Systems}, pages 74515--74529, 2023.

\bibitem[Geurts et~al.(2006)Geurts, Ernst, and Wehenkel]{geurts2006extremely}
Pierre Geurts, Damien Ernst, and Louis Wehenkel.
\newblock Extremely randomized trees.
\newblock \emph{Machine Learning}, 63\penalty0 (1):\penalty0 3--42, 2006.

\bibitem[Glibert et~al.(2025)Glibert, Heil, and Li]{glibert2025redtides}
Patricia~M Glibert, Cynthia~A Heil, and Ming Li.
\newblock More sustained, more severe blooms and shifting monthly patterns of the toxigenic dinoflagellate karenia brevis on the west florida shelf.
\newblock \emph{Harmful Algae}, 150:\penalty0 102967, 2025.

\bibitem[Hersbach et~al.(2020)Hersbach, Bell, Berrisford, Hirahara, Horányi, Muñoz-Sabater, Nicolas, Peubey, Radu, Schepers, Simmons, Soci, Abdalla, Abellan, Balsamo, Bechtold, Biavati, Bidlot, Bonavita, De~Chiara, Dahlgren, Dee, Diamantakis, Dragani, Flemming, Forbes, Fuentes, Geer, Haimberger, Healy, Hogan, Hólm, Janisková, Keeley, Laloyaux, Lopez, Lupu, Radnoti, de~Rosnay, Rozum, Vamborg, Villaume, and Thépaut]{hersbach2020era5}
Hans Hersbach, Bill Bell, Paul Berrisford, Shoji Hirahara, András Horányi, Joaquín Muñoz-Sabater, Julien Nicolas, Carole Peubey, Raluca Radu, Dinand Schepers, Adrian Simmons, Cornel Soci, Saleh Abdalla, Xavier Abellan, Gianpaolo Balsamo, Peter Bechtold, Gionata Biavati, Jean Bidlot, Massimo Bonavita, Giovanna De~Chiara, Per Dahlgren, Dick Dee, Michail Diamantakis, Rossana Dragani, Johannes Flemming, Richard Forbes, Manuel Fuentes, Alan Geer, Leo Haimberger, Sean Healy, Robin~J. Hogan, Elías Hólm, Marta Janisková, Sarah Keeley, Patrick Laloyaux, Philippe Lopez, Cristina Lupu, Gabor Radnoti, Patricia de Rosnay, Iryna Rozum, Freja Vamborg, Sebastien Villaume, and Jean-Noël Thépaut.
\newblock The {ERA5} global reanalysis.
\newblock \emph{Quarterly Journal of the Royal Meteorological Society}, 146\penalty0 (730):\penalty0 1999--2049, 2020.

\bibitem[Hersbach et~al.(2023)Hersbach, Bell, Berrisford, Biavati, Horányi, Muñoz~Sabater, Nicolas, Peubey, Radu, Rozum, Schepers, Simmons, Soci, Dee, and Thépaut]{hersbach2023era5cds}
Hans Hersbach, Bill Bell, Paul Berrisford, Gionata Biavati, András Horányi, Joaquín Muñoz~Sabater, Julien Nicolas, Carole Peubey, Raluca Radu, Iryna Rozum, Dinand Schepers, Adrian Simmons, Cornel Soci, Dick Dee, and Jean-Noël Thépaut.
\newblock {ERA5} hourly data on single levels from 1940 to present.
\newblock Copernicus Climate Change Service (C3S) Climate Data Store (CDS), \url{https://doi.org/10.24381/cds.adbb2d47}, 2023.

\bibitem[Hill et~al.(2020)Hill, Kumar, Temimi, and Bull]{hill2020habnet}
Paul~R Hill, Anurag Kumar, Marouane Temimi, and David~R Bull.
\newblock {HABNet}: Machine learning, remote sensing-based detection of harmful algal blooms.
\newblock \emph{IEEE Journal of Selected Topics in Applied Earth Observations and Remote Sensing}, 13:\penalty0 3229--3239, 2020.

\bibitem[Hu et~al.(2022)Hu, Yao, Cannizzaro, Garrett, Harper, Markley, Villac, and Hubbard]{hu2022patterns}
Chuanmin Hu, Yao Yao, Jennifer~P Cannizzaro, Matt Garrett, Mary Harper, Laura Markley, Celia Villac, and Katherine Hubbard.
\newblock \emph{Karenia brevis} bloom patterns on the west {F}lorida shelf between 2003 and 2019: Integration of field and satellite observations.
\newblock \emph{Harmful Algae}, 117:\penalty0 102289, 2022.

\bibitem[Huffman et~al.(2020)Huffman, Bolvin, Braithwaite, Hsu, Joyce, Kidd, Nelkin, Sorooshian, Stocker, Tan, Wolff, and Xie]{huffman2020imerg}
George~J. Huffman, David~T. Bolvin, Dan Braithwaite, Kuo-Lin Hsu, Robert~J. Joyce, Christopher Kidd, Eric~J. Nelkin, Soroosh Sorooshian, Erich~F. Stocker, Jackson Tan, David~B. Wolff, and Pingping Xie.
\newblock Integrated multi-satellite retrievals for the global precipitation measurement ({GPM}) mission ({IMERG}).
\newblock In \emph{Satellite Precipitation Measurement}, pages 343--353. Springer, 2020.

\bibitem[Huffman et~al.(2023)Huffman, Stocker, Bolvin, Nelkin, and Tan]{huffman2023imergv07}
George~J. Huffman, Erich~F. Stocker, David~T. Bolvin, Eric~J. Nelkin, and Jackson Tan.
\newblock {GPM IMERG} final precipitation {L3} 1 day 0.1 degree x 0.1 degree {V07}.
\newblock NASA Goddard Earth Sciences Data and Information Services Center (GES DISC), \url{https://doi.org/10.5067/GPM/IMERGDF/DAY/07}, 2023.
\newblock Edited by Andrey Savtchenko.

\bibitem[Izadi et~al.(2021)Izadi, Sultan, El~Kadiri, Ghannadi, and Abdelmohsen]{izadi2021remote}
Moein Izadi, Mohamed Sultan, Racha El~Kadiri, Amin Ghannadi, and Karem Abdelmohsen.
\newblock A remote sensing and machine learning-based approach to forecast the onset of harmful algal bloom.
\newblock \emph{Remote Sensing}, 13\penalty0 (19):\penalty0 3863, 2021.

\bibitem[Kondylatos et~al.(2023)Kondylatos, Prapas, Camps-Valls, and Papoutsis]{kondylatos2023mesogeos}
Spyridon Kondylatos, Ioannis Prapas, Gustau Camps-Valls, and Ioannis Papoutsis.
\newblock Mesogeos: A multi-purpose dataset for data-driven wildfire modeling in the {M}editerranean.
\newblock In \emph{Advances in Neural Information Processing Systems}, pages 50661--50676, 2023.

\bibitem[Lam et~al.(2023)Lam, Sanchez-Gonzalez, Willson, Wirnsberger, Fortunato, Alet, Ravuri, Ewalds, Eaton-Rosen, Hu, Merose, Hoyer, Holland, Vinyals, Stott, Pritzel, Mohamed, and Battaglia]{lam2023graphcast}
Remi Lam, Alvaro Sanchez-Gonzalez, Matthew Willson, Peter Wirnsberger, Meire Fortunato, Ferran Alet, Suman Ravuri, Timo Ewalds, Zach Eaton-Rosen, Weihua Hu, Alexander Merose, Stephan Hoyer, George Holland, Oriol Vinyals, Jacklynn Stott, Alexander Pritzel, Shakir Mohamed, and Peter Battaglia.
\newblock Learning skillful medium-range global weather forecasting.
\newblock \emph{Science}, 382\penalty0 (6677):\penalty0 1416--1421, 2023.

\bibitem[Landsea and Franklin(2013)]{landsea2013hurdat2}
Christopher~W. Landsea and James~L. Franklin.
\newblock Atlantic hurricane database uncertainty and presentation of a new database format.
\newblock \emph{Monthly Weather Review}, 141\penalty0 (10):\penalty0 3576--3592, 2013.

\bibitem[Le~Guen and Thome(2020)]{leguen2020phydnet}
Vincent Le~Guen and Nicolas Thome.
\newblock Disentangling physical dynamics from unknown factors for unsupervised video prediction.
\newblock In \emph{Proceedings of the IEEE/CVF Conference on Computer Vision and Pattern Recognition (CVPR)}, pages 11471--11481, 2020.

\bibitem[Li et~al.(2021)Li, Glibert, and Lyubchich]{li2021machine}
Marvin~F Li, Patricia~M Glibert, and Vyacheslav Lyubchich.
\newblock Machine learning classification algorithms for predicting \emph{Karenia brevis} blooms on the {W}est {F}lorida {S}helf.
\newblock \emph{Journal of Marine Science and Engineering}, 9\penalty0 (9):\penalty0 999, 2021.

\bibitem[Li et~al.(2024)Li, Li, Li, Wang, Ji, Wang, Zuo, Guo, Zhang, Wang, and Lin]{li2024sim2real}
Yanzhi Li, Keqiu Li, Guohui Li, Zumin Wang, Changqing Ji, Lubo Wang, Die Zuo, Qing Guo, Feng Zhang, Manyu Wang, and Di Lin.
\newblock {Sim2Real-Fire}: A multi-modal simulation dataset for forecast and backtracking of real-world forest fire.
\newblock In \emph{Advances in Neural Information Processing Systems}, pages 1428--1442, 2024.

\bibitem[Liu et~al.(2016)Liu, Weisberg, Lenes, Zheng, Hubbard, and Walsh]{liu2016offshore}
Yonggang Liu, Robert~H Weisberg, Jason~M Lenes, Lianyuan Zheng, Katherine Hubbard, and John~J Walsh.
\newblock Offshore forcing on the “pressure point” of the west florida shelf: Anomalous upwelling and its influence on harmful algal blooms.
\newblock \emph{Journal of Geophysical Research: Oceans}, 121\penalty0 (8):\penalty0 5501--5515, 2016.

\bibitem[Liu et~al.(2022)Liu, Weisberg, Zheng, Heil, and Hubbard]{liu2022termination}
Yonggang Liu, Robert~H Weisberg, Lianyuan Zheng, Cynthia~A Heil, and Katherine~A Hubbard.
\newblock Termination of the 2018 {F}lorida red tide event: A tracer model perspective.
\newblock \emph{Estuarine, Coastal and Shelf Science}, 272:\penalty0 107901, 2022.

\bibitem[Liu et~al.(2023)Liu, Weisberg, Zheng, Hubbard, Muhlbach, Garrett, Hu, Cannizzaro, Xie, Chen, John, and Liu]{liu2023short}
Yonggang Liu, Robert~H Weisberg, Lianyuan Zheng, Katherine~A Hubbard, Eric~G Muhlbach, Matthew~J Garrett, Chuanmin Hu, Jennifer~P Cannizzaro, Yuyuan Xie, Jing Chen, Sebin John, and Laura~Y Liu.
\newblock Short-term forecast of karenia brevis trajectory on the west florida shelf.
\newblock \emph{Deep Sea Research Part II: Topical Studies in Oceanography}, 212:\penalty0 105335, 2023.

\bibitem[Markov et~al.(2026)Markov, Ailuro, Van~Gool, Schindler, and Paudel]{markov2026firescope}
Mario Markov, Stefan Ailuro, Luc Van~Gool, Konrad Schindler, and Danda~Pani Paudel.
\newblock {FireScope}: Wildfire risk raster prediction with a chain-of-thought oracle.
\newblock In \emph{Proceedings of the IEEE/CVF Conference on Computer Vision and Pattern Recognition (CVPR)}, pages 34795--34805, 2026.

\bibitem[Medina et~al.(2022)Medina, Kaplan, Milbrandt, Tomasko, Huffaker, and Angelini]{medina2022nitrogen}
Miles Medina, David Kaplan, Eric~C. Milbrandt, Dave Tomasko, Ray Huffaker, and Christine Angelini.
\newblock Nitrogen-enriched discharges from a highly managed watershed intensify red tide ({Karenia brevis}) blooms in southwest {Florida}.
\newblock \emph{Science of The Total Environment}, 827:\penalty0 154149, 2022.

\bibitem[Medina et~al.(2024)Medina, Julian~II, Chin, and Davis]{medina2024early}
Miles Medina, Paul Julian~II, Nicholas Chin, and Stephen~E Davis.
\newblock An early-warning forecast model for red tide (\emph{Karenia brevis}) blooms on the southwest coast of {F}lorida.
\newblock \emph{Harmful Algae}, 139:\penalty0 102729, 2024.

\bibitem[{NASA LAADS DAAC}(2026)]{nasa_modis_viirs}
{NASA LAADS DAAC}.
\newblock {MODIS} to {VIIRS} transition.
\newblock \url{https://ladsweb.modaps.eosdis.nasa.gov/learn/modis-to-viirs-transition/}, 2026.
\newblock Accessed November 2026.

\bibitem[{NOAA National Centers for Coastal Ocean Science}(2021)]{noaa2021habforecast}
{NOAA National Centers for Coastal Ocean Science}.
\newblock The {Gulf of Mexico} harmful algal bloom forecast: Providing information and forecasts on \emph{Karenia brevis} (red tide) in the {Gulf of Mexico}.
\newblock Product guide, revised 3 May 2021, 2021.

\bibitem[Pedregosa et~al.(2011)Pedregosa, Varoquaux, Gramfort, Michel, Thirion, Grisel, Blondel, Prettenhofer, Weiss, Dubourg, Vanderplas, Passos, Cournapeau, Brucher, Perrot, and Duchesnay]{pedregosa2011scikit}
Fabian Pedregosa, Ga{\"e}l Varoquaux, Alexandre Gramfort, Vincent Michel, Bertrand Thirion, Olivier Grisel, Mathieu Blondel, Peter Prettenhofer, Ron Weiss, Vincent Dubourg, Jake Vanderplas, Alexandre Passos, David Cournapeau, Matthieu Brucher, Matthieu Perrot, and {\'E}douard Duchesnay.
\newblock Scikit-learn: Machine learning in {P}ython.
\newblock \emph{Journal of Machine Learning Research}, 12:\penalty0 2825--2830, 2011.

\bibitem[Rasp et~al.(2020)Rasp, Dueben, Scher, Weyn, Mouatadid, and Thuerey]{rasp2020weatherbench}
Stephan Rasp, Peter~D Dueben, Sebastian Scher, Jonathan~A Weyn, Soukayna Mouatadid, and Nils Thuerey.
\newblock {WeatherBench}: A benchmark data set for data-driven weather forecasting.
\newblock \emph{Journal of Advances in Modeling Earth Systems}, 12\penalty0 (11):\penalty0 e2020MS002203, 2020.

\bibitem[Read et~al.(2017)Read, Carr, De~Cicco, Dugan, Hanson, Hart, Kreft, Read, and Winslow]{read2017wqp}
Emily~K. Read, Lindsay Carr, Laura De~Cicco, Hilary~A. Dugan, Paul~C. Hanson, Julia~A. Hart, James Kreft, Jordan~S. Read, and Luke~A. Winslow.
\newblock Water quality data for national-scale aquatic research: The {Water Quality Portal}.
\newblock \emph{Water Resources Research}, 53\penalty0 (2):\penalty0 1735--1745, 2017.

\bibitem[Requena-Mesa et~al.(2021)Requena-Mesa, Benson, Reichstein, Runge, and Denzler]{requena2021earthnet}
Christian Requena-Mesa, Vitus Benson, Markus Reichstein, Jakob Runge, and Joachim Denzler.
\newblock {EarthNet2021}: A large-scale dataset and challenge for {E}arth surface forecasting as a guided video prediction task.
\newblock In \emph{2021 IEEE/CVF Conference on Computer Vision and Pattern Recognition Workshops (CVPRW)}, pages 1132--1142, 2021.

\bibitem[Roberts et~al.(2017)Roberts, Bahn, Ciuti, Boyce, Elith, Guillera-Arroita, Hauenstein, Lahoz-Monfort, Schr{\"o}der, Thuiller, Warton, Wintle, Hartig, and Dormann]{roberts2017cross}
David~R Roberts, Volker Bahn, Simone Ciuti, Mark~S Boyce, Jane Elith, Gurutzeta Guillera-Arroita, Severin Hauenstein, Jos{\'e}~J Lahoz-Monfort, Boris Schr{\"o}der, Wilfried Thuiller, David~I Warton, Brendan~A Wintle, Florian Hartig, and Carsten~F Dormann.
\newblock Cross-validation strategies for data with temporal, spatial, hierarchical, or phylogenetic structure.
\newblock \emph{Ecography}, 40\penalty0 (8):\penalty0 913--929, 2017.

\bibitem[Sainte Fare~Garnot and Landrieu(2021)]{garnot2021utae}
Vivien Sainte Fare~Garnot and Loic Landrieu.
\newblock Panoptic segmentation of satellite image time series with convolutional temporal attention networks.
\newblock In \emph{2021 IEEE/CVF International Conference on Computer Vision (ICCV)}, pages 4852--4861, 2021.

\bibitem[Schloer and H{\"a}nsch(2025)]{schloer2025cyanohab}
Conrad Schloer and Ronny H{\"a}nsch.
\newblock Harmful cyanobacterial bloom detection using deep learning and {Sentinel-2} imagery.
\newblock \emph{IEEE Journal of Selected Topics in Applied Earth Observations and Remote Sensing}, 18:\penalty0 29315--29325, 2025.

\bibitem[Shi et~al.(2015)Shi, Chen, Wang, Yeung, Wong, and Woo]{shi2015convlstm}
Xingjian Shi, Zhourong Chen, Hao Wang, Dit-Yan Yeung, Wai-Kin Wong, and Wang-chun Woo.
\newblock Convolutional {LSTM} network: A machine learning approach for precipitation nowcasting.
\newblock In \emph{Advances in Neural Information Processing Systems}, 2015.

\bibitem[Song et~al.(2026)Song, Chang, and Hong]{song2026exprecast}
Changhoon Song, Teng-Yuan Chang, and Youngjoon Hong.
\newblock Extreme weather nowcasting via local precipitation pattern prediction.
\newblock In \emph{International Conference on Learning Representations (ICLR)}, 2026.

\bibitem[Stumpf et~al.(2009)Stumpf, Tomlinson, Calkins, Kirkpatrick, Fisher, Nierenberg, Currier, and Wynne]{stumpf2009skill}
Richard~P. Stumpf, Michelle~C. Tomlinson, Julie~A. Calkins, Barbara Kirkpatrick, Kathleen Fisher, Kate Nierenberg, Robert Currier, and Timothy~T. Wynne.
\newblock Skill assessment for an operational algal bloom forecast system.
\newblock \emph{Journal of Marine Systems}, 76\penalty0 (1-2):\penalty0 151--161, 2009.

\bibitem[Tan et~al.(2023{\natexlab{a}})Tan, Gao, Wu, Xu, Xia, Li, and Li]{tan2023tau}
Cheng Tan, Zhangyang Gao, Lirong Wu, Yongjie Xu, Jun Xia, Siyuan Li, and Stan~Z Li.
\newblock Temporal attention unit: Towards efficient spatiotemporal predictive learning.
\newblock In \emph{2023 IEEE/CVF Conference on Computer Vision and Pattern Recognition (CVPR)}, pages 18770--18782, 2023{\natexlab{a}}.

\bibitem[Tan et~al.(2023{\natexlab{b}})Tan, Li, Gao, Guan, Wang, Liu, Wu, and Li]{tan2023openstl}
Cheng Tan, Siyuan Li, Zhangyang Gao, Wenfei Guan, Zedong Wang, Zicheng Liu, Lirong Wu, and Stan~Z Li.
\newblock {OpenSTL}: A comprehensive benchmark of spatio-temporal predictive learning.
\newblock In \emph{Advances in Neural Information Processing Systems}, pages 69819--69831, 2023{\natexlab{b}}.

\bibitem[Tan et~al.(2025)Tan, Gao, Li, and Li]{tan2025simvpv2}
Cheng Tan, Zhangyang Gao, Siyuan Li, and Stan~Z Li.
\newblock {SimVPv2}: Towards simple yet powerful spatiotemporal predictive learning.
\newblock \emph{IEEE Transactions on Multimedia}, 27:\penalty0 5170--5184, 2025.

\bibitem[Tang et~al.(2026)Tang, Qi, Li, Ma, and Yang]{tang2026predformer}
Yujin Tang, Lu Qi, Xiangtai Li, Chao Ma, and Ming-Hsuan Yang.
\newblock Video prediction transformers without recurrence or convolution.
\newblock \emph{Transactions on Machine Learning Research}, 2026.

\bibitem[{U.S. Geological Survey}(2026)]{usgs_nwis}
{U.S. Geological Survey}.
\newblock {USGS} water data for the nation.
\newblock \url{https://doi.org/10.5066/F7P55KJN}, 2026.
\newblock Accessed October 2026.

\bibitem[Wang et~al.(2017)Wang, Long, Wang, Gao, and Yu]{wang2017predrnn}
Yunbo Wang, Mingsheng Long, Jianmin Wang, Zhifeng Gao, and Philip~S Yu.
\newblock {PredRNN}: Recurrent neural networks for predictive learning using spatiotemporal {LSTMs}.
\newblock In \emph{Advances in Neural Information Processing Systems}, 2017.

\bibitem[Weisberg and Liu(2025)]{weisberg2025coordinated}
Robert~H Weisberg and Yonggang Liu.
\newblock Coordinated observing and modeling of the {W}est {F}lorida {S}helf with harmful algal bloom application.
\newblock \emph{Oceanography}, 38\penalty0 (1):\penalty0 72--75, 2025.

\bibitem[Weisberg et~al.(2019)Weisberg, Liu, Lembke, Hu, Hubbard, and Garrett]{weisberg2019jgr}
Robert~H Weisberg, Yonggang Liu, Chad Lembke, Chuanmin Hu, Katherine~A Hubbard, and Mathew Garrett.
\newblock The coastal ocean circulation influence on the 2018 {W}est {F}lorida {S}helf {K}. brevis red tide bloom.
\newblock \emph{Journal of Geophysical Research: Oceans}, 124\penalty0 (4):\penalty0 2501--2512, 2019.

\bibitem[Xu et~al.(2025)Xu, Chen, Guo, Huang, Wu, Shi, Zhang, and Guo]{xu2025mfoghub}
Mengqiu Xu, Kaixin Chen, Heng Guo, Yixiang Huang, Ming Wu, Zhenwei Shi, Chuang Zhang, and Jun Guo.
\newblock {MFogHub}: Bridging multi-regional and multi-satellite data for global marine fog detection and forecasting.
\newblock In \emph{2025 IEEE/CVF Conference on Computer Vision and Pattern Recognition (CVPR)}, pages 12637--12646, 2025.

\bibitem[Yao et~al.(2023)Yao, Hu, Cannizzaro, Barnes, English, Xie, Hubbard, and Wang]{yao2023viirs}
Yao Yao, Chuanmin Hu, Jennifer~P Cannizzaro, Brian~B Barnes, David~C English, Yuyuan Xie, Katherine Hubbard, and Menghua Wang.
\newblock Detection of \emph{Karenia brevis} red tides on the {W}est {F}lorida {S}helf using {VIIRS} observations: Accounting for spatial coherence with artificial intelligence.
\newblock \emph{Remote Sensing of Environment}, 298:\penalty0 113833, 2023.

\end{thebibliography}
}

\raggedbottom
\renewcommand{\topfraction}{0.9}\renewcommand{\bottomfraction}{0.8}\renewcommand{\textfraction}{0.07}
\renewcommand{\floatpagefraction}{0.8}\setcounter{topnumber}{3}\setcounter{bottomnumber}{2}\setcounter{totalnumber}{4}
\renewcommand{\dbltopfraction}{0.9}\renewcommand{\dblfloatpagefraction}{0.8}\setcounter{dbltopnumber}{3} %
\makeatletter\setlength{\@fptop}{0pt}\setlength{\@fpsep}{14pt plus 4pt}\setlength{\@dblfptop}{0pt}\setlength{\@dblfpsep}{14pt plus 4pt}\makeatother %
\clearpage
\twocolumn[\begin{center}{\Large\textbf{\thetitle}\\[0.5em]Supplementary Material}\end{center}\vspace{1em}]
\setcounter{section}{0}
\renewcommand{\thesection}{\Alph{section}}
\renewcommand{\theHsection}{supp.\Alph{section}}
\crefname{appendix}{Appendix}{Appendices}
\Crefname{appendix}{Appendix}{Appendices}
\crefalias{section}{appendix}
\setcounter{table}{0}
\renewcommand{\thetable}{S\arabic{table}}
\renewcommand{\theHtable}{supp.\arabic{table}}
\setcounter{figure}{0}
\renewcommand{\thefigure}{S\arabic{figure}}
\renewcommand{\theHfigure}{supp.\arabic{figure}}
\setcounter{equation}{0}
\renewcommand{\theequation}{S\arabic{equation}}
\renewcommand{\theHequation}{supp.\arabic{equation}}

This supplement gives the evidence behind each part of the main text, so that its numbers can be traced and reproduced: the data for \cref{sec:dataset} (\cref{sec:supp_data}), the models and training for \cref{sec:protocol} (\cref{sec:supp_models}), the warning and emergence scores for \cref{sec:results} (\cref{sec:supp_warning}), the input variants and the cross-sensor test for \cref{sec:limits} (\cref{sec:supp_variants,sec:supp_sensor}), the per-fold and per-seed results for \cref{sec:results} (\cref{sec:supp_folds}), the driver-swap test for \cref{sec:limits} (\cref{sec:supp_prior}), and more example forecasts for \cref{fig:qual} (\cref{sec:supp_examples}).

\section{Data}
\label{sec:supp_data}

This section documents what a model sees and what it is scored on, behind the dataset of \cref{sec:dataset} and its finding that the satellite labels track real blooms: the study area and coastal segments, the 23 input channels, the two bloom label products, the field validation of the labels, and the columns of \cref{tab:datasets}.

\begin{figure}[!htbp]
\centering
\includegraphics[width=\linewidth]{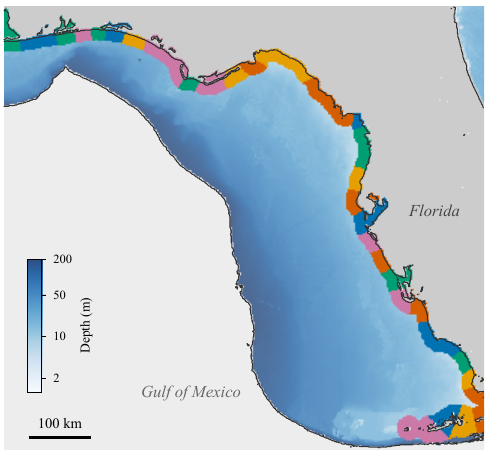}
\caption{\textbf{Study area.} The West Florida Shelf shallower than 200\,m (blue, shaded by depth) on the $880\times770$ grid at 1\,km, and the 41 coastal segments used for warnings (alternating colors). Land is dark gray and deeper water light gray.}
\label{fig:area}
\end{figure}

\paragraph{Study area and coastal segments.} \cref{fig:area} shows the evaluation domain, the shelf shallower than 200\,m, and the 41 coastal segments used to score warnings. The segments cover a 20\,km coastal band and are about 30\,km long.

\begin{figure*}[p]
\centering
\includegraphics[width=\linewidth]{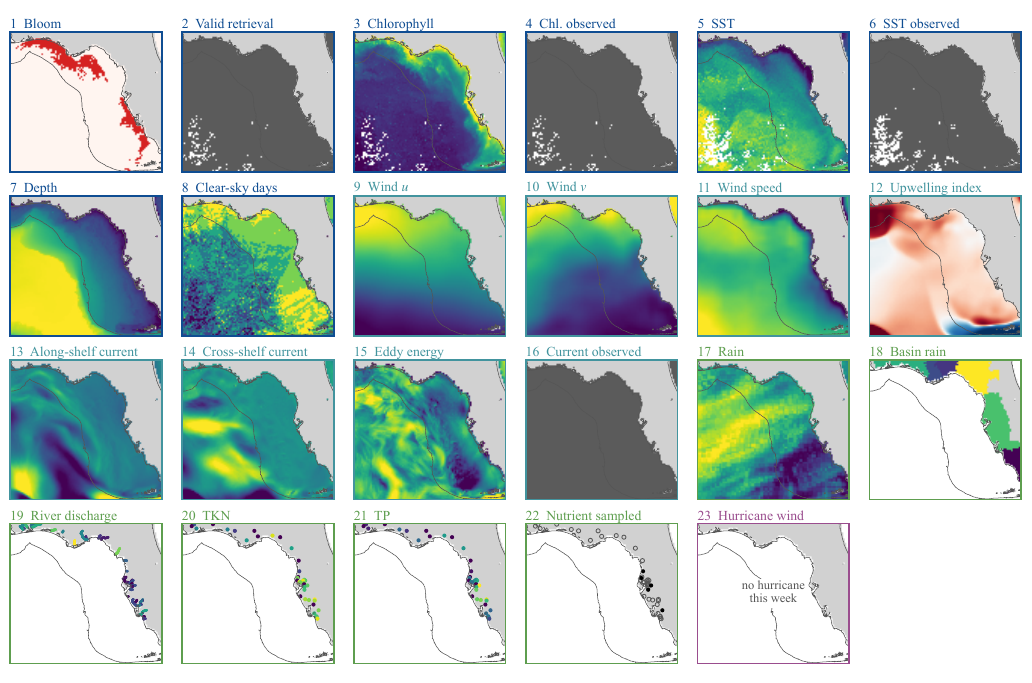}
\caption{\textbf{All 23 input channels} on 27 October 2018 (the T1 example of \cref{fig:teaser}), numbered as in \cref{tab:sources} and framed in source-group color. Tiles have their own color ranges and show patterns, not magnitudes. Masks are dark where data exist. Discharge and nutrients sit at river and gauge pixels, and filled circles in tile 22 mark this week's samples.}
\label{fig:gallery}
\end{figure*}

\begin{figure*}[p]
\centering
\includegraphics[width=\linewidth]{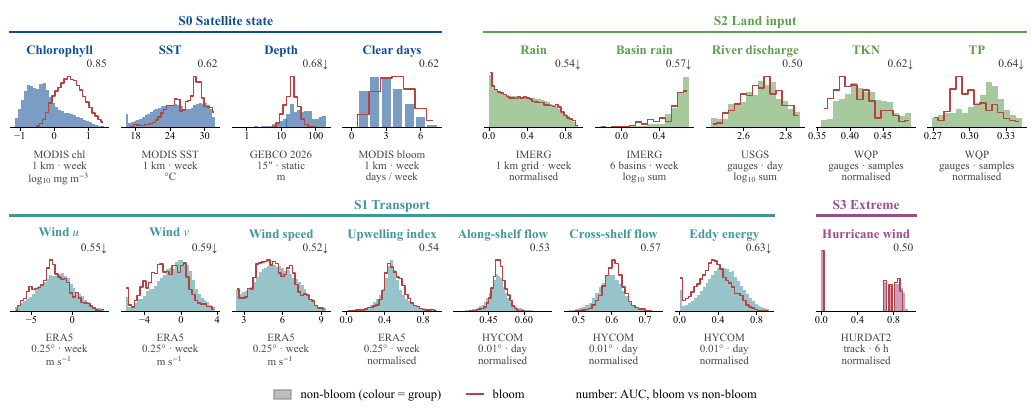}
\caption{\textbf{Input channels} by source group, with source, resolution and unit under each tile. Pixel channels compare bloom (red line) and non-bloom pixels (filled) on the shelf in bloom weeks, and basin values compare bloom and bloom-free weeks. The number, $\max(\mathrm{AUC},1-\mathrm{AUC})$, measures their separation in the same week (0.5: none, $\downarrow$: bloom values lower).}
\label{fig:inventory}
\end{figure*}

\paragraph{Input channels.} \cref{tab:sources} lists the 23 input channels, the product each comes from and how its weekly value is formed. \cref{fig:gallery} shows every channel in one issue week, and \cref{fig:inventory} shows how the values of each channel differ between bloom and non-bloom pixels in the week of a bloom. Each continuous driver is scaled to $[0,1]$ with a range from the training seasons of each fold. Chlorophyll uses the fixed range of 0.05 to 50\,mg\,m$^{-3}$ on a log scale, log depth is divided by its maximum on the grid, and masks and day counts are already in $[0,1]$. A gap takes the training mean of its channel and is flagged by the mask channel of its source, which the partial-convolution front end uses (\cref{sec:supp_models}). The separation scores (area under the ROC curve, AUC) in \cref{fig:inventory} do not measure forecast value, which the ablations in \cref{sec:limits} test, and the chlorophyll score is partly circular, since the labels come from MODIS ocean color.

\begin{table*}[!t]
\centering
\small
\setlength{\tabcolsep}{3.5pt}
\renewcommand{\arraystretch}{1.08}
\begin{tabular}{r l l l p{5.4cm} l}
\toprule
\textbf{\#} & \textbf{Channel} & \textbf{Product} & \textbf{Native grid} & \textbf{Weekly value} & \textbf{Mask} \\
\midrule
\rowcolor{band}\multicolumn{6}{l}{\textbf{\textit{S0 Satellite state}}} \\
1 & Bloom & MODIS bloom map~\cite{hu2022patterns} & 1\,km, daily & 1 if a bloom is detected in the week & 2 \\
2 & Valid retrieval & same & 1\,km, daily & 1 if the pixel is observed at least once & -- \\
3 & Chlorophyll & MODIS Aqua~\cite{hu2022patterns} & 1\,km, week & weekly mean, $\log_{10}$ of 0.05 to 50\,mg\,m$^{-3}$ & 4 \\
4 & Chlorophyll observed & same & & 1 where chlorophyll exists & -- \\
5 & SST & MODIS Aqua~\cite{hu2022patterns} & 1\,km, week & weekly mean, \textdegree C & 6 \\
6 & SST observed & same & & 1 where SST exists & -- \\
7 & Depth & GEBCO~\cite{gebco2026} & 15$''$, static & $\log(1+\text{depth})$, divided by its maximum on the grid & -- \\
8 & Clear-sky days & MODIS bloom map & 1\,km, daily & days observed in the week, divided by 7 & -- \\
\rowcolor{band}\multicolumn{6}{l}{\textbf{\textit{S1 Transport}}} \\
9--10 & Wind $u$, $v$ & ERA5~\cite{hersbach2020era5,hersbach2023era5cds} & 0.25\textdegree & weekly mean of the 10\,m wind & -- \\
11 & Wind speed & ERA5 & 0.25\textdegree & weekly mean speed & -- \\
12 & Upwelling index & ERA5 & 0.25\textdegree & Ekman transport of the wind stress, projected offshore & -- \\
13--14 & Along-, cross-shelf current & HYCOM~\cite{chassignet2007hycom} & 0.01\textdegree, daily & weekly mean surface current in shelf coordinates & 16 \\
15 & Eddy energy & HYCOM & 0.01\textdegree, daily & $\log_{10}$ of the eddy kinetic energy within the week & 16 \\
16 & Current observed & same & & 1 where HYCOM has data & -- \\
\rowcolor{band}\multicolumn{6}{l}{\textbf{\textit{S2 Land input}}} \\
17 & Rain & IMERG~\cite{huffman2020imerg,huffman2023imergv07} & 0.1\textdegree & weekly mean, $\log(1+x)$ & -- \\
18 & Basin rain & IMERG & 6 basins & weekly rain volume of each basin, on its land & -- \\
19 & River discharge & USGS~\cite{usgs_nwis} & gauges, daily & $\log(1+x)$ of the weekly maximum daily discharge, summed along each river path & -- \\
20--21 & TKN, TP & WQP~\cite{read2017wqp} & gauges, samples & total Kjeldahl nitrogen (TKN) and total phosphorus (TP) at the gauge pixels & 22 \\
22 & Nutrient sampled & same & & 1 at gauges with a water-quality site (fixed in time) & -- \\
\rowcolor{band}\multicolumn{6}{l}{\textbf{\textit{S3 Hurricanes}}} \\
23 & Hurricane wind & HURDAT2~\cite{landsea2013hurdat2} & track, 6-hourly & sum over the week of the squared wind tier (34, 50, 64\,kt) within the wind radii & -- \\
\bottomrule
\end{tabular}
\caption{\textbf{The 23 input channels} in the source groups of \cref{fig:sankey}. Mask: the channel that flags where this channel has real data. All 23 are given for each of the 8 input weeks, and all are mapped to the 1\,km grid.}
\label{tab:sources}
\end{table*}

\begin{figure*}[t]
\centering
\includegraphics[width=\linewidth]{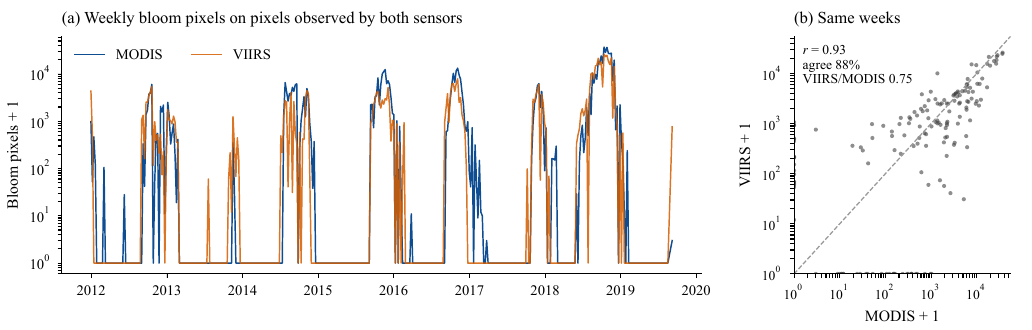}
\caption{\textbf{MODIS and VIIRS bloom labels} on the 400 weeks both cover. (a) Weekly bloom pixels on pixels observed by both sensors, log scale. (b) The same weeks as a scatter (dashed: 1:1 line). Agree: share of weeks on which both or neither sensor shows a bloom.}
\label{fig:sensor}
\end{figure*}

\paragraph{Bloom labels from two sensors.} \cref{fig:sensor} compares the MODIS and VIIRS bloom maps on the 400 weeks both cover, from January 2012 to September 2019, counting only pixels observed by both sensors. As summarized in \cref{sec:dataset}, the two products rise and fall together ($r=0.93$ over all 400 weeks) and agree on whether the shelf has a bloom in 88\% of weeks, but VIIRS maps 25\% less bloom area. This difference is one reason the cross-sensor tests of \cref{sec:supp_sensor} compare each sensor with its own persistence.

\paragraph{Label validation against field counts.} \cref{tab:fwc} breaks down the check summarized in \cref{sec:dataset}. FWC samples taken at most 1\,m below the surface are assigned to the nearest segment if they lie within 10\,km of it. A satellite onset counts as confirmed if a sample within one week of it reaches the threshold, in its own segment for the strict test, or in its own or an adjacent segment for the loose test. $10^4$ and $10^5$ cells/L are the lower bounds of the FWC \emph{low} and \emph{medium} categories. Onsets of 10 or more bloom pixels are confirmed more often than smaller ones, and confirmation at $10^5$ cells/L in the same segment varies across test folds, from 32\% to 71\%. The 3.1\% and 51.7\% of \cref{sec:dataset} rest on 11,501 sampled bloom-free and 1,472 sampled bloom segment-weeks.

\begin{table}[!htbp]
\centering
\small
\setlength{\tabcolsep}{2.6pt}
\renewcommand{\arraystretch}{1.1}
\begin{adjustbox}{max width=\linewidth}
\begin{tabular}{l r|r c c|r c c}
\toprule
\multirow{2}{*}{\textbf{Onsets}} & \multirow{2}{*}{\textbf{$n$}} & \multicolumn{3}{c|}{\textbf{Same segment}} & \multicolumn{3}{c}{\textbf{Same or adjacent}} \\
\cmidrule(lr){3-5}\cmidrule(l){6-8}
 & & \textbf{Sampled} & \textbf{$\geq10^4$} & \textbf{$\geq10^5$} & \textbf{Sampled} & \textbf{$\geq10^4$} & \textbf{$\geq10^5$} \\
\midrule
All onsets & 473 & 439 & 67 & 48 & 469 & 85 & 70 \\
\addlinespace[2pt]
Shelf with a bloom (T1) & 369 & 337 & 64 & 46 & 365 & 82 & 69 \\
Shelf bloom-free (T2) & 104 & 102 & 79 & 55 & 104 & 96 & 73 \\
\addlinespace[2pt]
1--9 bloom pixels & 116 & 105 & 58 & 37 & 114 & 77 & 61 \\
$\geq$10 bloom pixels & 357 & 334 & 70 & 52 & 355 & 87 & 73 \\
\addlinespace[2pt]
Fold 1 & 99 & 90 & 58 & 36 & 98 & 83 & 61 \\
Fold 2 & 91 & 88 & 77 & 59 & 90 & 92 & 82 \\
Fold 3 & 76 & 72 & 90 & 71 & 76 & 96 & 87 \\
Fold 4 & 92 & 86 & 76 & 51 & 91 & 96 & 81 \\
Fold 5 & 115 & 103 & 44 & 32 & 114 & 65 & 48 \\
\bottomrule
\end{tabular}
\end{adjustbox}
\caption{\textbf{Satellite onsets confirmed by FWC cell counts}, all 870 weeks. Sampled: onsets with at least one sample within one week. $\geq10^4$ and $\geq10^5$: percent of the sampled onsets with a sample at or above that many cells/L. T1 and T2 refer to the state of the shelf in the week before the onset.}
\label{tab:fwc}
\end{table}

\paragraph{Scores on more reliable events.} The T2 conclusions do not rest on doubtful labels (\cref{tab:robust}). We rescored the saved forecasts with unchanged thresholds on stricter sets of events. One keeps an emergence or onset only if the week before it was at least 50\% or 70\% observed, which removes blooms that may only reappear from under clouds. Another drops blooms smaller than 10 pixels at first detection, the size with the lowest field confirmation in \cref{tab:fwc} (37\% against 52\%). A third keeps only emergences after at least 4 or 8 consecutive bloom-free weeks. Almost half of the emergences (21 of 47) follow a single bloom-free week, so they carry only 21 of the 179 scored issue weeks. On every set exPreCast remains the best learned model in timing, with no significant difference from seasonal climatology. On the coverage and size sets no learned model differs significantly from the climatologies in location ($p\geq.09$). On emergences after a long bloom-free spell the best models place new blooms better than seasonal climatology ($p\leq.05$). Across all sets the model ranking keeps a Kendall $\tau$ of 0.62 to 0.95 with the full set in timing and location.

\begin{table}[!htbp]
\centering
\small
\setlength{\tabcolsep}{2.2pt}
\begin{adjustbox}{max width=\linewidth}
\begin{tabular}{l r r c c c c c c}
\toprule
 & & & \multicolumn{2}{c}{\textbf{Week Acc.}} & \multicolumn{2}{c}{\textbf{Recall@5\%}} & \multicolumn{2}{c}{\textbf{T2 onset F1}} \\
\cmidrule(lr){4-5}\cmidrule(lr){6-7}\cmidrule(l){8-9}
\textbf{Events kept} & \textbf{Em.} & \textbf{On.} & \textbf{Clim.} & \textbf{exPreCast} & \textbf{Loc.\ clim.} & \textbf{exPreCast} & \textbf{Clim.} & \textbf{Best} \\
\midrule
All & 47 & 104 & 0.432 & \cellcolor{beat}0.461 & 0.505 & \cellcolor{beat}0.564 & 0.290 & \cellcolor{beat}0.352 \\
Prior week $\geq$50\% observed & 44 & 95 & 0.447 & \cellcolor{beat}0.467 & 0.490 & \cellcolor{beat}0.555 & 0.289 & \cellcolor{beat}0.343 \\
Prior week $\geq$70\% observed & 37 & 86 & 0.472 & \cellcolor{beat}0.494 & 0.513 & \cellcolor{beat}0.572 & 0.269 & \cellcolor{beat}0.331 \\
$\geq$10 pixels & 45 & 80 & 0.435 & \cellcolor{beat}0.455 & 0.487 & \cellcolor{beat}0.551 & 0.288 & \cellcolor{beat}0.345 \\
$\geq$50\% observed, $\geq$10 pixels & 43 & 74 & 0.442 & \cellcolor{beat}0.462 & 0.483 & \cellcolor{beat}0.548 & 0.284 & \cellcolor{beat}0.334 \\
$\geq$4 bloom-free weeks before & 19 & 56 & 0.356 & \cellcolor{beat}0.404 & 0.518 & \cellcolor{beat}0.577 & 0.245 & 0.234 \\
$\geq$8 bloom-free weeks before & 15 & 36 & 0.333 & \cellcolor{beat}0.406 & 0.661 & \cellcolor{beat}0.711 & 0.171 & \cellcolor{beat}0.191 \\
\bottomrule
\end{tabular}
\end{adjustbox}
\caption{\textbf{T2 scores on more reliable events.} Em., On.: emergences and T2 onsets kept. Prior week: share of the shelf (emergences) or segment (onsets) observed the week before. Best: best learned model (TAU or Extra trees). Onset F1 on a subset only compares methods, since alarms matched to dropped onsets count as neither hits nor false alarms. Learned models: mean of 3 seeds. Shaded: above the climatology of its column.}
\label{tab:robust}
\end{table}

\paragraph{Columns of \cref{tab:datasets}.} Every cell is taken from the paper, its supplement or its official data and code pages. Target is what is predicted, Res.\ the spatial resolution (Point: sampled at stations, Region: one value per area), Step the time between samples, and Span the years covered. For RedTideBench the span covers MODIS (2002--2019) for the benchmark and VIIRS (2012--2024) for the transfer tests. Evolution and Emergence give the task posed from an existing event and from an event-free state, Not separated means the two are scored together, and Assessment only marks work that estimates the current state rather than forecasting it. Split gives what the main test set holds out from training: random samples, unseen locations, whole years or, for RedTideBench, whole bloom seasons. Simple baseline names the reference forecast that is reported, such as persistence or climatology. Warning eval.\ means warnings are scored as events, and Transfer test gives what the test transfers to. A blank or -- in these columns means the work does not report it. Data and Code were checked in November 2026: a check mark means the processed data or the code is public, Partial means only part of it is, Reg.\ means the data are given only to registered challenge participants, and a blank means we found no release.

\section{Models and training}
\label{sec:supp_models}

This section gives what is needed to reproduce the comparison of the 13 learned models under one protocol (\cref{sec:protocol}): the splits and the sample size of each fold, the source of each deep model and our changes to it, the shared training setup and significance tests, and the computational cost.

\begin{figure*}[t]
\centering
\includegraphics[width=\linewidth]{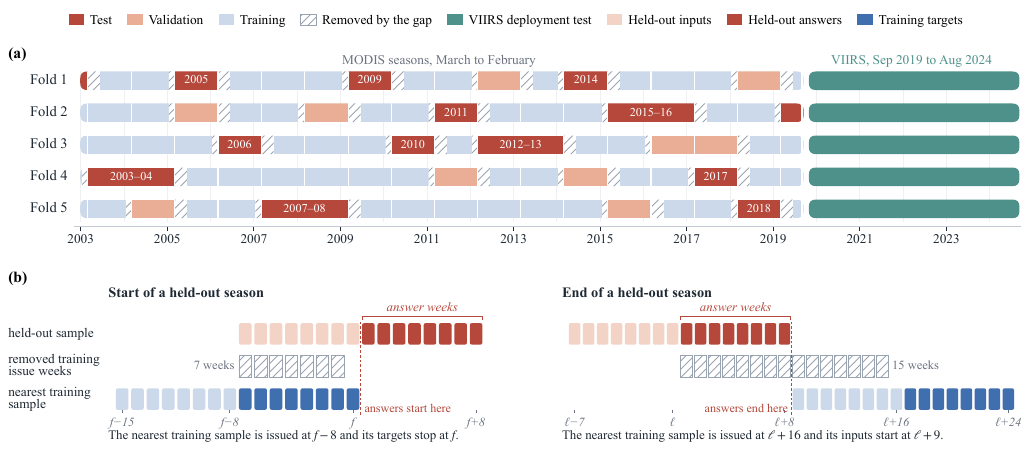}
\caption{\textbf{Season folds and the gap.} (a) Role of every MODIS issue week in each fold. Every fold is also tested on the VIIRS record from September 2019. (b) One cell per week at the two edges of a held-out season with issue weeks $f$ to $\ell$. The dashed line marks where its answer weeks start or end, and the nearest kept training sample stays on the other side.}
\label{fig:splits}
\end{figure*}

\paragraph{Splits and sample sizes.} Of the 870 weeks, the input window excludes the first 7, and the missing next-week target excludes the last week of the record and the week before a two-week gap just before it, leaving 861 issue weeks. For the last 7 issue weeks, some later target weeks fall outside the record, and those leads are not scored. Because a bloom week involves the whole shelf, folds are separated in time, not in space (\cref{fig:splits}a). \cref{tab:splits} lists the seasons each fold tests and validates on, and the issue weeks and events behind every score. The folds hold 4 to 16 emergences, one reason why scores are reported as fold means with their spread. Training issue weeks from 7 weeks before to 15 weeks after a held-out week are removed, so no training input or target falls on an answer week of a held-out sample (\cref{fig:splits}b). Every training run checks this by brute force, and every training target precedes the VIIRS deployment test. Normalization uses only each fold's training seasons.

\begin{table*}[t]
\centering
\small
\setlength{\tabcolsep}{5pt}
\renewcommand{\arraystretch}{1.08}
\begin{tabular}{c l l|r r r r|r r}
\toprule
\multirow{2}{*}{\textbf{Fold}} & \multirow{2}{*}{\textbf{Test seasons}} & \multirow{2}{*}{\textbf{Validation}} & \multicolumn{4}{c|}{\textbf{Issue weeks and emergences}} & \multicolumn{2}{c}{\textbf{Coastal onsets}} \\
\cmidrule(lr){4-7}\cmidrule(l){8-9}
 & & & \textbf{T1} & \textbf{T2} & \textbf{T2 scored} & \textbf{Emerg.} & \textbf{T1} & \textbf{T2} \\
\midrule
1 & 2002, 2005, 2009, 2014 & 2012, 2018 & 59 & 100 & 25 & 4 & 86 & 13 \\
2 & 2011, 2015, 2016, 2019 & 2005, 2008 & 63 & 117 & 44 & 10 & 72 & 19 \\
3 & 2006, 2010, 2012, 2013 & 2016, 2017 & 60 & 148 & 37 & 9 & 60 & 16 \\
4 & 2003, 2004, 2017 & 2011, 2014 & 66 & 89 & 41 & 16 & 51 & 41 \\
5 & 2007, 2008, 2018 & 2004, 2015 & 61 & 96 & 32 & 8 & 100 & 15 \\
\midrule
All & 18 seasons & & 309 & 550 & 179 & 47 & 369 & 104 \\
\bottomrule
\end{tabular}
\caption{\textbf{Folds and sample sizes.} Seasons (March to February) are named by their first year, and 2019 ends in September. T2 scored: bloom-free issue weeks with an emergence within 8 weeks (behind week accuracy and Recall@5\%). Coastal onsets: events scored by onset F1, split by the prior week's shelf state. Two more fold-4 weeks are too poorly observed to score.}
\label{tab:splits}
\end{table*}

\paragraph{Model sources.} We took five models from OpenSTL~\cite{tan2023openstl} and the other four from their authors' code (\cref{tab:modelsrc}). All share the front end, loss and training budget of \cref{sec:protocol}, and learning rates follow the authors', scaled to our batch size. \cref{tab:modelsrc} lists every other change from the authors' defaults.

\paragraph{Training setup.} The classical models use 184 per-pixel features, the 23 channels at each of the 8 input weeks. All deep models share a partial-convolution front end, focal plus Tversky loss, and 50 epochs of AdamW with 2 warm-up epochs and cosine decay at batch size 2. The checkpoint with the lowest validation loss is selected. Learned models are trained with seeds 42, 43 and 44. Each fold value is averaged over the seeds before fold statistics are taken. Significance uses a fold-stratified season bootstrap with 2000 draws. In each draw, every fold resamples its own test seasons with replacement, the three seeds share the drawn seasons, and their mean is compared. Confidence intervals of onset F1 are the 2.5th and 97.5th percentiles of F1 over 2000 draws of test seasons with replacement, with the three seeds sharing each draw.

\begin{table}[!tb]
\centering
\small
\setlength{\tabcolsep}{3pt}
\renewcommand{\arraystretch}{1.1}
\begin{adjustbox}{max width=\linewidth}
\begin{tabular}{l l l p{3.9cm}}
\toprule
\textbf{Model} & \textbf{Code} & \textbf{Settings of} & \textbf{Our changes} \\
\midrule
SimVPv2 & OpenSTL & Weather & 4 encoder layers, not 2$^{a}$ \\
TAU & OpenSTL & Weather & 4 encoder layers, not 2$^{a}$ \\
PFGNet & Authors & TaxiBJ & 4 encoder layers, not 2$^{a}$ \\
U-TAE & Authors & PASTIS & -- \\
PredFormer & Authors & WeatherBench & Patch size 16, not 4$^{a}$ \\
exPreCast & Authors & KMA-1h & No FACL loss, temporal extractor always on$^{c}$ \\
ConvLSTM & OpenSTL & Weather & Patch size 4, not 2$^{a}$. Forget-gate and output biases$^{b}$ \\
PredRNN & OpenSTL & Weather & Patch size 4, not 2$^{a}$. Output bias$^{b}$. No scheduled sampling \\
PhyDNet & OpenSTL & Weather & Patch size 4, not 2$^{a}$. Physics loss averaged over channels \\
\bottomrule
\end{tabular}
\end{adjustbox}
\caption{\textbf{Sources of the deep models and our changes.} Code: OpenSTL~\cite{tan2023openstl} or the code released with the paper cited in \cref{tab:main} (Authors). Settings of: the hyperparameters that code uses for the named dataset, with learning rates scaled to our batch size. $^{a}$Reduces the grid by 4 (PredFormer: 16) before the temporal module, so that whole scenes fit in GPU memory. The decoder returns the full 1\,km grid. $^{b}$Biases that OpenSTL omits or leaves unused, added because training stalled without them. $^{c}$The released code skips it when input and output have the same length, which would pair lead 1 with the oldest input week.}
\label{tab:modelsrc}
\end{table}

\paragraph{Computational cost.} \cref{tab:cost} gives the cost of each learned model, the deep models on one RTX PRO 6000 GPU and the classical models on 16 CPU cores. Times are means of 10 runs after 3 warm-up runs in 32-bit floats. The training run of a deep model is estimated as 50 epochs of 248 steps at the measured step time without validation, and that of a classical model, measured on fold 1, includes the per-pixel features and the 8 per-lead fits. One 8-week forecast takes 0.05 to 0.29\,s on the GPU and 2 to 10\,s on the CPU, so cost is no obstacle to a weekly forecast. Training one deep model on one fold takes about 1 to 8 GPU hours, and the nine deep models with three seeds and five folds about 360. More computation does not buy skill. Across the nine deep models, the Kendall $\tau$ between forecast TFLOPs and each score of \cref{tab:main} lies between $-0.44$ and $0.09$, none significant. PredRNN needs 41 TFLOPs, 31 times SimVPv2, and gains nothing over persistence, while PredFormer, the cheapest at 0.60 TFLOPs, has the second-best Recall@5\%, and the best $\Delta$CSI comes from Extra trees on the CPU. The gap thus closes neither with more inputs nor with more computation (\cref{sec:limits}). Adding input channels changes the forward cost of the four models in the source ablations by at most 6\%, because only their first layer depends on the number of channels, so the source ablations compare each model at nearly equal cost.

\begin{table}[!tb]
\centering
\small
\setlength{\tabcolsep}{1.8pt}
\renewcommand{\arraystretch}{1.1}
\begin{adjustbox}{max width=\linewidth}
\begin{tabular}{l|c|c c c|c c c}
\toprule
\multirow{2}{*}{\textbf{Model}} & \multirow{2}{*}{\textbf{Par.}} & \multicolumn{3}{c|}{\textbf{8-week forecast}} & \multicolumn{3}{c}{\textbf{Training}} \\
\cmidrule(lr){3-5}\cmidrule(l){6-8}
 & \textbf{(M)} & \textbf{TFLOPs} & \textbf{Time} & \textbf{Mem.} & \textbf{Step} & \textbf{Mem.} & \textbf{Run} \\
\midrule
\rowcolor{band}\multicolumn{8}{l}{\textbf{\textit{Deep spatiotemporal, non-recurrent (GPU)}}} \\
SimVPv2 & 11.0 & 1.32 & 0.095 & 5.5 & 0.46 & 47.1 & 1.6 \\
TAU & 10.5 & 1.28 & 0.095 & 5.5 & 0.46 & 47.1 & 1.6 \\
PFGNet & 6.9 & 0.98 & 0.123 & 5.5 & 0.62 & 53.9 & 2.1 \\
U-TAE & 1.1 & 2.29 & 0.167 & 8.5 & 0.62 & 40.6 & 2.1 \\
PredFormer & 8.3 & 0.60 & 0.050 & 5.1 & 0.30 & 31.8 & 1.0 \\
exPreCast & 32.1 & 1.10 & 0.068 & 3.4 & 0.43 & 36.3 & 1.5 \\
\rowcolor{band}\multicolumn{8}{l}{\textbf{\textit{Deep spatiotemporal, recurrent (GPU)}}} \\
ConvLSTM & 19.6 & 20.99 & 0.160 & 7.1 & 1.14 & 33.8 & 3.9 \\
PredRNN & 31.8 & 41.10 & 0.287 & 7.2 & 2.35 & 48.8 & 8.1 \\
PhyDNet & 3.1 & 4.35 & 0.130 & 3.5 & 0.61 & 31.1 & 2.1 \\
\rowcolor{band}\multicolumn{8}{l}{\textbf{\textit{Classical machine learning (CPU)}}} \\
Logistic regression & -- & -- & 1.9 & -- & -- & 18.4 & 0.11 \\
HGB & -- & -- & 10.0 & -- & -- & 16.3 & 0.10 \\
Random forest & -- & -- & 5.0 & -- & -- & 19.3 & 0.18 \\
Extra trees & -- & -- & 8.9 & -- & -- & 19.0 & 0.26 \\
\bottomrule
\end{tabular}
\end{adjustbox}
\caption{\textbf{Computational cost.} Deep models on one RTX PRO 6000 GPU, classical models on 16 cores of an AMD EPYC 7702 CPU, full $880\times770$ domain, 23 input channels. Par.: parameters (M). Forecast: one 8-week forecast at batch size 1. Step: one training step at batch size 2. Time and Step in seconds, Mem.\ in GB, Run: hours of training on one fold.}
\label{tab:cost}
\end{table}

\section{Early warning and emergence}
\label{sec:supp_warning}

This section details the coastal warnings and the T2 timing and location scores of \cref{tab:main}, behind the findings of \cref{sec:results} that deep models warn best during a bloom, level with dilation, and that the best models match seasonal climatology in timing and slightly exceed location climatology in location.

\paragraph{Warning scores.} T1 and T2 alarms come only from the issue weeks of their task, and an onset belongs to the task of the week before it. A run is a hit if an onset in the same segment falls within $h$ weeks after any of its alarms. Precision counts runs and recall counts onsets. For example, a run of four alarms before one onset gives one hit and one detection, while a run followed by two onsets gives one hit and two detections. An onset in a neighboring segment counts as neither a hit nor a detection. The season bootstrap assigns a run to the season of its first week and an onset to the season it falls in.

\paragraph{Coastal warnings.} \cref{tab:warn} gives the onset F1 of \cref{tab:main} with its 95\% confidence interval, its paired $p$-value against the strongest baseline, and the F1 of alarms issued one week ahead ($h=1$). During a bloom (T1), the best deep models match dilation, the strongest baseline. exPreCast scores highest (0.543 against 0.542), and six of nine deep models do not differ significantly from dilation ($p\geq.18$) while all six score above seasonal climatology. The four classical models, U-TAE, PhyDNet and PredFormer score significantly lower ($p\leq.003$). On bloom-free weeks (T2), nine of 13 learned models score above seasonal climatology, led by TAU (0.352 against 0.290), which detects 48\% of the onsets against 34\% at 12.6 false alarms per season against 10.3. With 18 test seasons these gains are not yet significant ($p\geq.05$), which leaves clear headroom for warnings of new blooms. Every method scores lower with $h=1$ than with $h=4$, on both tasks, and exPreCast still scores above dilation during a bloom (0.475 against 0.453, $p=.38$). On bloom-free weeks, dilation detects 94\% of the onsets but raises 174 false alarms per season, which explains its low F1.

\begin{table*}[!t]
\centering
\small
\setlength{\tabcolsep}{4pt}
\renewcommand{\arraystretch}{1.1}
\begin{adjustbox}{max width=\linewidth}
\begin{tabular}{l|c c c|c c|c c c|c c|c c}
\toprule
\multirow{3}{*}{\textbf{Method}} & \multicolumn{5}{c|}{\textbf{T1 onset F1}} & \multicolumn{5}{c|}{\textbf{T2 onset F1}} & \multicolumn{2}{c}{\textbf{T2 alarms, $h=4$}} \\
\cmidrule(lr){2-6}\cmidrule(lr){7-11}\cmidrule(l){12-13}
 & \multicolumn{3}{c|}{$h=4$} & \multicolumn{2}{c|}{$h=1$} & \multicolumn{3}{c|}{$h=4$} & \multicolumn{2}{c|}{$h=1$} & & \\
\cmidrule(lr){2-4}\cmidrule(lr){5-6}\cmidrule(lr){7-9}\cmidrule(lr){10-11}
 & F1 & 95\% CI & $p$ & F1 & $p$ & F1 & 95\% CI & $p$ & F1 & $p$ & \textbf{Detected (\%)} & \textbf{False alarms / season} \\
\midrule
\rowcolor{band}\multicolumn{13}{l}{\textbf{\textit{Baselines}}} \\
Seasonal climatology & 0.451 & 0.354--0.545 & -- & 0.300 & -- & 0.290 & 0.191--0.414 & -- & 0.171 & -- & 34 & 10.3 \\
Dilation & 0.542 & 0.478--0.587 & -- & 0.453 & -- & 0.109 & 0.075--0.143 & -- & 0.057 & -- & 94 & 173.5 \\
\rowcolor{band}\multicolumn{13}{l}{\textbf{\textit{Classical machine learning}}} \\
Logistic regression & 0.321 & 0.251--0.399 & $<$.001 & 0.225 & $<$.001 & 0.185 & 0.123--0.244 & .053 & 0.056 & .013 & 36 & 23.8 \\
HGB & 0.335 & 0.250--0.440 & $<$.001 & 0.234 & $<$.001 & 0.250 & 0.178--0.331 & .412 & 0.129 & .283 & 43 & 18.7 \\
Random forest & 0.335 & 0.250--0.452 & $<$.001 & 0.250 & $<$.001 & \cellcolor{beat}0.292 & 0.205--0.374 & .970 & \cellcolor{beat}0.183 & .817 & 43 & 17.1 \\
Extra trees & 0.339 & 0.260--0.450 & $<$.001 & 0.257 & $<$.001 & \cellcolor{beat}0.345 & 0.263--0.414 & .276 & \cellcolor{beat}\textbf{0.218} & .303 & 46 & 12.6 \\
\rowcolor{band}\multicolumn{13}{l}{\textbf{\textit{Deep spatiotemporal, non-recurrent}}} \\
SimVPv2 & 0.520 & 0.458--0.571 & .511 & 0.409 & .193 & \cellcolor{beat}0.342 & 0.226--0.429 & .527 & \cellcolor{beat}0.184 & .844 & 45 & 11.8 \\
TAU & 0.522 & 0.471--0.571 & .585 & 0.409 & .183 & \cellcolor{beat}\textbf{0.352} & 0.240--0.436 & .434 & 0.114 & .266 & 48 & 12.6 \\
PFGNet & 0.486 & 0.415--0.549 & .188 & 0.368 & .038 & \cellcolor{beat}0.314 & 0.215--0.401 & .708 & 0.155 & .759 & 44 & 13.4 \\
U-TAE & 0.344 & 0.275--0.451 & $<$.001 & 0.246 & $<$.001 & 0.233 & 0.155--0.310 & .278 & 0.134 & .465 & 40 & 20.2 \\
PredFormer & 0.470 & 0.424--0.506 & .003 & 0.325 & $<$.001 & \cellcolor{beat}0.335 & 0.225--0.416 & .547 & 0.155 & .716 & 48 & 13.6 \\
exPreCast & \cellcolor{beat}\textbf{0.543} & 0.469--0.595 & .991 & \cellcolor{beat}\textbf{0.475} & .378 & \cellcolor{beat}0.312 & 0.209--0.388 & .746 & 0.157 & .779 & 41 & 12.6 \\
\rowcolor{band}\multicolumn{13}{l}{\textbf{\textit{Deep spatiotemporal, recurrent}}} \\
ConvLSTM & 0.510 & 0.450--0.563 & .316 & 0.421 & .339 & 0.267 & 0.164--0.366 & .759 & 0.144 & .656 & 48 & 21.1 \\
PredRNN & 0.504 & 0.434--0.555 & .286 & 0.420 & .355 & \cellcolor{beat}0.303 & 0.193--0.397 & .881 & \cellcolor{beat}0.197 & .706 & 50 & 18.7 \\
PhyDNet & 0.344 & 0.283--0.435 & $<$.001 & 0.262 & $<$.001 & \cellcolor{beat}0.308 & 0.193--0.384 & .797 & \cellcolor{beat}0.190 & .758 & 32 & 7.0 \\
\bottomrule
\end{tabular}
\end{adjustbox}
\caption{\textbf{Coastal warnings.} Onset F1 pooled over the 5 folds, with validation-season thresholds and season-bootstrap 95\% CIs. $p$: paired season bootstrap against dilation (T1) or seasonal climatology (T2) at the same $h$. $h$: alarm horizon in weeks. Detected: share of the 104 T2 onsets. False alarms: per test season, without an onset in the segment within $h$ weeks, runs counted once. Learned models: mean of 3 seeds. Shading and bold as in \cref{tab:main}.}
\label{tab:warn}
\end{table*}

\paragraph{Warnings at few false alarms.} \cref{tab:opcurve} asks how many T2 onsets a warning would catch if a manager accepted only a few false alarms per season. The thresholds here are set on the test seasons, so the table describes the outputs and is not used to rank models. At one false alarm per season, seasonal climatology detects 17\% of the onsets and the best learned model 10\%, and climatology stays ahead at every rate where it has a value, so warnings of new blooms with few false alarms remain an open target. At the validation thresholds of \cref{tab:main}, learned models detect 32\% to 50\% of onsets with 7 to 24 false alarms per season (\cref{tab:warn}).

\begin{table}[!t]
\centering
\small
\setlength{\tabcolsep}{4pt}
\renewcommand{\arraystretch}{1.1}
\begin{adjustbox}{max width=\linewidth}
\begin{tabular}{l|c c c|c c c}
\toprule
\multirow{2}{*}{\textbf{Method}} & \multicolumn{3}{c|}{\textbf{$h=4$}} & \multicolumn{3}{c}{\textbf{$h=1$}} \\
\cmidrule(lr){2-4}\cmidrule(l){5-7}
 & 0.5 & 1 & 2 & 0.5 & 1 & 2 \\
\midrule
\rowcolor{band}\multicolumn{7}{l}{\textbf{\textit{Baselines}}} \\
Seasonal climatology & 9 & 17 & 21 & -- & 10 & 11 \\
\rowcolor{band}\multicolumn{7}{l}{\textbf{\textit{Classical machine learning}}} \\
Logistic regression & 0 & 0 & 0 & 0 & 0 & 0 \\
HGB & 0 & 0 & 7 & 0 & 0 & 0 \\
Random forest & 3 & 4 & 11 & 0 & 0 & 1 \\
Extra trees & 1 & 3 & 11 & 1 & 1 & 4 \\
\rowcolor{band}\multicolumn{7}{l}{\textbf{\textit{Deep spatiotemporal, non-recurrent}}} \\
SimVPv2 & 1 & 6 & 13 & 2 & 2 & 5 \\
TAU & 1 & 4 & 12 & 1 & 1 & 2 \\
PFGNet & 1 & 3 & 8 & 1 & 1 & 3 \\
U-TAE & 2 & 3 & 7 & 1 & 2 & 4 \\
PredFormer & \textbf{4} & \textbf{10} & \textbf{16} & \textbf{3} & \textbf{3} & 5 \\
exPreCast & 1 & 3 & 7 & 2 & 2 & 3 \\
\rowcolor{band}\multicolumn{7}{l}{\textbf{\textit{Deep spatiotemporal, recurrent}}} \\
ConvLSTM & 2 & 8 & 14 & 2 & 2 & 5 \\
PredRNN & 1 & 5 & 14 & 1 & 1 & \textbf{6} \\
PhyDNet & 1 & 1 & 12 & 1 & 1 & 5 \\
\bottomrule
\end{tabular}
\end{adjustbox}
\caption{\textbf{T2 onsets detected (\%) at 0.5, 1 and 2 false alarms per season}, with the threshold of each fold set on its test seasons. --: tied scores allow no threshold this low. Dilation is omitted, since it scores every pixel of a bloom-free shelf alike. Learned models: mean of 3 seeds. Bold: best learned model.}
\label{tab:opcurve}
\end{table}

\begin{table}[!htbp]
\centering
\small
\setlength{\tabcolsep}{3pt}
\renewcommand{\arraystretch}{1.1}
\begin{adjustbox}{max width=\linewidth}
\begin{tabular}{l|c c|c c}
\toprule
\textbf{Method} & \textbf{Week Acc.} & \textbf{vs.\ clim.\ ($p$)} & \textbf{Exact} & \textbf{Error (wk)} \\
\midrule
\rowcolor{band}\multicolumn{5}{l}{\textbf{\textit{Baselines}}} \\
Random lead & 0.333\std{.007} & -- & 0.125 & 2.73 \\
Seasonal climatology & 0.432\std{.087} & -- & 0.252 & 2.52 \\
Dilation & 0.428\std{.102} & -- & 0.210 & 2.57 \\
\rowcolor{band}\multicolumn{5}{l}{\textbf{\textit{Classical machine learning}}} \\
Logistic regression & 0.367\std{.093} & $-$0.065 (0.31) & 0.216 & 2.91 \\
HGB & 0.385\std{.081} & $-$0.047 (0.31) & 0.234 & 2.69 \\
Random forest & 0.374\std{.121} & $-$0.058 (0.32) & 0.237 & 2.80 \\
Extra trees & 0.369\std{.123} & $-$0.062 (0.26) & 0.232 & 2.88 \\
\rowcolor{band}\multicolumn{5}{l}{\textbf{\textit{Deep spatiotemporal, non-recurrent}}} \\
SimVPv2 & 0.373\std{.058} & $-$0.059 (0.24) & 0.182 & 2.56 \\
TAU & 0.405\std{.065} & $-$0.026 (0.56) & 0.216 & \cellcolor{beat}2.43 \\
PFGNet & 0.410\std{.131} & $-$0.021 (0.73) & 0.208 & 2.60 \\
U-TAE & \cellcolor{beat}0.434\std{.124} & +0.002 (0.94) & 0.226 & \cellcolor{beat}2.35 \\
PredFormer & 0.422\std{.137} & $-$0.010 (0.91) & 0.214 & \cellcolor{beat}2.46 \\
exPreCast & \cellcolor{beat}\textbf{0.461}\std{.075} & +0.029 (0.53) & 0.232 & \cellcolor{beat}\textbf{2.05} \\
\rowcolor{band}\multicolumn{5}{l}{\textbf{\textit{Deep spatiotemporal, recurrent}}} \\
ConvLSTM & \cellcolor{beat}0.437\std{.154} & +0.005 (0.81) & 0.239 & \cellcolor{beat}2.29 \\
PredRNN & 0.423\std{.119} & $-$0.008 (0.93) & 0.233 & \cellcolor{beat}2.29 \\
PhyDNet & 0.390\std{.137} & $-$0.041 (0.46) & \textbf{0.246} & 2.77 \\
\bottomrule
\end{tabular}
\end{adjustbox}
\caption{\textbf{Timing of emergence} on the 179 evaluated T2 issue weeks. Week Acc.: as in \cref{tab:main}. vs.\ clim.: difference from seasonal climatology, with $p$ from the season bootstrap. Exact: share with $\hat{k}=k^\ast$. Error: mean $|\hat{k}-k^\ast|$. All are means over folds. Random lead: uniform over leads 1 to 8. Shaded: better than the strongest baseline. Bold: best learned model.}
\label{tab:week}
\end{table}

\paragraph{Timing of emergence.} \cref{tab:week} scores the predicted first-bloom week in two more ways than week accuracy, the share in exactly the right week and the mean error in weeks, and adds a random lead as a reference. A random lead is within one week of $k^\ast$ for 2 of the 8 leads when $k^\ast$ is 1 or 8 and for 3 otherwise. A uniform $k^\ast$ would thus give a week accuracy of 22/64 = 0.34, but $k^\ast=1$ is the most common first-bloom lead (45 of the 179 weeks), so the real weeks give 0.333. In week accuracy, every learned model stays level with seasonal climatology ($p\geq.24$). The mean error separates the models more. Six learned models err less than seasonal climatology, led by exPreCast with 2.05 weeks against 2.52. exPreCast hits the exact week slightly less often (0.232 against 0.252), so its gain comes from avoiding large misses, while finding the exact week remains open.

\paragraph{Why some emergences are missed.} To see what separates well-placed from missed emergences, we scored each emergence separately and related the Recall@5\% of exPreCast, the best learned model on both T2 tasks, to the size of the new bloom, its month, the bloom-free issue weeks before it, and where it appears, measured by the Recall@5\% of location climatology on the same emergence and by how often blooms occurred on its coastal segments in the training seasons. Location stands out. Per emergence, the Recall@5\% of exPreCast follows that of location climatology (Spearman $\rho=0.78$, $p<.001$), as it does for every deep model ($\rho=0.65$ to $0.78$). exPreCast places more than half of the new bloom in its top 5\% for 27 emergences. These arise on the segments where blooms are most common in the training seasons (mean percentile 0.94 of the 41 segments), and location climatology places them well too (0.76). It places less than a tenth for 10 emergences. Four of them form offshore without reaching the coast and six arise on less common segments (percentile 0.35 to 0.74), none where the previous bloom had been, and location climatology misses them as well (0.05). The other properties matter less. Recall@5\% does not rise with the size of the new bloom (Spearman $\rho=-0.27$, $p=.07$) and does not differ significantly between emergences in August to November and the rest of the year (0.67 against 0.53, $p=.20$). Week accuracy falls for emergences preceded by more bloom-free issue weeks ($\rho=-0.42$, $p=.003$), since these include forecasts issued further ahead. The learned models thus mainly place new blooms where blooms usually return, which matches location climatology on average (exPreCast $+0.060$, $p=.11$), and blooms in unusual places remain the open problem. \cref{tab:emerg} lists every emergence with the scores of seasonal climatology and exPreCast, which beats seasonal climatology in week accuracy on 14 emergences, trails it on 11 and ties on 22.

\begin{table*}[!t]
\centering
\footnotesize
\setlength{\tabcolsep}{3.4pt}
\renewcommand{\arraystretch}{1.0}
\begin{tabular}{l c r r|c c|c}
\toprule
\textbf{Emergence} & \textbf{Fold} & \textbf{Pixels} & \textbf{Weeks} & \textbf{Clim.} & \textbf{exPreCast} & \textbf{exPreCast} \\
 & & & & \multicolumn{2}{c|}{\textbf{Week Acc.}} & \textbf{Recall@5\%} \\
\midrule
2003-03-22 & 4 & 1736 & 1 & 1.000 & 0.333 & 0.340 \\
2003-06-07 & 4 & 262 & 1 & 0.000 & \cellcolor{beat}0.333 & 0.822 \\
2003-07-05 & 4 & 1855 & 2 & 0.000 & \cellcolor{beat}0.167 & 0.293 \\
2003-08-09 & 4 & 602 & 1 & 0.000 & \cellcolor{beat}0.333 & 0.166 \\
2003-08-23 & 4 & 1537 & 1 & 1.000 & 0.333 & 0.675 \\
2003-09-13 & 4 & 1251 & 1 & 1.000 & 0.667 & 0.769 \\
2003-10-04 & 4 & 210 & 2 & 1.000 & 0.833 & 0.000 \\
2003-11-08 & 4 & 4897 & 3 & 0.667 & 0.667 & 0.018 \\
2003-12-27 & 4 & 390 & 4 & 0.500 & 0.500 & 0.001 \\
2004-01-17 & 4 & 18 & 2 & 1.000 & 1.000 & 0.315 \\
2004-10-16 & 4 & 497 & 8 & 0.250 & \cellcolor{beat}0.542 & 0.953 \\
2005-01-01 & 4 & 3112 & 1 & 1.000 & 1.000 & 0.000 \\
2005-03-05 & 4 & 1108 & 1 & 1.000 & 1.000 & 0.972 \\
2005-05-14 & 1 & 21 & 8 & 0.000 & \cellcolor{beat}0.292 & 0.240 \\
2006-06-24 & 3 & 32 & 8 & 0.250 & \cellcolor{beat}0.583 & 0.961 \\
2006-07-15 & 3 & 82 & 1 & 0.000 & 0.000 & 1.000 \\
2006-08-19 & 3 & 1706 & 1 & 1.000 & 1.000 & 0.979 \\
2006-12-16 & 3 & 2058 & 1 & 1.000 & 1.000 & 0.443 \\
2007-02-17 & 3 & 113 & 1 & 1.000 & 1.000 & 0.000 \\
2007-09-15 & 5 & 1786 & 8 & 0.625 & 0.333 & 0.053 \\
2008-09-27 & 5 & 626 & 8 & 0.250 & \cellcolor{beat}0.500 & 0.960 \\
2008-12-06 & 5 & 265 & 4 & 0.500 & 0.500 & 0.000 \\
2009-01-03 & 5 & 3562 & 1 & 1.000 & 1.000 & 0.492 \\
2009-09-26 & 1 & 965 & 8 & 0.875 & 0.375 & 0.982 \\
\bottomrule
\end{tabular}
\hfill
\begin{tabular}{l c r r|c c|c}
\toprule
\textbf{Emergence} & \textbf{Fold} & \textbf{Pixels} & \textbf{Weeks} & \textbf{Clim.} & \textbf{exPreCast} & \textbf{exPreCast} \\
 & & & & \multicolumn{2}{c|}{\textbf{Week Acc.}} & \textbf{Recall@5\%} \\
\midrule
2011-09-17 & 2 & 70 & 8 & 0.250 & \cellcolor{beat}0.333 & 0.942 \\
2011-10-01 & 2 & 2133 & 1 & 1.000 & 0.333 & 0.992 \\
2012-03-03 & 2 & 105 & 5 & 0.400 & 0.267 & 0.001 \\
2012-06-09 & 3 & 27 & 8 & 0.250 & 0.250 & 0.867 \\
2012-09-08 & 3 & 335 & 8 & 0.750 & 0.542 & 0.972 \\
2012-11-03 & 3 & 50 & 1 & 1.000 & 1.000 & 1.000 \\
2013-11-16 & 3 & 351 & 8 & 0.250 & \cellcolor{beat}0.375 & 0.928 \\
2014-07-19 & 1 & 1564 & 8 & 0.625 & 0.500 & 0.000 \\
2014-10-04 & 1 & 260 & 1 & 1.000 & 1.000 & 0.131 \\
2015-09-12 & 2 & 2236 & 8 & 0.250 & \cellcolor{beat}0.333 & 0.112 \\
2016-01-16 & 2 & 1035 & 1 & 1.000 & 1.000 & 0.882 \\
2016-01-30 & 2 & 778 & 1 & 1.000 & 1.000 & 0.895 \\
2016-03-26 & 2 & 10 & 6 & 0.333 & 0.222 & 0.256 \\
2016-09-10 & 2 & 602 & 8 & 0.250 & \cellcolor{beat}0.333 & 0.728 \\
2017-01-28 & 2 & 315 & 1 & 1.000 & 1.000 & 0.841 \\
2017-03-25 & 4 & 2 & 2 & 1.000 & 1.000 & 1.000 \\
2017-10-28 & 4 & 158 & 8 & 0.250 & \cellcolor{beat}0.333 & 0.958 \\
2018-02-03 & 4 & 161 & 3 & 0.667 & 0.667 & 1.000 \\
2018-06-02 & 5 & 28 & 8 & 0.000 & \cellcolor{beat}0.458 & 0.987 \\
2018-06-16 & 5 & 138 & 1 & 0.000 & 0.000 & 0.937 \\
2018-12-29 & 5 & 2241 & 1 & 1.000 & 1.000 & 0.629 \\
2019-02-02 & 5 & 239 & 1 & 1.000 & 1.000 & 0.000 \\
2019-09-07 & 2 & 2 & 5 & 0.000 & \cellcolor{beat}0.400 & 1.000 \\
\bottomrule
\end{tabular}
\caption{\textbf{The 47 emergences in the test seasons.} Emergence: first bloom week after a bloom-free week. Pixels: bloom pixels on the shelf that week. Weeks: bloom-free issue weeks in the 8 weeks before it. Week Acc.: share of these with $|\hat{k}-k^\ast|\leq1$. Recall@5\%: mean over these weeks. exPreCast: mean of 3 seeds. Shaded: exPreCast above seasonal climatology.}
\label{tab:emerg}
\end{table*}

\section{Input and training variants}
\label{sec:supp_variants}

This section gives the full results behind \cref{fig:sources} and the other variants mentioned in \cref{sec:limits}, which support its finding that more inputs do not close the gap, and show that changes to the shared loss and front end do not close it either. All runs use seed 42, and each row is compared with the same model under the reference setting of its block, by the paired season bootstrap of \cref{sec:supp_models}.

\paragraph{Input sources and future drivers.} \cref{tab:abl} lists the values behind \cref{fig:sources} in three blocks, each compared with its own reference row. The first adds sources one group at a time in the order of \cref{fig:sankey} and compares each step with the full input (S0--S3). The second gives each source alone the same 8 input channels, the 4 fixed channels plus the source with unused channels set to zero, and compares it with the fixed channels alone. The third adds the true future values of 15 drivers to the full input. Of the 80 comparisons of $\Delta$CSI and week accuracy, 8 are significant. Four favour the full input. SimVPv2 scores a lower $\Delta$CSI with S0 alone, and exPreCast a lower week accuracy with S0 or S0--S1 alone and with the fixed channels alone. The other four compare single sources with the fixed channels. Currents raise the $\Delta$CSI of PFGNet but lower its week accuracy, and chlorophyll with SST, or nutrients, lower the $\Delta$CSI of SimVPv2. In Recall@5\%, 6 of the 40 comparisons are significant. Wind alone lowers it for exPreCast and PhyDNet, the full input lowers it for PhyDNet against the fixed channels, and exPreCast scores lower with S0 alone, while S0--S2 raises it for SimVPv2 and nutrients raise it for PFGNet. Apart from wind, which lowers Recall@5\% for two models, none of these repeats across models, and the true future drivers change no score significantly. Each row uses one seed, and between seeds these four models vary by 0.0007 to 0.0029 in $\Delta$CSI, 0.007 to 0.051 in week accuracy and 0.020 to 0.045 in Recall@5\% (one SD, \cref{tab:seeds}), as much as most differences here, so the rows suggest inputs to test, not settled effects.

\definecolor{ablref}{HTML}{E6E6E6}\definecolor{abhi}{HTML}{3FA34D}\definecolor{ablo}{HTML}{E0485A}
\begin{table*}[!t]
\centering
\small
\setlength{\tabcolsep}{3pt}
\renewcommand{\arraystretch}{1.1}
\begin{adjustbox}{max width=\linewidth}
\begin{tabular}{l|ccc|ccc|ccc|ccc}
\toprule
\multirow{2}{*}{\textbf{Input or variant}} & \multicolumn{3}{c|}{\textbf{SimVPv2}} & \multicolumn{3}{c|}{\textbf{exPreCast}} & \multicolumn{3}{c|}{\textbf{PhyDNet}} & \multicolumn{3}{c}{\textbf{PFGNet}} \\
\cmidrule(lr){2-4}\cmidrule(lr){5-7}\cmidrule(lr){8-10}\cmidrule(l){11-13}
 & $\Delta$CSI & Week & Rec. & $\Delta$CSI & Week & Rec. & $\Delta$CSI & Week & Rec. & $\Delta$CSI & Week & Rec. \\
\midrule
\rowcolor{band}\multicolumn{13}{l}{\textbf{\textit{Sources added cumulatively, compared with S0--S3}}} \\
S0: bloom state, chlorophyll, SST, depth (8) & \cellcolor{ablo!34}\textbf{+0.0029}$^{\downarrow}$ & \cellcolor{abhi!26}0.436 & \cellcolor{abhi!17}0.425 & \cellcolor{abhi!29}+0.0079 & \cellcolor{ablo!55}\textbf{0.384}$^{\downarrow}$ & \cellcolor{ablo!30}\textbf{0.541}$^{\downarrow}$ & \cellcolor{abhi!25}+0.0011 & \cellcolor{abhi!12}0.393 & \cellcolor{abhi!23}0.425 & \cellcolor{abhi!14}+0.0072 & \cellcolor{abhi!12}0.376 & \cellcolor{ablo!19}0.439 \\
S0--S1: + wind, currents (16) & \cellcolor{ablo!55}$-$0.0010 & \cellcolor{abhi!15}0.412 & \cellcolor{abhi!12}0.414 & \cellcolor{abhi!30}+0.0080 & \cellcolor{ablo!48}\textbf{0.400}$^{\downarrow}$ & \cellcolor{ablo!24}0.556 & \cellcolor{abhi!26}+0.0012 & \cellcolor{ablo!16}0.382 & \cellcolor{ablo!15}0.391 & \cellcolor{abhi!36}+0.0113 & \cellcolor{ablo!13}0.373 & \cellcolor{ablo!19}0.439 \\
S0--S2: + rain, rivers, nutrients (22) & \cellcolor{abhi!21}+0.0084 & \cellcolor{ablo!14}0.400 & \cellcolor{abhi!26}\textbf{0.446}$^{\uparrow}$ & \cellcolor{abhi!43}+0.0105 & \cellcolor{ablo!42}0.412 & \cellcolor{abhi!13}0.588 & \cellcolor{abhi!27}+0.0015 & \cellcolor{ablo!16}0.382 & \cellcolor{abhi!34}0.450 & \cellcolor{abhi!26}+0.0094 & \cellcolor{ablo!21}0.355 & \cellcolor{ablo!22}0.431 \\
\rowcolor{ablref}S0--S3: + hurricanes, full input (23) & +0.0068 & 0.405 & 0.413 & +0.0048 & 0.480 & 0.585 & $-$0.0013 & 0.392 & 0.398 & +0.0069 & 0.375 & 0.455 \\
\rowcolor{band}\multicolumn{13}{l}{\textbf{\textit{One source in 8 channels, compared with the fixed channels}}} \\
\rowcolor{ablref}Fixed: bloom, valid retrieval, depth, clear-sky days & +0.0073 & 0.406 & 0.438 & +0.0042 & 0.401 & 0.566 & +0.0024 & 0.377 & 0.438 & +0.0035 & 0.396 & 0.427 \\
+ chlorophyll and SST & \cellcolor{ablo!36}\textbf{+0.0029}$^{\downarrow}$ & \cellcolor{abhi!25}0.436 & \cellcolor{ablo!17}0.425 & \cellcolor{abhi!32}+0.0079 & \cellcolor{ablo!20}0.384 & \cellcolor{ablo!22}0.541 & \cellcolor{ablo!19}+0.0011 & \cellcolor{abhi!19}0.393 & \cellcolor{ablo!17}0.425 & \cellcolor{abhi!32}+0.0072 & \cellcolor{ablo!21}0.376 & \cellcolor{abhi!17}0.439 \\
+ wind & \cellcolor{ablo!21}+0.0057 & \cellcolor{ablo!23}0.381 & \cellcolor{abhi!13}0.440 & \cellcolor{ablo!16}+0.0034 & \cellcolor{ablo!38}0.342 & \cellcolor{ablo!46}\textbf{0.484}$^{\downarrow}$ & \cellcolor{ablo!38}$-$0.0024 & \cellcolor{abhi!19}0.392 & \cellcolor{ablo!55}\textbf{0.334}$^{\downarrow}$ & \cellcolor{ablo!21}+0.0018 & \cellcolor{ablo!18}0.382 & \cellcolor{ablo!32}0.378 \\
+ currents & \cellcolor{abhi!15}+0.0079 & \cellcolor{ablo!24}0.379 & \cellcolor{abhi!24}0.466 & \cellcolor{abhi!22}+0.0060 & \cellcolor{ablo!27}0.368 & \cellcolor{abhi!15}0.573 & \cellcolor{abhi!23}+0.0044 & \cellcolor{abhi!19}0.392 & \cellcolor{ablo!27}0.402 & \cellcolor{abhi!36}\textbf{+0.0079}$^{\uparrow}$ & \cellcolor{ablo!36}\textbf{0.342}$^{\downarrow}$ & \cellcolor{abhi!28}0.465 \\
+ rain and rivers & \cellcolor{ablo!26}+0.0048 & \cellcolor{abhi!19}0.422 & \cellcolor{ablo!15}0.431 & \cellcolor{abhi!38}+0.0089 & \cellcolor{abhi!21}0.420 & \cellcolor{ablo!22}0.541 & \cellcolor{ablo!21}+0.0008 & \cellcolor{abhi!16}0.387 & \cellcolor{abhi!17}0.451 & \cellcolor{abhi!24}+0.0057 & \cellcolor{abhi!32}0.440 & \cellcolor{abhi!16}0.436 \\
+ nutrients & \cellcolor{ablo!42}\textbf{+0.0018}$^{\downarrow}$ & \cellcolor{ablo!37}0.350 & \cellcolor{abhi!23}0.465 & \cellcolor{abhi!25}+0.0066 & \cellcolor{abhi!13}0.403 & \cellcolor{ablo!25}0.535 & \cellcolor{abhi!15}+0.0030 & \cellcolor{abhi!21}0.398 & \cellcolor{abhi!12}0.439 & \cellcolor{abhi!22}+0.0054 & \cellcolor{ablo!19}0.380 & \cellcolor{abhi!25}\textbf{0.459}$^{\uparrow}$ \\
All 23 channels, full input & \cellcolor{ablo!15}+0.0068 & \cellcolor{ablo!12}0.405 & \cellcolor{ablo!22}0.413 & \cellcolor{abhi!15}+0.0048 & \cellcolor{abhi!47}\textbf{0.480}$^{\uparrow}$ & \cellcolor{abhi!20}0.585 & \cellcolor{ablo!32}$-$0.0013 & \cellcolor{abhi!19}0.392 & \cellcolor{ablo!29}\textbf{0.398}$^{\downarrow}$ & \cellcolor{abhi!31}+0.0069 & \cellcolor{ablo!21}0.375 & \cellcolor{abhi!24}0.455 \\
\rowcolor{band}\multicolumn{13}{l}{\textbf{\textit{True future drivers, compared with S0--S3}}} \\
S0--S3 + true future values of 15 drivers (38) & \cellcolor{abhi!16}+0.0076 & \cellcolor{ablo!42}0.338 & \cellcolor{abhi!19}0.430 & \cellcolor{abhi!31}+0.0083 & \cellcolor{ablo!36}0.427 & \cellcolor{ablo!14}0.580 & \cellcolor{ablo!22}$-$0.0032 & \cellcolor{ablo!19}0.377 & \cellcolor{abhi!13}0.401 & \cellcolor{abhi!20}+0.0083 & \cellcolor{abhi!27}0.408 & \cellcolor{abhi!19}0.473 \\
\bottomrule
\end{tabular}
\end{adjustbox}
\caption{\textbf{Source ablations and true future drivers} (seed 42). $\Delta$CSI: T1, as in \cref{tab:main}. Week: T2 week accuracy. Rec.: T2 Recall@5\%. Input channels in brackets. The chlorophyll and SST row is S0. Future drivers: true target-week values of the 15 drivers. Gray: reference row of each block. Green, red: above or below it, darker for larger differences within each score. Bold with $^{\uparrow}$ or $^{\downarrow}$: $p<.05$.}
\label{tab:abl}
\end{table*}

\paragraph{Training objective.} The shared focal plus Tversky loss holds up against plain cross-entropy (first block of \cref{tab:variants}). With cross-entropy, $\Delta$CSI falls for exPreCast ($-0.0159$, $p<.001$) and SimVPv2 ($-0.0057$, $p=.055$), and the week accuracy of exPreCast falls as well ($-0.073$, $p=.010$), while that of SimVPv2 changes little ($p=.105$). Recall@5\% moves in opposite directions, up for SimVPv2 ($+0.073$) and down for exPreCast ($-0.129$, both $p=.003$). The shared loss is thus a sound default, and a simple change of objective does not close the gap.

\paragraph{Missing data, fusion and daily drivers.} \cref{tab:variants} also tests three design choices of the shared front end. Partial convolution skips unobserved pixels, and the alternative fills them and passes the mask as an ordinary channel. The fusion variants feed the 8 satellite and depth channels as the main input and the 15 driver channels as a side input, merged by gating per source with a variable selection network (VSN), by feature-wise modulation (FiLM) or by cross-attention, at the input or in a middle layer at a quarter of the resolution. A small daily encoder reads the 7 daily values of currents, rivers and hurricanes, and the latest nutrient sample with its age, instead of hand-made weekly summaries. Of the 14 comparisons of $\Delta$CSI, one is significant and favours partial convolution, since SimVPv2 scores lower with the mask as a plain channel. In week accuracy, no variant scores significantly above the default, and four score below it, FiLM in a middle layer for exPreCast and the daily encoder in three of four cases. In Recall@5\%, FiLM raises the score of SimVPv2, at the input ($+0.093$) and in a middle layer ($+0.053$), but all four fusion variants lower that of exPreCast ($-0.053$ to $-0.074$), and the mask as a plain channel lowers that of SimVPv2. No variant improves on the default for both models, so concatenation, partial convolution and weekly values are sound defaults.

\begin{table}[!t]
\centering
\small
\setlength{\tabcolsep}{3pt}
\renewcommand{\arraystretch}{1.1}
\begin{adjustbox}{max width=\linewidth}
\begin{tabular}{l|ccc|ccc}
\toprule
\multirow{2}{*}{\textbf{Variant}} & \multicolumn{3}{c|}{\textbf{SimVPv2}} & \multicolumn{3}{c}{\textbf{exPreCast}} \\
\cmidrule(lr){2-4}\cmidrule(l){5-7}
 & $\Delta$CSI & Week & Rec. & $\Delta$CSI & Week & Rec. \\
\midrule
\rowcolor{ablref}Setting of \cref{tab:main} & +0.0068 & 0.405 & 0.413 & +0.0048 & 0.480 & 0.585 \\
\rowcolor{band}\multicolumn{7}{l}{\textbf{\textit{Loss (instead of focal plus Tversky)}}} \\
Cross-entropy & \cellcolor{ablo!27}$-$0.0057 & \cellcolor{ablo!31}$-$0.058 & \cellcolor{abhi!36}\textbf{+0.073}$^{\uparrow}$ & \cellcolor{ablo!55}\textbf{$-$0.0159}$^{\downarrow}$ & \cellcolor{ablo!36}\textbf{$-$0.073}$^{\downarrow}$ & \cellcolor{ablo!55}\textbf{$-$0.129}$^{\downarrow}$ \\
\rowcolor{band}\multicolumn{7}{l}{\textbf{\textit{Missing data (instead of partial convolution)}}} \\
Mask as an input channel & \cellcolor{ablo!23}\textbf{$-$0.0042}$^{\downarrow}$ & \cellcolor{abhi!27}+0.045 & \cellcolor{ablo!29}\textbf{$-$0.050}$^{\downarrow}$ & \cellcolor{ablo!15}$-$0.0012 & \cellcolor{ablo!23}$-$0.032 & \cellcolor{ablo!30}$-$0.055 \\
\rowcolor{band}\multicolumn{7}{l}{\textbf{\textit{Fusion of sources (instead of concatenation)}}} \\
VSN gating & \cellcolor{ablo!24}$-$0.0045 & \cellcolor{abhi!32}+0.059 & \cellcolor{ablo!20}$-$0.025 & \cellcolor{ablo!13}$-$0.0003 & \cellcolor{ablo!33}$-$0.062 & \cellcolor{ablo!35}\textbf{$-$0.070}$^{\downarrow}$ \\
FiLM at input & \cellcolor{abhi!22}+0.0036 & \cellcolor{ablo!13}$-$0.002 & \cellcolor{abhi!43}\textbf{+0.093}$^{\uparrow}$ & \cellcolor{abhi!17}+0.0017 & \cellcolor{ablo!35}$-$0.069 & \cellcolor{ablo!30}\textbf{$-$0.053}$^{\downarrow}$ \\
FiLM in a middle layer & \cellcolor{ablo!24}$-$0.0045 & \cellcolor{ablo!14}$-$0.006 & \cellcolor{abhi!30}\textbf{+0.053}$^{\uparrow}$ & \cellcolor{abhi!25}+0.0049 & \cellcolor{ablo!55}\textbf{$-$0.128}$^{\downarrow}$ & \cellcolor{ablo!37}\textbf{$-$0.074}$^{\downarrow}$ \\
Cross-attention in a middle layer & \cellcolor{abhi!14}+0.0006 & \cellcolor{abhi!27}+0.044 & \cellcolor{abhi!21}+0.026 & \cellcolor{ablo!13}$-$0.0003 & \cellcolor{ablo!32}$-$0.059 & \cellcolor{ablo!30}\textbf{$-$0.056}$^{\downarrow}$ \\
\rowcolor{band}\multicolumn{7}{l}{\textbf{\textit{Daily drivers (instead of weekly values)}}} \\
Daily encoder added to weekly values & \cellcolor{ablo!21}$-$0.0034 & \cellcolor{ablo!42}\textbf{$-$0.088}$^{\downarrow}$ & \cellcolor{ablo!16}$-$0.012 & \cellcolor{ablo!17}$-$0.0018 & \cellcolor{ablo!37}\textbf{$-$0.075}$^{\downarrow}$ & \cellcolor{ablo!32}$-$0.061 \\
Daily encoder replaces weekly values & \cellcolor{abhi!18}+0.0023 & \cellcolor{ablo!31}\textbf{$-$0.056}$^{\downarrow}$ & \cellcolor{abhi!19}+0.020 & \cellcolor{abhi!21}+0.0034 & \cellcolor{ablo!29}$-$0.052 & \cellcolor{ablo!28}$-$0.049 \\
\bottomrule
\end{tabular}
\end{adjustbox}
\caption{\textbf{Training and front-end variants} (seed 42). Gray: the setting of \cref{tab:main}, with focal plus Tversky loss, partial convolution, the 23 channels concatenated and weekly values. Other rows: change from it when one part is replaced. Columns as in \cref{tab:abl}. Green, red: higher or lower, darker for larger changes within each score. Bold with $^{\uparrow}$ or $^{\downarrow}$: $p<.05$.}
\label{tab:variants}
\end{table}

\section{Cross-sensor transfer}
\label{sec:supp_sensor}

This section gives the setup and full results of the cross-sensor test in \cref{sec:limits}, which asks whether MODIS skill carries over to VIIRS, which continues the MODIS record as Aqua MODIS approaches the end of its science operations~\cite{nasa_modis_viirs}, and supports its finding that fine-tuning carries map skill over while warnings can move the other way.

\paragraph{Setup.} In deployment, all folds are tested on the same weeks, and MODIS chlorophyll and SST are treated as missing. Zero-shot models keep the warning thresholds of the MODIS validation seasons. Fine-tuned models use thresholds from the VIIRS validation seasons. Seasonal climatology is fitted on MODIS training seasons throughout. Fine-tuning starts from the seed-42 checkpoint of \cref{tab:main} and trains for up to 10 more epochs at one tenth of each model's learning rate, on the fold's training seasons since 2012 with the bloom, valid-retrieval and clear-sky channels and the targets taken from VIIRS. The epoch with the lowest VIIRS validation loss is kept. Fold 2 has no VIIRS validation season, so it keeps the last epoch and its MODIS validation seasons and thresholds.

\paragraph{Full results.} \cref{tab:sensorfull} extends \cref{tab:sensor} with AP, Recall@5\%, the confidence intervals of onset F1, and zero-shot models whose warning thresholds are chosen again on the VIIRS validation seasons. Choosing the thresholds on VIIRS changes onset F1 by at most 0.083, in either direction, which is small against the width of the intervals. In deployment, this change alone accounts for the lower T1 onset F1 of fine-tuned exPreCast (0.519 zero-shot, 0.436 with VIIRS thresholds, 0.434 fine-tuned), while the drop of fine-tuned SimVPv2 (0.582 to 0.463) remains after it. A climatology fitted on the VIIRS training seasons is a stronger reference. It narrows the T1 gap to persistence ($\Delta$CSI $-0.026$ and $-0.030$) and leads warnings of new blooms in deployment (onset F1 0.400 against at most 0.316), while the learned models keep their lead in $\Delta$CSI and, except zero-shot SimVPv2 on the VIIRS test seasons, in AP. AP rises with fine-tuning in all four comparisons, in line with $\Delta$CSI.

\begin{table*}[!t]
\centering
\small
\setlength{\tabcolsep}{3.4pt}
\renewcommand{\arraystretch}{1.1}
\begin{adjustbox}{max width=\linewidth}
\begin{tabular}{l l|c c|c c|c c|c c}
\toprule
\multirow{2}{*}{\textbf{Model}} & \multirow{2}{*}{\textbf{Setting}} & \multicolumn{4}{c|}{\textbf{T1}} & \multicolumn{4}{c}{\textbf{T2}} \\
\cmidrule(lr){3-6}\cmidrule(l){7-10}
 & & $\boldsymbol{\Delta}$\textbf{CSI} & \textbf{AP} & \textbf{Onset F1} & \textbf{95\% CI} & \textbf{Week Acc.} & \textbf{Recall@5\%} & \textbf{Onset F1} & \textbf{95\% CI} \\
\midrule
\rowcolor{band}\multicolumn{10}{l}{\textbf{\textit{(a) MODIS test: 8 test seasons since 2012}}} \\
Persistence &  & 0 & 0.067\std{.043} & -- & -- & -- & -- & -- & -- \\
Seasonal climatology &  & $-$0.0183\std{.0279} & 0.194\std{.069} & 0.525 & 0.383--0.627 & 0.410\std{.183} & 0.519\std{.127} & 0.416 & 0.228--0.564 \\
SimVPv2 & MODIS-trained & \cellcolor{beat}\textbf{+0.0085}\std{.0194} & 0.170\std{.078} & \cellcolor{beat}0.544 & 0.404--0.669 & \cellcolor{beat}0.463\std{.170} & 0.419\std{.365} & \textbf{0.343} & 0.228--0.405 \\
exPreCast & MODIS-trained & \cellcolor{beat}+0.0078\std{.0124} & \textbf{0.181}\std{.088} & \cellcolor{beat}\textbf{0.562} & 0.458--0.656 & \cellcolor{beat}\textbf{0.552}\std{.167} & \cellcolor{beat}\textbf{0.652}\std{.394} & \textbf{0.343} & 0.197--0.453 \\
\rowcolor{band}\multicolumn{10}{l}{\textbf{\textit{(b) VIIRS test: same seasons and weeks}}} \\
Persistence &  & 0 & 0.111\std{.069} & -- & -- & -- & -- & -- & -- \\
Seasonal climatology & MODIS-fitted & $-$0.0586\std{.0394} & 0.214\std{.121} & 0.493 & 0.356--0.617 & 0.464\std{.267} & 0.282\std{.196} & 0.242 & 0.088--0.392 \\
Seasonal climatology & VIIRS-fitted & $-$0.0263\std{.0371} & 0.251\std{.137} & 0.492 & 0.335--0.649 & 0.418\std{.227} & 0.400\std{.292} & 0.328 & 0.147--0.476 \\
SimVPv2 & zero-shot & $-$0.0155\std{.0210} & \cellcolor{beat}0.234\std{.142} & \cellcolor{beat}0.539 & 0.439--0.631 & 0.405\std{.203} & \cellcolor{beat}0.459\std{.295} & \cellcolor{beat}0.361 & 0.224--0.472 \\
 & zero-shot, VIIRS thresholds & = & = & \cellcolor{beat}0.556 & 0.486--0.628 & = & = & \cellcolor{beat}0.339 & 0.197--0.490 \\
 & fine-tuned & $-$0.0018\std{.0168} & \cellcolor{beat}0.272\std{.157} & \cellcolor{beat}\textbf{0.587} & 0.527--0.644 & 0.379\std{.091} & \cellcolor{beat}0.445\std{.292} & \cellcolor{beat}\textbf{0.377} & 0.174--0.522 \\
exPreCast & zero-shot & $-$0.0173\std{.0273} & \cellcolor{beat}0.254\std{.155} & 0.473 & 0.317--0.600 & \cellcolor{beat}\textbf{0.496}\std{.124} & \cellcolor{beat}\textbf{0.579}\std{.249} & \cellcolor{beat}0.304 & 0.173--0.440 \\
 & zero-shot, VIIRS thresholds & = & = & \cellcolor{beat}0.538 & 0.413--0.633 & = & = & \cellcolor{beat}0.281 & 0.122--0.490 \\
 & fine-tuned & \cellcolor{beat}\textbf{+0.0061}\std{.0243} & \cellcolor{beat}\textbf{0.307}\std{.182} & \cellcolor{beat}0.554 & 0.447--0.614 & \cellcolor{beat}0.478\std{.112} & \cellcolor{beat}0.575\std{.291} & \cellcolor{beat}0.285 & 0.128--0.500 \\
\rowcolor{band}\multicolumn{10}{l}{\textbf{\textit{(c) VIIRS deployment: 2019-09 to 2024-08}}} \\
Persistence &  & 0 & 0.137 & -- & -- & -- & -- & -- & -- \\
Seasonal climatology & MODIS-fitted & $-$0.0680\std{.0112} & 0.234\std{.022} & 0.440 & 0.212--0.531 & 0.387\std{.045} & 0.455\std{.039} & 0.273 & 0.107--0.423 \\
Seasonal climatology & VIIRS-fitted & $-$0.0298\std{.0143} & 0.274\std{.039} & 0.449 & 0.285--0.518 & 0.280\std{.065} & 0.354\std{.024} & 0.400 & 0.140--0.629 \\
SimVPv2 & zero-shot & $-$0.0103\std{.0109} & \cellcolor{beat}0.290\std{.025} & \cellcolor{beat}0.575 & 0.399--0.682 & \cellcolor{beat}\textbf{0.427}\std{.114} & \cellcolor{beat}0.460\std{.106} & \cellcolor{beat}0.309 & 0.119--0.415 \\
 & zero-shot, VIIRS thresholds & = & = & \cellcolor{beat}\textbf{0.582} & -- & = & = & \cellcolor{beat}\textbf{0.316} & -- \\
 & fine-tuned & $-$0.0026\std{.0075} & \cellcolor{beat}0.309\std{.028} & \cellcolor{beat}0.463 & 0.287--0.515 & \cellcolor{beat}0.413\std{.119} & 0.431\std{.092} & \cellcolor{beat}0.314 & 0.122--0.417 \\
exPreCast & zero-shot & $-$0.0102\std{.0234} & \cellcolor{beat}0.282\std{.022} & \cellcolor{beat}0.519 & 0.343--0.623 & \cellcolor{beat}0.407\std{.049} & \cellcolor{beat}0.518\std{.063} & 0.186 & 0.145--0.349 \\
 & zero-shot, VIIRS thresholds & = & = & 0.436 & -- & = & = & 0.173 & -- \\
 & fine-tuned & \cellcolor{beat}\textbf{+0.0100}\std{.0065} & \cellcolor{beat}\textbf{0.326}\std{.024} & 0.434 & 0.243--0.544 & 0.373\std{.068} & \cellcolor{beat}\textbf{0.520}\std{.064} & 0.222 & 0.046--0.346 \\
\rowcolor{band}\multicolumn{10}{l}{\textbf{\textit{(d) VIIRS deployment with MODIS chlorophyll and SST kept (diagnostic)}}} \\
SimVPv2 & zero-shot & -- & -- & 0.572 & -- & -- & -- & 0.347 & -- \\
 & fine-tuned & -- & -- & 0.535 & -- & -- & -- & 0.375 & -- \\
exPreCast & zero-shot & -- & -- & 0.513 & -- & -- & -- & 0.270 & -- \\
 & fine-tuned & -- & -- & 0.532 & -- & -- & -- & 0.313 & -- \\
\bottomrule
\end{tabular}
\end{adjustbox}
\caption{\textbf{Transfer from MODIS to VIIRS, full results} (seed 42). Columns as in \cref{tab:sensor}, plus T1 AP, T2 Recall@5\% and the 95\% CI of onset F1. (d): the deployment test with MODIS chlorophyll and SST kept as inputs, a diagnostic scored by onset F1 only. VIIRS thresholds: the zero-shot model with warning thresholds chosen on the VIIRS validation seasons, so =: same as the zero-shot row. VIIRS-fitted: the climatology refitted on the VIIRS training seasons of the fine-tuned models. Shading compares with the MODIS-fitted row. $\pm$ as in \cref{tab:sensor}. --: not computed. Shaded and bold as in \cref{tab:sensor}.}
\label{tab:sensorfull}
\end{table*}

\begin{table*}[!t]
\centering
\small
\setlength{\tabcolsep}{3.6pt}
\renewcommand{\arraystretch}{1.1}
\begin{adjustbox}{max width=\linewidth}
\begin{tabular}{l|cccccccc|c|c c}
\toprule
\multirow{2}{*}{\textbf{Method}} & \multicolumn{8}{c|}{\textbf{CSI at lead $k$ (weeks)}} & \multirow{2}{*}{\textbf{Mean}} & \multirow{2}{*}{$\boldsymbol{\Delta}$\textbf{CSI}} & \multirow{2}{*}{\textbf{Share (\%)}} \\
\cmidrule(lr){2-9}
 & 1 & 2 & 3 & 4 & 5 & 6 & 7 & 8 & & & \\
\midrule
\rowcolor{band}\multicolumn{12}{l}{\textbf{\textit{Baselines and upper bound}}} \\
Persistence & 0.293 & 0.225 & 0.186 & 0.139 & 0.120 & 0.092 & 0.073 & 0.065 & 0.149 & -- & -- \\
Upper bound & 0.593 & 0.522 & 0.449 & 0.362 & 0.310 & 0.249 & 0.203 & 0.180 & 0.358 & +0.2091 & 100.0 \\
Seasonal climatology & 0.167 & 0.158 & 0.149 & 0.129 & 0.115 & 0.098 & 0.083 & 0.074 & 0.122 & $-$0.0274 & $-$13.1 \\
Persistence along current & 0.234 & 0.145 & 0.105 & 0.066 & 0.051 & 0.039 & 0.034 & 0.027 & 0.088 & $-$0.0614 & $-$29.4 \\
Persistence along bloom motion & 0.265 & 0.181 & 0.134 & 0.097 & 0.082 & 0.060 & 0.048 & 0.038 & 0.113 & $-$0.0361 & $-$17.3 \\
\rowcolor{band}\multicolumn{12}{l}{\textbf{\textit{Classical machine learning}}} \\
Logistic regression & 0.281 & 0.218 & 0.179 & 0.136 & 0.111 & 0.087 & 0.066 & 0.057 & 0.142 & $-$0.0073 & $-$3.5 \\
HGB & 0.292 & \cellcolor{beat}0.233 & \cellcolor{beat}0.197 & \cellcolor{beat}0.152 & \cellcolor{beat}0.127 & \cellcolor{beat}\textbf{0.104} & \cellcolor{beat}\textbf{0.083} & \cellcolor{beat}\textbf{0.074} & \cellcolor{beat}0.158 & \cellcolor{beat}+0.0087 & \cellcolor{beat}4.2 \\
Random forest & 0.292 & \cellcolor{beat}0.232 & \cellcolor{beat}0.191 & \cellcolor{beat}0.144 & 0.117 & 0.088 & 0.066 & 0.056 & 0.148 & $-$0.0010 & $-$0.5 \\
Extra trees & \cellcolor{beat}0.298 & \cellcolor{beat}\textbf{0.239} & \cellcolor{beat}\textbf{0.200} & \cellcolor{beat}\textbf{0.154} & \cellcolor{beat}\textbf{0.132} & \cellcolor{beat}\textbf{0.104} & \cellcolor{beat}0.081 & \cellcolor{beat}0.068 & \cellcolor{beat}\textbf{0.159} & \cellcolor{beat}\textbf{+0.0103} & \cellcolor{beat}\textbf{4.9} \\
\rowcolor{band}\multicolumn{12}{l}{\textbf{\textit{Deep spatiotemporal, non-recurrent}}} \\
SimVPv2 & \cellcolor{beat}\textbf{0.306} & \cellcolor{beat}0.229 & \cellcolor{beat}0.189 & \cellcolor{beat}0.146 & 0.120 & \cellcolor{beat}0.094 & \cellcolor{beat}0.074 & 0.064 & \cellcolor{beat}0.153 & \cellcolor{beat}+0.0035 & \cellcolor{beat}1.7 \\
TAU & 0.287 & \cellcolor{beat}0.227 & 0.183 & 0.139 & 0.114 & 0.087 & 0.071 & 0.062 & 0.146 & $-$0.0029 & $-$1.4 \\
PFGNet & \cellcolor{beat}0.300 & \cellcolor{beat}0.234 & \cellcolor{beat}0.194 & \cellcolor{beat}0.150 & \cellcolor{beat}0.130 & \cellcolor{beat}0.100 & 0.072 & 0.065 & \cellcolor{beat}0.156 & \cellcolor{beat}+0.0066 & \cellcolor{beat}3.2 \\
U-TAE & \cellcolor{beat}0.302 & \cellcolor{beat}0.234 & \cellcolor{beat}0.194 & \cellcolor{beat}0.146 & \cellcolor{beat}0.121 & \cellcolor{beat}0.096 & \cellcolor{beat}0.074 & 0.063 & \cellcolor{beat}0.154 & \cellcolor{beat}+0.0047 & \cellcolor{beat}2.2 \\
PredFormer & 0.272 & 0.222 & \cellcolor{beat}0.190 & \cellcolor{beat}0.144 & \cellcolor{beat}0.123 & \cellcolor{beat}0.103 & \cellcolor{beat}0.081 & \cellcolor{beat}\textbf{0.074} & \cellcolor{beat}0.151 & \cellcolor{beat}+0.0021 & \cellcolor{beat}1.0 \\
exPreCast & \cellcolor{beat}0.295 & \cellcolor{beat}0.234 & \cellcolor{beat}0.194 & \cellcolor{beat}0.145 & \cellcolor{beat}0.125 & \cellcolor{beat}0.099 & 0.073 & \cellcolor{beat}0.066 & \cellcolor{beat}0.154 & \cellcolor{beat}+0.0045 & \cellcolor{beat}2.2 \\
\rowcolor{band}\multicolumn{12}{l}{\textbf{\textit{Deep spatiotemporal, recurrent}}} \\
ConvLSTM & 0.269 & 0.215 & 0.177 & 0.139 & 0.118 & \cellcolor{beat}0.098 & \cellcolor{beat}0.077 & \cellcolor{beat}0.070 & 0.145 & $-$0.0038 & $-$1.8 \\
PredRNN & 0.278 & 0.218 & 0.179 & 0.137 & 0.116 & 0.092 & 0.071 & 0.063 & 0.144 & $-$0.0049 & $-$2.3 \\
PhyDNet & \cellcolor{beat}0.305 & \cellcolor{beat}0.230 & 0.182 & 0.139 & 0.118 & \cellcolor{beat}0.094 & 0.072 & 0.064 & \cellcolor{beat}0.150 & \cellcolor{beat}+0.0012 & \cellcolor{beat}0.6 \\
\bottomrule
\end{tabular}
\end{adjustbox}
\caption{\textbf{T1 area-matched CSI by lead, with counts pooled over the 5 folds.} Mean: average over the 8 leads. $\Delta$CSI: mean minus persistence. Share: $\Delta$CSI as a percentage of the gap between persistence and the upper bound. Along current: the smoothed current bloom moved with the issue week's HYCOM surface current. Along bloom motion: moved with its TV-L1 motion from the previous week, at constant speed. Both are tuned on the validation seasons. Dilation equals persistence under matched areas and is omitted. Learned models: mean of 3 seeds. Shaded: above persistence. Bold: best learned model.}
\label{tab:pooled}
\end{table*}

\begin{table*}[!t]
\centering
\small
\setlength{\tabcolsep}{2.6pt}
\renewcommand{\arraystretch}{1.1}
\begin{adjustbox}{max width=\linewidth}
\begin{tabular}{l|ccccc|cc|ccccc|cc|ccccc|cc}
\toprule
\multirow{2}{*}{\textbf{Method}} & \multicolumn{7}{c|}{\textbf{T1 $\boldsymbol{\Delta}$CSI}} & \multicolumn{7}{c|}{\textbf{T2 Week Acc.}} & \multicolumn{7}{c}{\textbf{T2 Recall@5\%}} \\
\cmidrule(lr){2-8}\cmidrule(lr){9-15}\cmidrule(l){16-22}
 & 1 & 2 & 3 & 4 & 5 & Mean & $p$ & 1 & 2 & 3 & 4 & 5 & Mean & $p$ & 1 & 2 & 3 & 4 & 5 & Mean & $p$ \\
\midrule
\rowcolor{band}\multicolumn{22}{l}{\textbf{\textit{Baselines}}} \\
Persistence (CSI) & 0.166 & 0.114 & 0.146 & 0.072 & 0.165 & 0.133 & -- & -- & -- & -- & -- & -- & -- & -- & -- & -- & -- & -- & -- & -- & -- \\
Seasonal climatology & $-$0.0397 & $-$0.0238 & $-$0.0386 & $-$0.0281 & $-$0.0109 & $-$0.0282 & -- & 0.520 & 0.318 & 0.432 & 0.512 & 0.375 & 0.432 & -- & 0.525 & 0.575 & 0.547 & 0.431 & 0.367 & 0.489 & -- \\
Dilation & 0.0000 & 0.0000 & 0.0000 & 0.0000 & 0.0000 & 0.0000 & -- & 0.400 & 0.318 & 0.459 & 0.585 & 0.375 & 0.428 & -- & 0.049 & 0.048 & 0.049 & 0.048 & 0.049 & 0.049 & -- \\
Location climatology & -- & -- & -- & -- & -- & -- & -- & -- & -- & -- & -- & -- & -- & -- & 0.390 & 0.505 & 0.732 & 0.483 & 0.412 & 0.505 & -- \\
\rowcolor{band}\multicolumn{22}{l}{\textbf{\textit{Classical machine learning}}} \\
Logistic regression & \cellcolor{beat}+0.0019 & $-$0.0162 & $-$0.0090 & $-$0.0215 & $-$0.0094 & $-$0.0108 & $<$.001 & 0.413 & 0.265 & 0.387 & 0.488 & 0.281 & 0.367 & .312 & 0.180 & 0.126 & 0.456 & 0.275 & 0.314 & 0.270 & $<$.001 \\
HGB & \cellcolor{beat}\textbf{+0.0165} & \cellcolor{beat}+0.0006 & \cellcolor{beat}+0.0087 & $-$0.0039 & \cellcolor{beat}+0.0063 & \cellcolor{beat}+0.0057 & .232 & 0.400 & \cellcolor{beat}0.386 & 0.351 & 0.504 & 0.281 & 0.385 & .307 & \textbf{0.485} & 0.487 & 0.651 & 0.454 & \cellcolor{beat}\textbf{0.573} & \cellcolor{beat}0.530 & .558 \\
Random forest & \cellcolor{beat}+0.0028 & $-$0.0160 & \cellcolor{beat}+0.0055 & $-$0.0027 & \cellcolor{beat}+0.0001 & $-$0.0021 & .314 & 0.280 & 0.318 & 0.342 & 0.585 & 0.344 & 0.374 & .320 & 0.408 & 0.421 & 0.648 & 0.385 & 0.354 & 0.443 & .335 \\
Extra trees & \cellcolor{beat}+0.0111 & \cellcolor{beat}+0.0078 & \cellcolor{beat}+0.0100 & \cellcolor{beat}+0.0021 & \cellcolor{beat}\textbf{+0.0129} & \cellcolor{beat}\textbf{+0.0088} & $<$.001 & 0.280 & 0.318 & 0.351 & 0.585 & 0.312 & 0.369 & .260 & 0.298 & 0.512 & 0.715 & \cellcolor{beat}0.485 & \cellcolor{beat}0.485 & 0.499 & .859 \\
\rowcolor{band}\multicolumn{22}{l}{\textbf{\textit{Deep spatiotemporal, non-recurrent}}} \\
SimVPv2 & \cellcolor{beat}+0.0046 & \cellcolor{beat}+0.0050 & \cellcolor{beat}\textbf{+0.0180} & \cellcolor{beat}\textbf{+0.0046} & $-$0.0031 & \cellcolor{beat}+0.0058 & .054 & 0.373 & \cellcolor{beat}0.341 & 0.324 & 0.472 & 0.354 & 0.373 & .245 & 0.284 & 0.451 & 0.705 & 0.310 & \cellcolor{beat}0.425 & 0.435 & .290 \\
TAU & \cellcolor{beat}+0.0019 & \cellcolor{beat}+0.0060 & $-$0.0192 & \cellcolor{beat}+0.0032 & $-$0.0075 & $-$0.0031 & .539 & 0.347 & \cellcolor{beat}0.379 & 0.360 & 0.504 & \cellcolor{beat}0.438 & 0.405 & .565 & 0.262 & 0.372 & 0.626 & 0.379 & 0.361 & 0.400 & .050 \\
PFGNet & \cellcolor{beat}+0.0149 & \cellcolor{beat}+0.0026 & \cellcolor{beat}+0.0175 & $-$0.0024 & $-$0.0023 & \cellcolor{beat}+0.0061 & .087 & 0.320 & 0.303 & 0.351 & \cellcolor{beat}0.618 & \cellcolor{beat}0.458 & 0.410 & .730 & 0.304 & 0.418 & 0.654 & 0.381 & 0.379 & 0.427 & .105 \\
U-TAE & \cellcolor{beat}+0.0054 & \cellcolor{beat}+0.0015 & \cellcolor{beat}+0.0132 & $-$0.0007 & \cellcolor{beat}+0.0039 & \cellcolor{beat}+0.0047 & .161 & 0.280 & \cellcolor{beat}\textbf{0.402} & 0.423 & \cellcolor{beat}0.626 & \cellcolor{beat}0.438 & \cellcolor{beat}0.434 & .937 & 0.241 & 0.422 & 0.624 & 0.406 & \cellcolor{beat}0.432 & 0.425 & .067 \\
PredFormer & \cellcolor{beat}+0.0037 & \cellcolor{beat}+0.0014 & \cellcolor{beat}+0.0051 & $-$0.0016 & \cellcolor{beat}+0.0002 & \cellcolor{beat}+0.0018 & .649 & \textbf{0.427} & \cellcolor{beat}0.364 & 0.270 & \cellcolor{beat}0.642 & \cellcolor{beat}0.406 & 0.422 & .912 & 0.454 & 0.537 & \cellcolor{beat}0.773 & \cellcolor{beat}\textbf{0.541} & \cellcolor{beat}0.427 & \cellcolor{beat}0.546 & .276 \\
exPreCast & \cellcolor{beat}+0.0066 & \cellcolor{beat}\textbf{+0.0105} & \cellcolor{beat}+0.0064 & \cellcolor{beat}+0.0020 & $-$0.0006 & \cellcolor{beat}+0.0050 & .011 & 0.413 & \cellcolor{beat}0.364 & \cellcolor{beat}\textbf{0.486} & 0.561 & \cellcolor{beat}\textbf{0.479} & \cellcolor{beat}\textbf{0.461} & .527 & 0.338 & \cellcolor{beat}\textbf{0.665} & \cellcolor{beat}\textbf{0.794} & \cellcolor{beat}0.518 & \cellcolor{beat}0.507 & \cellcolor{beat}\textbf{0.564} & .113 \\
\rowcolor{band}\multicolumn{22}{l}{\textbf{\textit{Deep spatiotemporal, recurrent}}} \\
ConvLSTM & $-$0.0006 & $-$0.0009 & \cellcolor{beat}+0.0166 & \cellcolor{beat}+0.0013 & $-$0.0163 & 0.0000 & .952 & 0.267 & \cellcolor{beat}0.379 & 0.396 & \cellcolor{beat}\textbf{0.683} & \cellcolor{beat}0.458 & \cellcolor{beat}0.437 & .809 & 0.430 & 0.554 & \cellcolor{beat}0.773 & 0.433 & \cellcolor{beat}0.458 & \cellcolor{beat}0.530 & .548 \\
PredRNN & $-$0.0092 & \cellcolor{beat}+0.0070 & \cellcolor{beat}+0.0100 & \cellcolor{beat}+0.0044 & $-$0.0124 & 0.0000 & .932 & 0.293 & \cellcolor{beat}0.356 & 0.441 & \cellcolor{beat}0.610 & \cellcolor{beat}0.417 & 0.423 & .929 & 0.332 & 0.535 & 0.732 & \cellcolor{beat}0.495 & \cellcolor{beat}0.461 & \cellcolor{beat}0.511 & .716 \\
PhyDNet & \cellcolor{beat}+0.0050 & \cellcolor{beat}+0.0035 & $-$0.0004 & $-$0.0209 & \cellcolor{beat}+0.0025 & $-$0.0020 & .529 & 0.280 & 0.318 & 0.351 & \cellcolor{beat}0.626 & 0.375 & 0.390 & .463 & 0.271 & 0.421 & 0.527 & 0.303 & \cellcolor{beat}0.431 & 0.390 & .001 \\
\bottomrule
\end{tabular}
\end{adjustbox}
\caption{\textbf{Per-fold results}, the values behind \cref{tab:main}. Columns 1 to 5 are the folds of \cref{tab:splits}. The first row gives the CSI of persistence, which is the zero of $\Delta$CSI. Learned models: each fold value is the mean of 3 seeds. Shaded: above the strongest baseline of the column, or above 0 for $\Delta$CSI. Bold: best learned model. $p$: paired season bootstrap of the mean against persistence ($\Delta$CSI), seasonal climatology (Week Acc.) and location climatology (Recall@5\%).}
\label{tab:folds}
\end{table*}

\begin{table*}[!t]
\centering
\small
\setlength{\tabcolsep}{4pt}
\renewcommand{\arraystretch}{1.1}
\begin{adjustbox}{max width=\linewidth}
\begin{tabular}{l|c c c|c c}
\toprule
 & \multicolumn{3}{c|}{\textbf{Timing}} & \multicolumn{2}{c}{\textbf{Location}} \\
\textbf{Method} & AUC & $-$ seasonal clim. (95\% CI) & Logit coef.\ ($p$)$^{\ast}$ & AUC & $-$ location clim. (95\% CI) \\
\midrule
\rowcolor{band}\multicolumn{6}{l}{\textbf{\textit{Baselines}}} \\
Seasonal climatology & 0.559\std{.047} & -- & $+0.121$ (.190) & 0.762\std{.042} & $+0.010$ ($-0.028$, $+0.109$) \\
Location climatology & -- & -- & -- & 0.752\std{.062} & -- \\
\rowcolor{band}\multicolumn{6}{l}{\textbf{\textit{Classical machine learning}}} \\
Logistic regression & 0.488\std{.109} & $-0.071$ ($-0.156$, $+0.018$) & $-0.006$ (.913) & 0.672\std{.112} & $-0.080$ ($-0.195$, $+0.079$) \\
HGB & 0.496\std{.020} & $-0.063$ ($-0.183$, $+0.050$) & $-0.066$ (.398) & 0.728\std{.084} & $-0.024$ ($-0.090$, $+0.067$) \\
Random forest & 0.519\std{.084} & $-0.040$ ($-0.156$, $+0.069$) & $+0.017$ (.841) & 0.707\std{.083} & $-0.045$ ($-0.106$, $+0.033$) \\
Extra trees & 0.503\std{.093} & $-0.056$ ($-0.188$, $+0.068$) & $+0.033$ (.779) & 0.710\std{.083} & $-0.042$ ($-0.099$, $+0.045$) \\
\rowcolor{band}\multicolumn{6}{l}{\textbf{\textit{Deep spatiotemporal, non-recurrent}}} \\
SimVPv2 & 0.532\std{.032} & $-0.027$ ($-0.125$, $+0.080$) & $+0.242$ ($<$.001) & 0.734\std{.090} & $-0.018$ ($-0.091$, $+0.075$) \\
TAU & 0.518\std{.026} & $-0.042$ ($-0.160$, $+0.083$) & $+0.160$ (.042) & 0.716\std{.066} & $-0.036$ ($-0.106$, $+0.062$) \\
PFGNet & 0.534\std{.046} & $-0.025$ ($-0.125$, $+0.076$) & $+0.155$ ($<$.001) & 0.709\std{.065} & $-0.044$ ($-0.103$, $+0.036$) \\
U-TAE & 0.541\std{.045} & $-0.018$ ($-0.124$, $+0.103$) & $+0.172$ (.006) & 0.677\std{.074} & $-0.075$ ($-0.141$, $+0.004$) \\
PredFormer & \cellcolor{beat}\textbf{0.569}\std{.082} & $+0.009$ ($-0.090$, $+0.088$) & $+0.249$ ($<$.001) & \cellcolor{beat}\textbf{0.767}\std{.092} & $+0.014$ ($-0.039$, $+0.098$) \\
exPreCast & 0.539\std{.039} & $-0.020$ ($-0.141$, $+0.114$) & $+0.253$ ($<$.001) & \cellcolor{beat}0.766\std{.101} & $+0.014$ ($-0.040$, $+0.108$) \\
\rowcolor{band}\multicolumn{6}{l}{\textbf{\textit{Deep spatiotemporal, recurrent}}} \\
ConvLSTM & 0.548\std{.037} & $-0.011$ ($-0.119$, $+0.107$) & $+0.264$ (.001) & \cellcolor{beat}0.754\std{.072} & $+0.002$ ($-0.055$, $+0.098$) \\
PredRNN & 0.540\std{.047} & $-0.019$ ($-0.116$, $+0.084$) & $+0.255$ ($<$.001) & 0.733\std{.057} & $-0.019$ ($-0.061$, $+0.060$) \\
PhyDNet & \cellcolor{beat}0.563\std{.027} & $+0.004$ ($-0.088$, $+0.094$) & $+0.310$ (.002) & 0.720\std{.022} & $-0.032$ ($-0.107$, $+0.069$) \\
\bottomrule
\end{tabular}
\end{adjustbox}
\caption{\textbf{Ranking the emergence against the climatologies} (179 bloom-free issue weeks, 47 emergences). AUC: conditional AUC within 3 strata of the climatology's score, mean$\,\pm\,$spread over folds. Differences and 95\% CIs from the season bootstrap. Shaded: AUC above the climatology of its column. Bold: best learned model. $^{\ast}$Conditional logit of the first-bloom lead on the method's score with lead fixed effects, added after the first results (for the climatology, its score alone).}
\label{tab:prior_auc}
\end{table*}

\begin{table*}[!t]
\centering
\begin{minipage}[t]{0.485\linewidth}
\centering
\small
\setlength{\tabcolsep}{1.6pt}
\renewcommand{\arraystretch}{1.1}
\begin{adjustbox}{max width=\linewidth}
\begin{tabular}{l|cc|cc|cc|cc}
\toprule
\multirow{2}{*}{\textbf{Method}} & \multicolumn{2}{c|}{$\boldsymbol{\Delta}$\textbf{CSI}} & \multicolumn{2}{c|}{\textbf{Week Acc.}} & \multicolumn{2}{c|}{\textbf{Recall@5\%}} & \multicolumn{2}{c}{\textbf{Pooled $\boldsymbol{\Delta}$CSI}} \\
\cmidrule(lr){2-3}\cmidrule(lr){4-5}\cmidrule(lr){6-7}\cmidrule(l){8-9}
 & Seeds & Folds & Seeds & Folds & Seeds & Folds & Best & Last \\
\midrule
\rowcolor{band}\multicolumn{9}{l}{\textbf{\textit{Classical machine learning}}} \\
Logistic regression & 0.0000 & 0.0088 & 0.004 & 0.093 & 0.000 & 0.128 & -- & -- \\
HGB & 0.0005 & 0.0078 & 0.030 & 0.081 & 0.002 & 0.081 & -- & -- \\
Random forest & 0.0003 & 0.0083 & 0.008 & 0.121 & 0.016 & 0.117 & -- & -- \\
Extra trees & 0.0003 & 0.0042 & 0.000 & 0.123 & 0.008 & 0.148 & -- & -- \\
\rowcolor{band}\multicolumn{9}{l}{\textbf{\textit{Deep spatiotemporal, non-recurrent}}} \\
SimVPv2 & 0.0018 & 0.0076 & 0.045 & 0.058 & 0.039 & 0.167 & \cellcolor{beat}+0.0035 & $-$0.0241 \\
TAU & 0.0083 & 0.0103 & 0.020 & 0.065 & 0.038 & 0.135 & $-$0.0029 & $-$0.0178 \\
PFGNet & 0.0011 & 0.0095 & 0.051 & 0.131 & 0.045 & 0.133 & \cellcolor{beat}+0.0066 & $-$0.0107 \\
U-TAE & 0.0022 & 0.0053 & 0.066 & 0.124 & 0.008 & 0.136 & \cellcolor{beat}+0.0047 & $-$0.0063 \\
PredFormer & 0.0005 & 0.0027 & 0.033 & 0.137 & 0.019 & 0.136 & \cellcolor{beat}+0.0021 & $-$0.0029 \\
exPreCast & 0.0029 & 0.0043 & 0.020 & 0.075 & 0.020 & 0.173 & \cellcolor{beat}+0.0045 & \cellcolor{beat}+0.0050 \\
\rowcolor{band}\multicolumn{9}{l}{\textbf{\textit{Deep spatiotemporal, recurrent}}} \\
ConvLSTM & 0.0029 & 0.0117 & 0.013 & 0.154 & 0.035 & 0.145 & $-$0.0038 & $-$0.0065 \\
PredRNN & 0.0022 & 0.0101 & 0.010 & 0.119 & 0.023 & 0.145 & $-$0.0049 & $-$0.0063 \\
PhyDNet & 0.0007 & 0.0107 & 0.007 & 0.137 & 0.027 & 0.104 & \cellcolor{beat}+0.0012 & $-$0.0210 \\
\bottomrule
\end{tabular}
\end{adjustbox}
\caption{\textbf{Spread between seeds and folds, and the effect of the checkpoint.} Seeds: standard deviation (SD) of the 5-fold means over the 3 seeds. Folds: SD of the seed means over the 5 folds, as in \cref{tab:main}. Pooled $\Delta$CSI as in \cref{tab:pooled}, with the lowest-validation-loss (Best) or epoch-50 (Last) checkpoint. Shaded: above persistence.}
\label{tab:seeds}
\end{minipage}\hfill
\begin{minipage}[t]{0.485\linewidth}
\centering
\small
\setlength{\tabcolsep}{2.5pt}
\renewcommand{\arraystretch}{1.1}
\begin{adjustbox}{max width=\linewidth}
\begin{tabular}{l l c c c}
\toprule
\textbf{Model} & \textbf{Score} & \textbf{Orig.} & \textbf{V1: other year} & \textbf{V2: half year} \\
\midrule
\rowcolor{band}\multicolumn{5}{l}{\textbf{\textit{Deep spatiotemporal, not retrained}}} \\
SimVPv2 & Week Acc. & \cellcolor{ablref}0.373 & \cellcolor{abhi!18}$+0.016$ ($-0.012$, $+0.049$) & \cellcolor{ablo!23}$-0.027$ ($-0.084$, $+0.050$) \\
 & Recall@5\% & \cellcolor{ablref}0.435 & \cellcolor{ablo!16}$\mathbf{-0.013}$ ($-0.024$, $-0.000$) & \cellcolor{ablo!25}$-0.045$ ($-0.135$, $+0.019$) \\
 & AUC time & \cellcolor{ablref}0.532 & \cellcolor{abhi!13}$+0.002$ ($-0.028$, $+0.033$) & \cellcolor{ablo!49}$\mathbf{-0.061}$ ($-0.109$, $-0.018$) \\
 & AUC place & \cellcolor{ablref}0.734 & \cellcolor{ablo!18}$-0.007$ ($-0.017$, $+0.009$) & \cellcolor{ablo!33}$-0.025$ ($-0.085$, $+0.012$) \\
PFGNet & Week Acc. & \cellcolor{ablref}0.410 & \cellcolor{ablo!20}$-0.019$ ($-0.047$, $+0.010$) & \cellcolor{ablo!55}$\mathbf{-0.108}$ ($-0.174$, $-0.044$) \\
 & Recall@5\% & \cellcolor{ablref}0.427 & \cellcolor{abhi!13}$+0.002$ ($-0.029$, $+0.029$) & \cellcolor{ablo!30}$-0.062$ ($-0.188$, $+0.028$) \\
 & AUC time & \cellcolor{ablref}0.534 & \cellcolor{ablo!16}$-0.006$ ($-0.030$, $+0.028$) & \cellcolor{ablo!46}$\mathbf{-0.055}$ ($-0.090$, $-0.007$) \\
 & AUC place & \cellcolor{ablref}0.709 & \cellcolor{ablo!19}$-0.009$ ($-0.024$, $+0.010$) & \cellcolor{ablo!50}$\mathbf{-0.046}$ ($-0.079$, $-0.015$) \\
exPreCast & Week Acc. & \cellcolor{ablref}0.461 & \cellcolor{ablo!26}$\mathbf{-0.034}$ ($-0.061$, $-0.003$) & \cellcolor{ablo!45}$\mathbf{-0.084}$ ($-0.150$, $-0.014$) \\
 & Recall@5\% & \cellcolor{ablref}0.564 & \cellcolor{abhi!13}$+0.005$ ($-0.002$, $+0.017$) & \cellcolor{ablo!16}$-0.015$ ($-0.113$, $+0.045$) \\
 & AUC time & \cellcolor{ablref}0.539 & \cellcolor{abhi!26}$+0.023$ ($-0.004$, $+0.051$) & \cellcolor{ablo!55}$\mathbf{-0.070}$ ($-0.134$, $-0.028$) \\
 & AUC place & \cellcolor{ablref}0.766 & $-0.000$ ($-0.019$, $+0.016$) & \cellcolor{ablo!33}$\mathbf{-0.025}$ ($-0.050$, $-0.006$) \\
PhyDNet & Week Acc. & \cellcolor{ablref}0.390 & \cellcolor{ablo!12}$-0.001$ ($-0.010$, $+0.010$) & \cellcolor{ablo!16}$\mathbf{-0.010}$ ($-0.020$, $-0.004$) \\
 & Recall@5\% & \cellcolor{ablref}0.390 & \cellcolor{ablo!15}$-0.010$ ($-0.060$, $+0.078$) & \cellcolor{ablo!33}$\mathbf{-0.070}$ ($-0.191$, $-0.002$) \\
 & AUC time & \cellcolor{ablref}0.563 & \cellcolor{ablo!27}$\mathbf{-0.025}$ ($-0.046$, $-0.004$) & \cellcolor{ablo!45}$\mathbf{-0.053}$ ($-0.108$, $-0.017$) \\
 & AUC place & \cellcolor{ablref}0.720 & \cellcolor{ablo!15}$-0.004$ ($-0.032$, $+0.096$) & \cellcolor{ablo!55}$\mathbf{-0.052}$ ($-0.094$, $-0.010$) \\
\rowcolor{band}\multicolumn{5}{l}{\textbf{\textit{Classical machine learning, refitted}}} \\
Extra trees & Week Acc. & \cellcolor{ablref}0.369 & \cellcolor{abhi!20}$+0.019$ ($-0.017$, $+0.058$) & \cellcolor{abhi!18}$+0.014$ ($+0.000$, $+0.038$) \\
 & Recall@5\% & \cellcolor{ablref}0.499 & \cellcolor{ablo!20}$-0.028$ ($-0.079$, $+0.019$) & \cellcolor{ablo!55}$\mathbf{-0.145}$ ($-0.257$, $-0.075$) \\
 & AUC time & \cellcolor{ablref}0.503 & \cellcolor{abhi!35}$+0.038$ ($-0.032$, $+0.129$) & \cellcolor{ablo!18}$-0.009$ ($-0.071$, $+0.064$) \\
 & AUC place & \cellcolor{ablref}0.710 & \cellcolor{ablo!16}$-0.005$ ($-0.031$, $+0.035$) & \cellcolor{ablo!47}$-0.042$ ($-0.096$, $+0.012$) \\
\bottomrule
\end{tabular}
\end{adjustbox}
\caption{\textbf{Swapping the drivers.} Change in each score under V1 (same week, another year) and V2 (half-year shift), with season-bootstrap 95\% CIs. Week Acc.\ on 179 bloom-free weeks, AUCs on the 152 (time) and 164 (place) weeks with pairs. Gray: original score. Green, red: higher or lower, darker for larger changes within each score. Bold: CI excludes zero.}
\label{tab:prior_swap}
\end{minipage}
\end{table*}

\paragraph{MODIS inputs in deployment.} Treating MODIS chlorophyll and SST as missing simulates forecasts after MODIS ends. When they are kept instead (block (d) of \cref{tab:sensorfull}), the T1 onset F1 in deployment is 0.535 for fine-tuned SimVPv2 and 0.532 for fine-tuned exPreCast, against 0.463 and 0.434 without them, while the zero-shot models barely change (0.572 and 0.513, against 0.575 and 0.519). The T2 onset F1 rises for all four, by 0.04 to 0.09. Part of the drop in warnings after fine-tuning thus comes from the missing MODIS inputs.

\section{Per-fold and per-seed results}
\label{sec:supp_folds}

This section gives the numbers behind \cref{tab:main} and \cref{fig:lead}a, fold by fold and seed by seed, and shows that the spread in \cref{tab:main} comes mostly from seasons, not seeds.

\paragraph{Skill by lead.} \cref{tab:pooled} sums hits, false alarms and misses over the T1 test weeks of all 5 folds before computing CSI, which is the basis of \cref{fig:lead}a. Pooling gives more weight to folds with more bloom, so these values differ slightly from the fold means in \cref{tab:main}. The skill still available is largest at one week, where the upper bound exceeds persistence by 0.30, and shrinks to 0.12 at eight weeks. The best learned model, Extra trees, closes 4.9\% of it (\cref{sec:results}). Moving persistence along the issue-week surface current, or along the last bloom motion, lowers CSI at every lead (pooled $\Delta$CSI $-0.061$ and $-0.036$), so the gain of the learned models over persistence is not a transport effect alone.

\paragraph{Per-fold values.} \cref{tab:folds} lists each fold value behind the means and standard deviations of \cref{tab:main}. In week accuracy and Recall@5\%, scores differ more between folds than between models: the median model spans 0.31 in week accuracy across folds, while the models of one fold span 0.20. The folds are hard in different ways. Fold 4 has the smallest blooms to track (persistence CSI 0.072, against 0.114 to 0.166 in the other folds), and only 6 of the 13 learned models beat persistence there, as in fold 5, yet it holds the most emergences and the highest week accuracy (median 0.59). In fold 1, no learned model reaches the week accuracy of seasonal climatology (0.52). Extra trees is the only model above persistence in every fold, and PredFormer the only one above location climatology in Recall@5\% in every fold.

\paragraph{Why Extra trees leads bloom evolution.} The classical models are fitted with balanced class weights, so their probabilities spread over much of the shelf. Over all T1 test weeks, the expected bloom area of Extra trees, the sum of its probabilities, is a median 5 to 6 times the observed bloom, against 1.7 to 4 times for the deep models other than PhyDNet. Area-matched CSI alerts only the $K$ most probable pixels, so this spread does not enter it. In five saved example weeks with a bloom of more than 6,000 pixels, 78\% to 97\% of these pixels of Extra trees lie inside the current bloom at leads 1 and 4, against a median of 74\% for the deep models. Extra trees thus edits persistence slightly and consistently, which gives a small gain in every fold, while the deep models move further from the current bloom and gain or lose more. The spread does cost warnings, which sum probabilities over a segment: Extra trees reaches a T1 onset F1 of 0.339, against 0.47 or more for seven of the nine deep models (\cref{tab:warn}).

\paragraph{Seeds and checkpoints.} \cref{tab:seeds} compares the spread between seeds with the spread between folds. For every method and score, the seeds differ less than the folds, often several times less, so the ranking in \cref{tab:main} is not driven by the choice of seed. The table also shows why we select the checkpoint with the lowest validation loss. With the checkpoint of the last epoch instead, the pooled $\Delta$CSI is negative for eight of the nine deep models.

\section{What models read from the drivers}
\label{sec:supp_prior}

This section gives the details of the driver-swap test behind the finding of \cref{sec:limits} that models read mainly the season, not the conditions of each year, from the drivers, and a ranking analysis that asks whether learned models rank the emergence better than the climatologies do.

\paragraph{Rules.} We wrote the rules of this analysis before computing any result, and parts added after seeing the results are marked as such. It uses the 179 bloom-free issue weeks behind the week accuracy of \cref{tab:main} and their 47 emergences. Learned methods average the three seeds within each fold, and confidence intervals and $p$-values come from the fold-stratified season bootstrap of \cref{sec:supp_models} (2,000 draws, two-sided).

\paragraph{Ranking against the climatologies.} The conditional AUC asks whether a method ranks the observed emergence above the other candidates of the same issue week. For timing, the 8 leads of an issue week are the candidates, the first-bloom lead is the positive, and a method scores each lead by the increase of its expected bloom area, as in week accuracy. For location, the candidates are the 41 coastal segments at the first-bloom lead, with segments that hold a bloom as positives and bloom-free segments at least 30\% observed as negatives, a choice made after the first results. Pairs are formed within the same week and within the same tercile of the climatology's own score, and the AUC is the share of pairs in which the method ranks the positive first. \cref{tab:prior_auc} lists the results. For every method, the 95\% CI of the difference from the climatology includes zero, for timing and for location. The terciles control the climatology only weakly (its AUC is 0.564 without them and 0.559 with them), so the table compares each method with the climatology rather than holding the climatology fixed. A conditional logit with lead fixed effects, added afterwards, gives all nine deep models a positive and significant coefficient on their own timing score, while the classical models and the climatology stay near zero. The deep models' timing scores thus add to the climatology's score in this fit, which leaves room to raise week accuracy in future work.

\paragraph{Swapping the drivers.} For each bloom-free test week we kept 6 channels (bloom, its observation mask, clear-sky days, depth, chlorophyll and its mask) and replaced the other 17, shifting all 8 input weeks together and keeping each fold's normalization. V1 takes the same week of the year from another year, averaged over three donor years ($-52$, $+52$ and $-104$ weeks), which keeps the season and removes the conditions of the year. V2 shifts the drivers by half a year ($-26$ weeks), which removes the season as well. The checkpoints of \cref{tab:main} (SimVPv2, exPreCast, PhyDNet and PFGNet, 3 seeds $\times$ 5 folds) are scored again without retraining, and Extra trees is refitted. Outputs change under both swaps, under V1 by less than the difference between two seeds of the same model, so we read only the changes in skill (\cref{tab:prior_swap}). With V1, 13 of the 16 changes for the deep models have a CI that includes zero. The other three, $-0.034$ in week accuracy for exPreCast, $-0.013$ in Recall@5\% for SimVPv2 and $-0.025$ in timing AUC for PhyDNet, do not repeat across models, and the 16 tests are not corrected for multiple comparisons. With V2, the timing AUC falls for all four deep models ($-0.053$ to $-0.070$), and week accuracy falls for three of the four, by up to 0.108 for PFGNet. For Extra trees, no V1 change is significant, and V2 lowers Recall@5\% by 0.145 and changes week accuracy by only $+0.014$, not significantly.

\section{More example forecasts}
\label{sec:supp_examples}

\begin{figure*}[p]
\centering
\includegraphics[width=\linewidth]{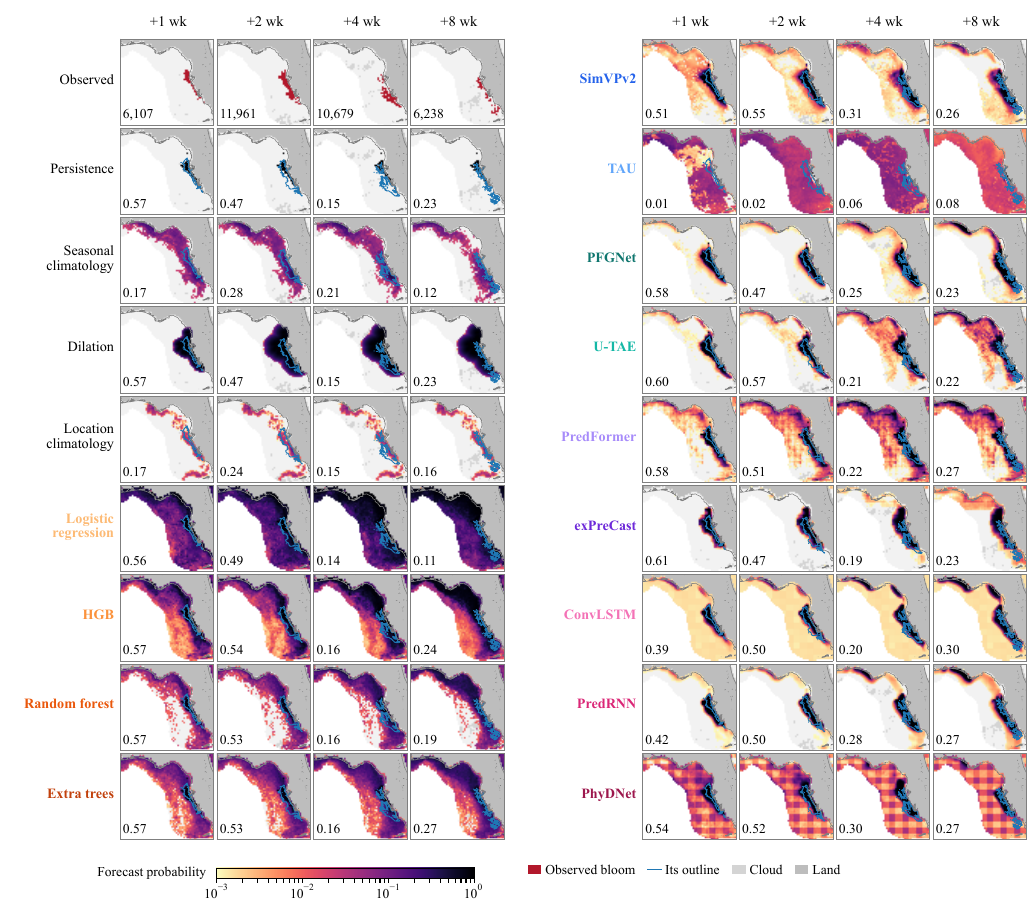}
\caption{\textbf{Tracking an existing bloom (T1)}, issued 16 September 2006 (fold 3, seed 42). Rows: observed bloom, four baselines, four classical (left) and nine deep models (right). Columns: leads 1, 2, 4 and 8 weeks. Panels: forecast probability (log scale), observed bloom outlined in blue. Numbers: CSI, top row bloom pixels. PhyDNet's decoder upsamples with stride-2 transposed convolutions, which leave a two-pixel checkerboard in its low-probability background, seen here as a coarse grid. The TAU panel comes from its weakest run ($\Delta$CSI $-0.080$ in this fold, against $-0.021$ to $+0.013$ for its other 14 runs). Rule: the bloom stays at half to twice its issue size.}
\label{fig:more_t1}
\end{figure*}

\begin{figure*}[p]
\centering
\includegraphics[width=\linewidth]{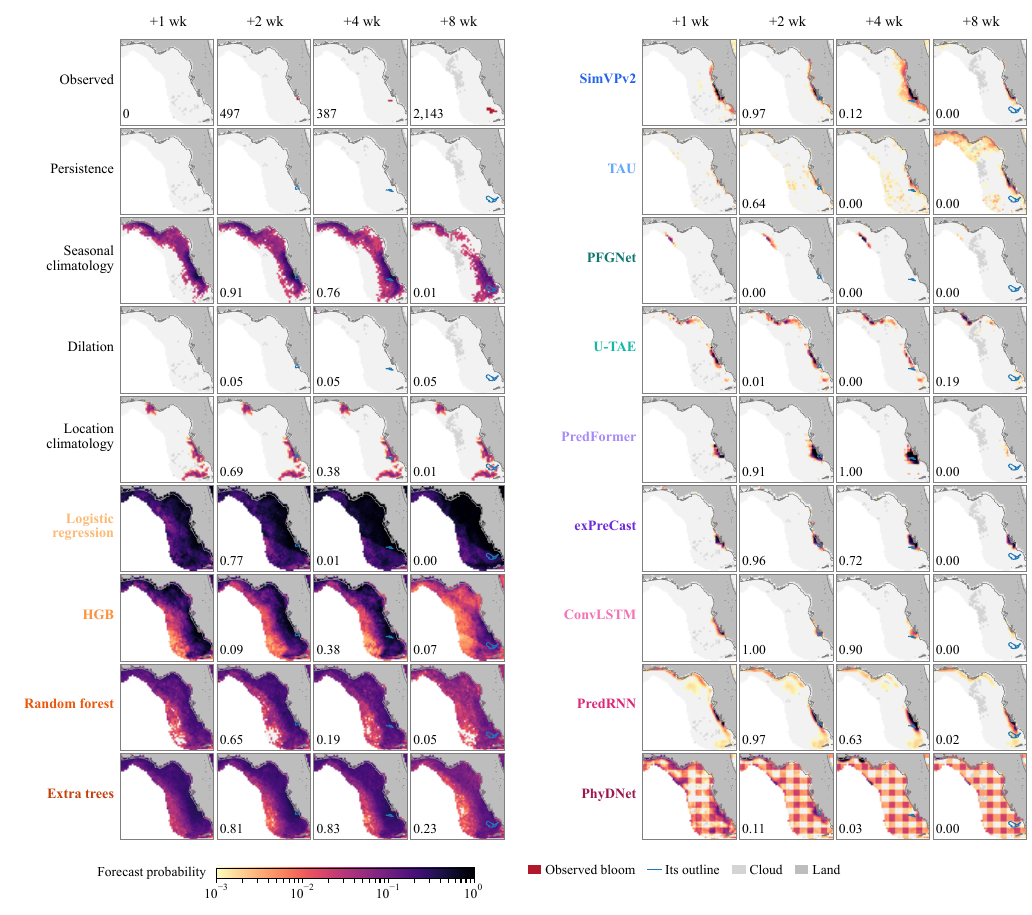}
\caption{\textbf{Forecasting a new bloom (T2)}, issued 2 October 2004 on a bloom-free shelf (fold 4, seed 42), first bloom 2 weeks later. Layout as in \cref{fig:more_t1}. Numbers: Recall@5\%, top row bloom pixels. Persistence and dilation have no bloom to copy. Rule: among emergences 2 to 5 weeks ahead, mean Recall@5\% of the 13 learned models closest to the median.}
\label{fig:more_t2}
\end{figure*}

\begin{figure*}[p]
\centering
\includegraphics[width=\linewidth]{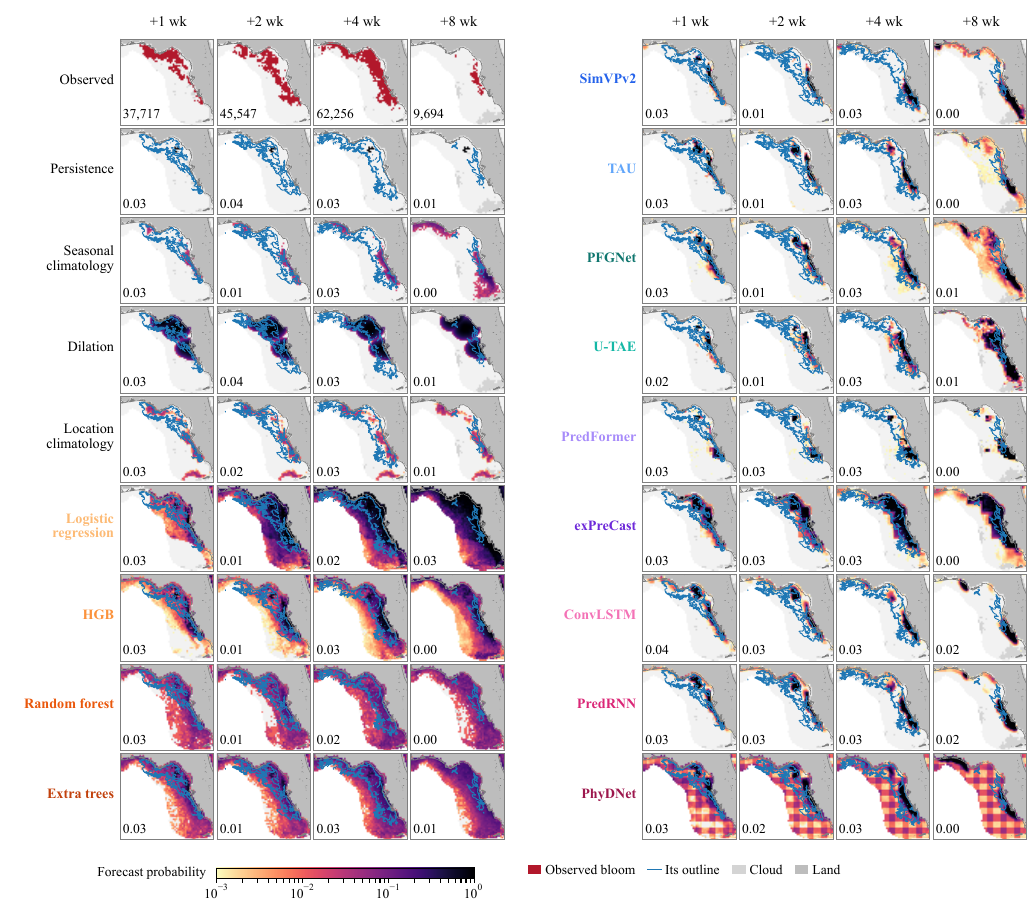}
\caption{\textbf{A fast-growing bloom (T1)}, issued 27 August 2005 (fold 1, seed 42). Layout and numbers as in \cref{fig:more_t1}. The bloom covers 1,767 pixels at issue, 37,717 a week later and up to 62,256. Rule: among T1 weeks whose bloom is present at every lead and at least doubles, the lowest mean CSI of the best method.}
\label{fig:more_hard}
\end{figure*}

\cref{fig:more_t1,fig:more_t2,fig:more_hard} extend \cref{fig:qual} to all four baselines and 13 learned models, showing on more weeks the misses shared by all methods and the uneven skill across emergences of \cref{sec:results}: a bloom that keeps its size, a new bloom, and a bloom that grows fast. Each caption gives its selection rule.

\FloatBarrier

\end{document}